\documentclass[10pt,twocolumn,letterpaper]{article}

\usepackage{cvpr}              

\usepackage{amsthm}
\theoremstyle{definition}

\theoremstyle{plain}
\newtheorem{theorem}{Theorem}[subsection]
\newtheorem{corollary}[theorem]{Corollary}
\newtheorem{lemma}[theorem]{Lemma}
\newtheorem{proposition}[theorem]{Proposition}
\newtheorem*{theorem*}{Theorem}
\newtheorem*{corollary*}{Corollary}
\newtheorem*{proposition*}{Proposition}

\theoremstyle{remark}

\definecolor{cvprblue}{rgb}{0.21,0.49,0.74}
\definecolor{tabgray}{HTML}{F2F2F2}  
\definecolor{tabgreen}{HTML}{E3EEE2} 
\definecolor{tabblue}{HTML}{E1ECF5}  
\definecolor{tabcream}{HTML}{FBF0D2} 
\usepackage[pagebackref,breaklinks,colorlinks,allcolors=cvprblue]{hyperref}
\usepackage[capitalize]{cleveref}  
\usepackage{subcaption}
\usepackage{amssymb}
\usepackage{bbding}
\usepackage{mathtools}
\usepackage{makecell}
\usepackage{multirow}
\usepackage{colortbl}
\newcommand{\cmark}{\CheckmarkBold}
\newcommand{\xmark}{\XSolidBrush}
\newcommand{\pmark}{\ensuremath{\blacktriangle}}
\usepackage[ruled,vlined,linesnumbered]{algorithm2e}

\def\confName{CVPR}
\def\confYear{2027}

\title{UniCon: Unified Constraint Set Learning for Parametric CAD Assembly}

\author{%
Zhen Xia\textsuperscript{1}, Shuai Zhao\textsuperscript{1,*}, Zhaorui Xiang\textsuperscript{1}, Ziyue Zhu\textsuperscript{1}, Lin Luo\textsuperscript{1},
Yuli Chen\textsuperscript{2}\\[2pt]
{\textsuperscript{1}Beijing University of Posts and Telecommunications, Beijing, China}\\
{\textsuperscript{2}Beijing Information Science and Technology University, Beijing, China}\\
{\ttfamily\normalsize \{zhenxia41,zhaoshuaiby\}@bupt.edu.cn, *Corresponding}%
}

\begin{document}
\maketitle
\begin{abstract}
Assembling two B-Rep parts requires a set of geometric constraint atoms that jointly restrict their relative pose, yet multiple distinct combinations can produce the same assembly.
Existing methods predict a single joint per part pair, rely on face features that cannot distinguish faces of identical shape but different absolute size, and score face pairs largely independently.
We propose \textbf{UniCon}, which learns from a pool of verified constraint sets via three modules.
The Scale-Decoupled B-Rep Encoder factorizes each face into a scale-invariant shape embedding and an explicit metric channel.
Metric-Aware Pair Interaction refines all cross-part face pairs jointly with axial attention and a multi-bandwidth size-agreement signal.
The Constraint-Set Decoder selects atoms autoregressively and sums each verified set's probability over its insertion orders via a subset-lattice dynamic program.
At test time, UniCon returns the top five sets, each verifiable by one solver call.
On 2{,}733 held-out part pairs with at most 100 faces per part, UniCon outperforms all 10 baselines at $K\in\{1,3,5\}$, reaching 69.12\% Hit@5, 71.13\% \mbox{CoverAcc@5}, and 81.63\% BestSetF1@5.
\end{abstract}

\section{Introduction}
\label{sec:intro}

\begin{figure}
    \captionsetup{type=figure}
    \includegraphics[width=\linewidth]{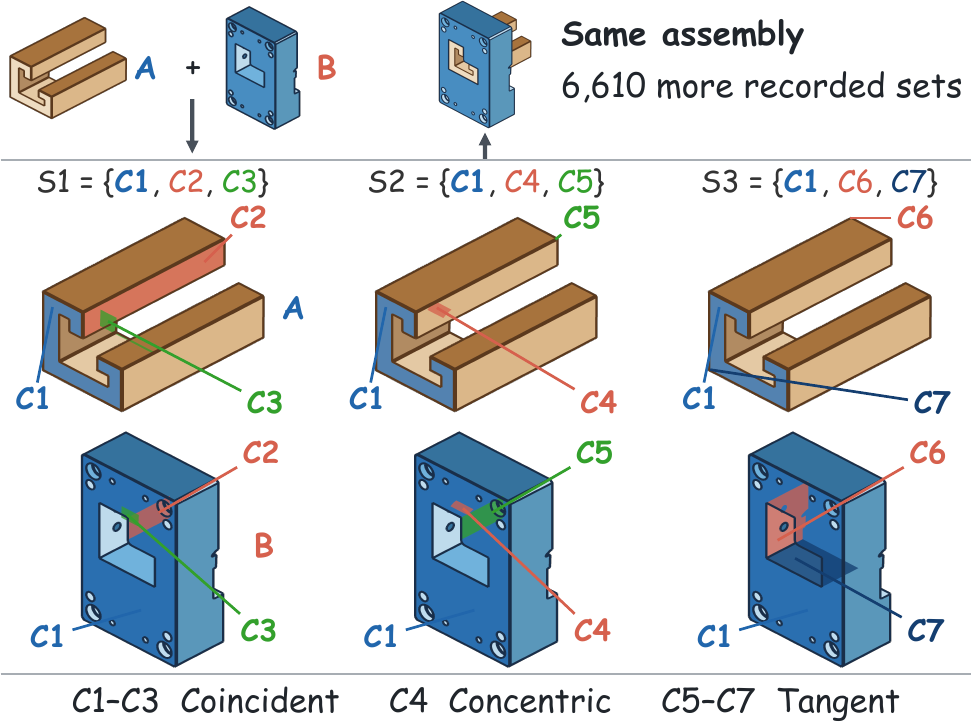}
    \caption{One part pair admits multiple valid constraint sets.
    Sets $S_1$, $S_2$, and $S_3$ differ in face pairs and constraint types yet yield the same assembly, and 6{,}610 more valid sets are recorded for this pair.
    All three sets share the coincident atom $C_1$ and differ in two other atoms.}
\label{fig:intro1}
\end{figure}

In parametric CAD~\cite{Du2026CIT,Cheng2026Design,Yang2026Intent2CAD,Yin2026Multimodal,Karadeniz2025MiCADangelo}, assembly constraints determine the relative degrees of freedom between parts~\cite{Dong2026AssemCAD,Shui2026ArtiCAD,Li2026Composable,Wang2026OmniCAD,Tuan2026SNAP3D} and underpin downstream simulation, manufacturing, and tolerance analysis~\cite{Willis2022Joinable,Jones2021AutoMate,Vergez2025Multi,Dong2026MUSE,Qi2026PointerV2}. 
Each constraint is an atom naming one face from each part and a constraint type, and a solver computes the assembly from a set of atoms that jointly constrain these degrees of freedom~\cite{Bettig2011Geometric,Michelucci2006Geometric,Hu2021Geometric,Jones2025Solver,Zheng2026ReliCAD}.
As illustrated in~\cref{fig:intro1}, the same assembly can be expressed by multiple valid constraint sets~\cite{LeeStJohn2013Combinatorics}, so the prediction target is not a single combination but a family of valid combinations: several distinct sets produce the same assembly, and one part pair may in addition be assembled at several distinct relative poses.

\begin{figure*}[t]
    \centering
    \includegraphics[width=\textwidth]{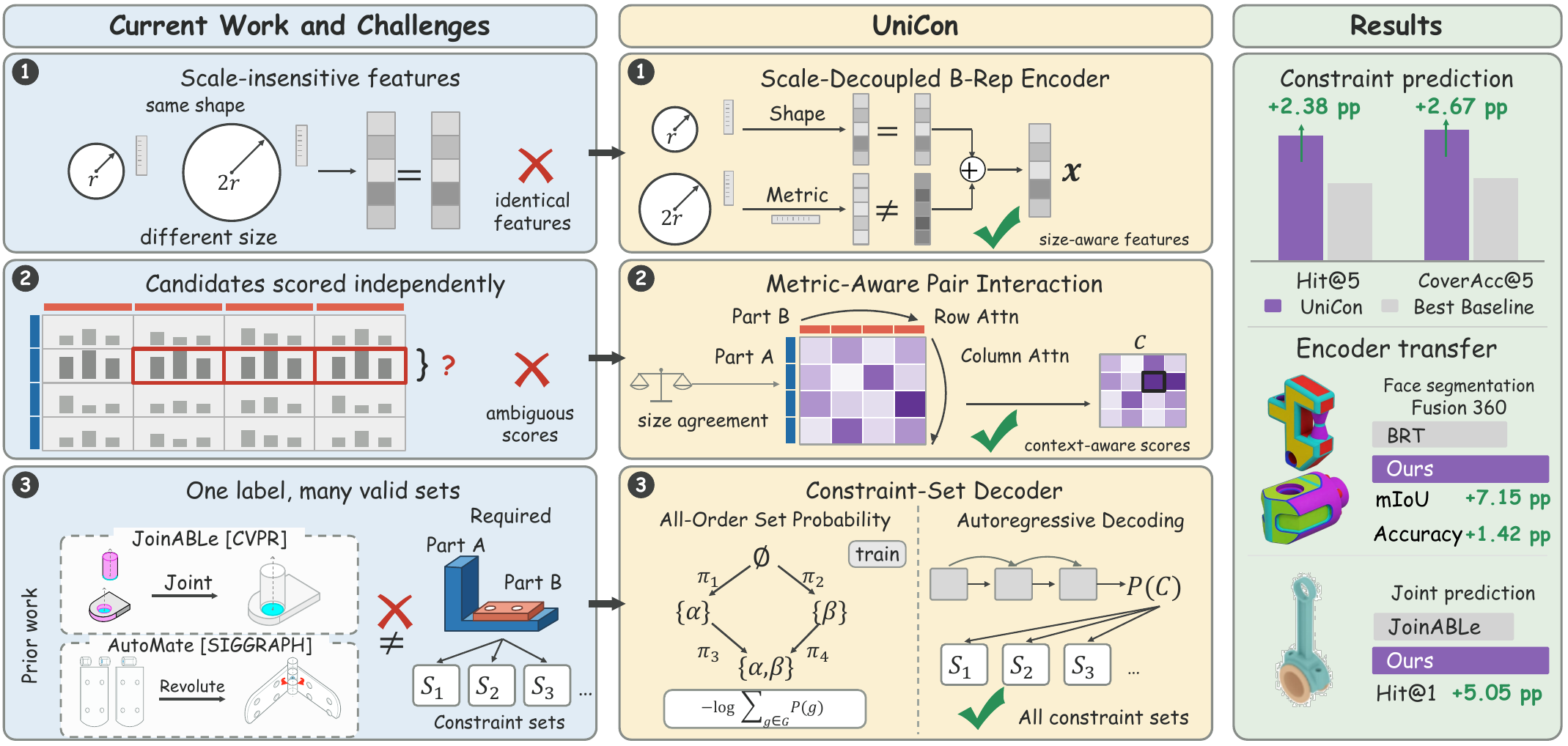}
    \caption{UniCon answers the three challenges with a scale-decoupled encoder, metric-aware pair interaction, and a constraint-set decoder, lifting Hit@5 by 2.38 points and CoverAcc@5 by 2.67 points over the best baseline, and its encoder transfers to two other B-Rep tasks.}
    \label{fig:intro2}
\end{figure*}

Prior work predicts a single kinematic joint per part pair~\cite{Willis2022Joinable,Jones2021AutoMate,Vergez2025Multi}.
Shape assembly methods recover relative poses from geometry alone~\cite{Huang2020Generative,Chen2022Neural,Sellan2022Breaking,Lee2025Combinative,Bao2026PART} or predict category-level joint templates~\cite{Li2024Category}, and none outputs editable constraints. 
Face-level B-Rep encoders have advanced rapidly~\cite{Jayaraman2021UvNet,Lambourne2021BrepNET,Colligan2022Hierarchical,Wu2024AAGNet,Zou2025Bringing} and become rotation-robust~\cite{Ballegeer2026FoV,Ballegeer2026SO3}, yet they focus on feature recognition~\cite{Li2026Masked,Sun2026Brep2Shape,Yao2026BRepMAE,Jiang2026Masked,Hao2026PPBrep} and overlook the scale-sensitive geometry that assembly constraints require.
None of these lines predicts the full set of constraint atoms between two B-Rep parts or accounts for the multiplicity of valid combinations.

As illustrated in~\cref{fig:intro2}, three challenges follow from this gap. 
\textbf{(i)} Existing B-Rep encoders produce scale-invariant features that cannot distinguish faces of identical shape but different absolute size~\cite{Jayaraman2021UvNet,Lambourne2021BrepNET}, leaving scale-sensitive constraints such as concentric unresolved~\cite{Bettig2011Geometric,Hu2021Geometric}.
\textbf{(ii)} Most CAD methods score face pairs independently and overlook their competition within the full candidate set, making the correct combination difficult to select without joint reasoning over all pairs.
\textbf{(iii)} Predicting a single joint per part pair cannot capture the multiple valid constraint sets of an assembly, and naive multi-label training collapses to a single solution~\cite{Guu2017Language,Berant2013Semantic,Rahman2026Rethinking}, whether by averaging~\cite{Jin2002Learning,Feng2020Provably,Lv2020Proden} or single-target maximization~\cite{Min2019Discrete}, losing the other valid sets.

To address these challenges, we propose UniCon, which predicts the constraint sets of a part pair from its B-Rep geometry with three modules.
For~(i), the \textbf{Scale-Decoupled B-Rep Encoder} factorizes each face into a scale-invariant shape embedding and an explicit log-scale metric channel, so absolute face size can resolve scale-sensitive constraints.
For~(ii), the \textbf{Metric-Aware Pair Interaction} jointly models all cross-part face pairs on a dense interaction grid refined by bidirectional axial attention and a multi-bandwidth size-agreement signal.
For~(iii), the \textbf{Constraint-Set Decoder} selects atoms autoregressively and, via a subset-lattice dynamic program, maximizes the total probability of all verified sets, so every verified set provides supervision and none is suppressed in favor of a single arbitrary target.
At test time, beam search with exact rescoring returns the top five candidate sets, each verifiable by a single solver call.

On 2{,}733 held-out pairs, UniCon reaches 69.12\% Hit@5, 71.13\% CoverAcc@5, and 81.63\% BestSetF1@5, exceeding the strongest of ten baselines by \textbf{2.38}, \textbf{2.67}, and \textbf{1.94} points.
Replacing a module lowers all three top-five metrics, and RT-MLE and MR-MLE trail by 3.66 and 4.76 Hit@5 points.
Beyond constraint prediction, it surpasses BRT~\cite{Zou2025Bringing} by \textbf{1.42} points of face accuracy and \textbf{7.15} of mIoU on Fusion~360 face segmentation and JoinABLe~\cite{Willis2022Joinable} by \textbf{5.05} points of axis Hit@1 on joint-axis prediction.
\section{Related Work}
\label{sec:related}
\begin{table*}[t]
\centering
\caption{Positioning against the three challenges of~\cref{sec:intro}:
(i)~scale-aware encoding, (ii)~joint pair reasoning, (iii)~multi-set supervision.
\cmark/\pmark/\xmark: addressed/partially/not; --: not applicable.
$S\subseteq\mathcal{E}_x$: atom set; $\mathcal{G}_x$: verified pool
of $|\mathcal{G}_x|$ sets; $S^\star$/$S'$: annotated/sampled set; $c_t$: $t$-th 2-D constraint;
$\phi_f$: face encoder; $m(x)$: log-scale channel; AR: autoregressive.}
\label{tab:related}
\setlength{\tabcolsep}{2pt}
\begin{tabular}{llllcccl}
\toprule
Method & Encoder & Output & Supervision
  & (i) & (ii) & (iii) & Objective \\
\midrule
\multicolumn{8}{l}{\textit{Kinematic joint prediction (1 per part pair)}} \\
AutoMate~\cite{Jones2021AutoMate}
  & part B-Reps & mate: type $+$ 2 faces & 1 mate
  & \xmark & \xmark & \xmark
  & $-\log p_\theta(j \mid x)$ \\
JoinABLe~\cite{Willis2022Joinable}
  & B-Rep entities & joint: 2 entities & 1 joint
  & \pmark & \pmark & \xmark
  & $-\log p_\theta(j \mid x)$ \\
Vergez~\cite{Vergez2025Multi}
  & part graph & joint: 2 parts & 1 joint
  & \xmark & \xmark & \xmark
  & $-\log p_\theta(j \mid x)$ \\
\midrule
\multicolumn{8}{l}{\textit{2-D CAD sketch constraint}} \\
SketchGraphs~\cite{Seff2020Sketchgraphs}
  & primitives & $n_c$ constraints & 1 sequence
  & -- & -- & \xmark
  & $-\sum_t\log p_\theta(c_t \mid c_{<t}, x)$ \\
Vitruvion~\cite{Seff2022Vitruvion}
  & primitives & $n_c$ constraints & 1 sequence
  & -- & -- & \xmark
  & $-\sum_t\log p_\theta(c_t \mid c_{<t}, x)$ \\
\midrule
\multicolumn{8}{l}{\textit{Multi-label objectives on 3-D atom sets (B-Rep part-pair input, adapted to our task)}} \\
Hard-EM~\cite{Min2019Discrete}
  & face $\phi_f$ & $S$, set-level & argmax, per epoch
  & \xmark & \xmark & \xmark
  & $-\log \max_{S} p_\theta(S \mid x)$ \\
MCL~\cite{Abner2012Multiple}
  & face $\phi_f$ & $S$, 5 heads & 5 heads, WTA
  & \xmark & \xmark & \pmark
  & $\sum_k \min_h[-\log p_\theta^{(h)}(S_k \mid x)]$ \\
CVAE~\cite{Kihyuk2015Learning}
  & face $\phi_f$ & $S$, latent $z$ & $S'$ per step
  & \xmark & \xmark & \pmark
  & $-\mathrm{ELBO}(S' \mid x)$ \\
\midrule
\rowcolor{gray!12}
\textbf{UniCon (ours)}
  & $\phi_f \oplus m(x)$ & $S$, AR & all $\lvert\mathcal{G}_x\rvert$ sets
  & \cmark & \cmark & \cmark
  & $-\log \sum_{S \in \mathcal{G}_x} p_\theta(S \mid x)$ \\
\bottomrule
\end{tabular}
\end{table*}

\paragraph{Assembly and constraint learning in CAD.}
Mating methods predict a single joint per part pair~\cite{Jones2021AutoMate,Willis2022Joinable,Vergez2025Multi} or match assembly features against one-hot targets~\cite{Dai2026Automatic}.
Pose regression~\cite{Huang2020Generative,Chen2022Neural,Sellan2022Breaking,Chen2026CADMate,Zhang2025ManualPA} and joint templates~\cite{Li2024Category} output no constraints, and sketch methods~\cite{Seff2020Sketchgraphs,Seff2022Vitruvion,Para2021SketchGen,Ganin2021Computer} train on one annotated 2-D sequence, \citet{Casey2025Aligning} adding solver feedback toward full constrainedness rather than a particular solution set.
B-Rep encoders~\cite{Jayaraman2021UvNet,Lambourne2021BrepNET,Colligan2022Hierarchical,Wu2024AAGNet,Zou2025Bringing} largely normalize scale away, while generators reduce quantization error~\cite{Qi2026Pointer,Qin2026Autoregressive}, and set-prediction heads~\cite{Carion2020End} match one target set.
Classical solvers~\cite{Bettig2011Geometric,Michelucci2006Geometric} supply the verifier we build on, as in recent CAD generators~\cite{Nehme2026StepCAD,Kabisov2026CADReasoner,Mallis2026CADTests}.

\paragraph{Learning from multiple valid labels.}
Marginalizing over admissible labels appears in partial-label learning~\cite{Jin2002Learning,Feng2020Provably,Lv2020Proden,Wang2024PiCO,Errandonea2026Learnability}, weakly supervised parsing~\cite{Berant2013Semantic,Guu2017Language}, and multiple-instance learning~\cite{Dietterich1997Solving,Ilse2018Attention}, where the set hides one correct target.
Hard-EM~\cite{Min2019Discrete} suppresses spurious members, while multiple-choice learning~\cite{Abner2012Multiple} spreads hypotheses over fixed heads, leaving pools larger than the head count unfitted.
Our pool is instead fixed by solver semantics, with complete sets that each reproduce exactly one recorded assembly, so a single-set objective discards valid supervision~\cite{Giannone2026GIFT,Pour2026Learning,Hanneke2026PAC}.
Our subset-lattice dynamic program marginalizes over all generation orders, unlike fixed-order or approximate models~\cite{Li2026AutoRegressive,Zhang2026Variational,Silva2026Particle}.
No method in \cref{tab:related} covers all three challenges of~\cref{sec:intro} (Appendix~\ref{app:related}).

\section{Problem Setup}\label{sec:setup}

An instance is $x=(A,B)$, a B-Rep part pair with $M=|F_A|$, $N=|F_B|$ faces, each randomly rotated and translated.
A \emph{candidate atom} $C=(i,j,t,o)$ names faces $i\in F_A$ and $j\in F_B$, a type $t\in\mathcal{T}=\{\textsc{Coincident},\textsc{Concentric},\textsc{Tangent}\}$, and an orientation $o\in\{\text{aligned},\text{anti-aligned}\}$ of their outward normals, defined alike for every type.
Each surface-type-compatible triple $(i,j,t)$ thus contributes two candidates to $\mathcal{E}_x$, so $L=|\mathcal{E}_x|\le 2MN|\mathcal{T}|$ depends on face types and never on assembly pose (Appendix~\ref{app:dataset:pipeline}).
Each $C$ determines the set $\mathcal{M}_C\subseteq SE(3)$ of relative poses satisfying it, and a solver maps a prediction $S\subseteq\mathcal{E}_x$ to
\begin{equation}\label{eq:solver}
    \mathrm{Sol}_x(S)
    =\bigcap_{C\in S}\mathcal{M}_C,\qquad
    \mathrm{Sol}_x(\varnothing)=SE(3).
\end{equation}
$\mathrm{Sol}_x$ is \emph{antitone}: $S\subseteq S'$ implies $\mathrm{Sol}_x(S')\subseteq\mathrm{Sol}_x(S)$.

A pair may admit $r\ge1$ recorded assemblies, and each recorded set $S_k$ fixes $D_k=\mathrm{Sol}_x(S_k)$, $k\in[r]$.
The sets reproducing $D_k$ form the class $\mathcal{V}_x^{(k)}=\{S\mid\mathrm{Sol}_x(S)=D_k\}$.
A class fixes one relative pose, and distinct assemblies fix distinct ones.
The intent $\tau\in[r]$ is not observed at inference.
Correctness is therefore equality of solution sets, not of constraint sets.
As $\mathrm{Sol}_x$ is single-valued, classes are disjoint (Lemma~\ref{lem:disjoint}).
With $E_k=\{C\mid D_k\subseteq\mathcal{M}_C\}$, each class is an up-set of $2^{E_k}$ with maximum $E_k$ determined by its minimal generators (Theorem~\ref{thm:main}, Corollary~\ref{cor:canonical}).

\paragraph{Supervision.}
Only verified positives exist.
Enumeration yields $\mathcal{G}_x=\bigcup_k\mathcal{G}_x^{(k)}$ grouped by assembly, so $\mathcal{G}_x^{(k)}\subseteq\mathcal{V}_x^{(k)}$ and the pool is not exhaustive (Appendix~\ref{app:dataset:pipeline}).
The model minimizes
\begin{equation}\label{eq:obj}
    \mathcal{L}
    =-\log\!\sum_{S\in\mathcal{G}_x}p_\theta(S\mid x),
\end{equation}
an upper bound on the negative log-likelihood of the recorded classes, with gap set by the share of class mass on unverified members (Proposition~\ref{prop:pool}).
A subset-lattice DP computes $p_\theta(S\mid x)$ exactly (Proposition~\ref{prop:lattice-dp}).

\paragraph{Metrics.}
$\mathrm{Hit}@K$ credits a prediction matching any member of $\mathcal{G}_x$.
A verifier accepting any $S$ with $\mathrm{Sol}_x(S)=D_k$ certifies feasibility, not $k=\tau$, and no method recovers $\tau$ beyond the Bayes rate (Proposition~\ref{prop:intent-ceiling}).
We thus score hits against $\mathcal{G}_x$ and take assembly preference as a user-given input at solve time~\cite{Yuan2026Clarify}.

\begin{figure*}[t]
    \centering
    \includegraphics[width=\textwidth]{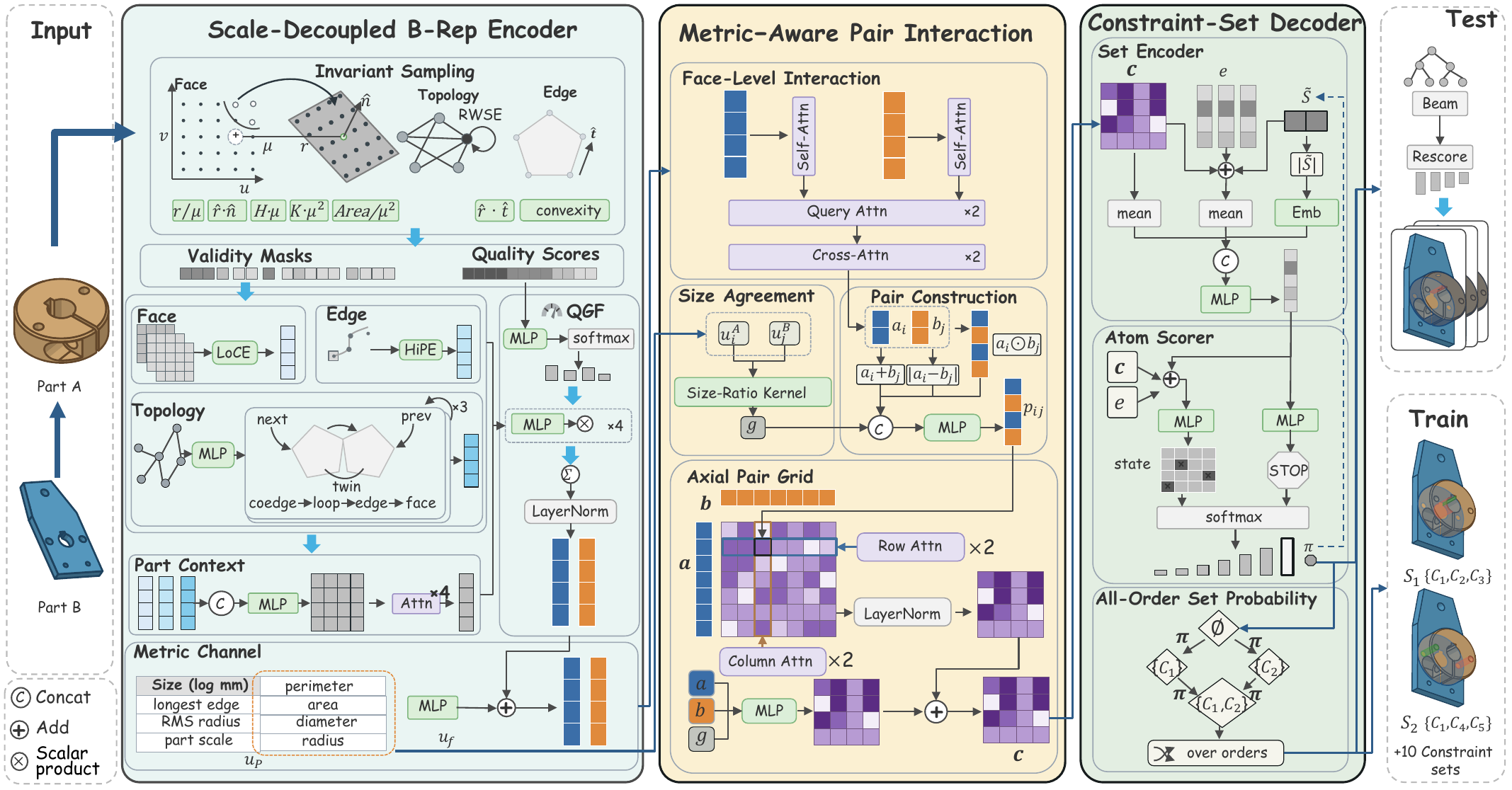}
    \caption{Overview of UniCon.
\textbf{Left:} The Scale-Decoupled B-Rep Encoder fuses four scale-invariant views and restores absolute size via a metric channel.
\textbf{Middle:} The Metric-Aware Pair Interaction jointly models all face pairs using size agreement and axial attention.
\textbf{Right:} The Constraint-Set Decoder marginalizes over all insertion orders and returns the top sets by beam search with exact rescoring at test time.}
\label{fig:method}
\end{figure*}
\section{Method}\label{sec:method}
UniCon addresses the three challenges identified in~\S\ref{sec:intro} with three modules (\cref{fig:method}).
The \textbf{Scale-Decoupled B-Rep Encoder} adds a metric channel of absolute sizes to a scale-invariant shape embedding of each face.
The \textbf{Metric-Aware Pair Interaction} exchanges face features across parts and models all cross-part face pairs jointly via size agreement and axial attention.
The \textbf{Constraint-Set Decoder} decodes each set atom by atom and learns from all verified sets.

\subsection{Scale-Decoupled B-Rep Encoder}\label{sec:method:encoder}
Whether a bore and a shaft can mate depends on their absolute radii, yet normalizing each part by its own scale destroys this comparison.
Shape cues, in contrast, should transfer across sizes.
We therefore factorize each face into a scale-invariant shape embedding and a metric channel, normalizing shape inputs by a per-part scale $\mu_P$, the area-weighted RMS radius of samples about the part centroid $\bar{\mathbf{y}}$,
\begin{equation}
\mu_P = \sqrt{\textstyle\sum_f A_f \sum_{k} \|\mathbf{y}_{fk} - \bar{\mathbf{y}}\|^2 \big/ \bigl(N_p\sum_f A_f\bigr)},
\end{equation}
where $\mathbf{y}_{fk}$ is the $k$-th of $N_p$ sample points on face $f$ with area $A_f$ and centroid $\bar{\mathbf{y}}_f$, and $\bar{\mathbf{y}} = \sum_f A_f \bar{\mathbf{y}}_f / \sum_f A_f$.

The shape embedding is fused from four views by Quality-Gated Fusion (QGF), and all geometric inputs are unit-free and pose-invariant.
For the Face view, the Local Convolutional Encoder (LoCE) encodes a $G{\times}G$ parameter-domain grid ($N_p=G^2$) of per-point descriptors,
\begin{equation}
\boldsymbol{\phi}(\mathbf{y}_{fk}) = \bigl[r_{fk}/\mu_P,\;\hat{r}_{fk}{\cdot}\hat{n}_{fk},\;H_{fk}\mu_P,\;K_{fk}\mu_P^{2}\bigr]^{\top},
\end{equation}
where $r_{fk}$ and $\hat{r}_{fk}$ are the distance and direction from $\bar{\mathbf{y}}$, $\hat{n}_{fk}$ is the normal, and $H_{fk},K_{fk}$ are the mean and Gaussian curvatures.
Two convolutional layers with pooling map these descriptors, the normalized area $A_f/\mu_P^{2}$, and a validity mask $\mathbf{m}_f\in\{0,1\}^{N_p}$ to $\mathbf{v}_{f,\mathrm{face}}\in\mathbb{R}^d$.
For the Topology view, each coedge $\eta$ is initialized with a random-walk structural encoding (RWSE) concatenated to its geometric attributes and updated for three rounds over the coedge graph,
\begin{equation}
\boldsymbol{\zeta}_{\eta}^{(n+1)} = \mathrm{LayerNorm}\!\left(\mathrm{MLP}\!\left( \sum_{\varrho\in\mathcal{R}} \mathbf{W}_{\varrho}\, \boldsymbol{\zeta}_{\varrho(\eta)}^{(n)}\right)\right),
\end{equation}
where $\mathcal{R}=\{\text{self, next, prev, twin}\}$ collects $\eta$ and its neighboring coedges.
Features are then pooled hierarchically to faces, giving $\mathbf{v}_{f,\mathrm{topology}}\in\mathbb{R}^d$.
For the Edge view, edges are sampled uniformly in arc length with the descriptor
\begin{equation}
\boldsymbol{\upsilon}_{ek} = \bigl[\hat{r}_{ek}{\cdot}\hat{t}_{ek},\;\chi_e\bigr]^{\top},
\end{equation}
where $\hat{r}_{ek}$ and $\hat{t}_{ek}$ are the direction from $\bar{\mathbf{y}}$ and the tangent at the $k$-th sample of edge $e$, and $\chi_e\in\{-1,0,+1\}$ is a signed convexity flag.
A Hierarchical Pooling Encoder (HiPE) alternates MLP and pooling from samples to faces, yielding $\mathbf{v}_{f,\mathrm{edge}}\in\mathbb{R}^d$.
These three views are local and cannot relate distant faces within a part.
The Part Context view therefore concatenates the three features of face $f$ into $\mathbf{v}_f$ and applies four-head self-attention over the faces $F_P$ of part $P$,
\begin{equation}
\mathbf{v}_{f,\mathrm{part}}=\mathrm{Attn}\bigl(\{\mathrm{MLP}(\mathbf{v}_{f'})\}_{f'\in F_P}\bigr)_f.
\end{equation}

QGF maps a quality vector $\mathbf{q}=[\mathbf{k}{\odot}\boldsymbol\rho;\,\mathbf{k}]$, which concatenates $n_q$ quality scores $\boldsymbol\rho\in[0,1]^{n_q}$, such as the valid fractions of UV, curvature, and boundary samples, with a mask $\mathbf{k}$ of known entries, to per-face view weights,
\begin{equation}
\mathbf{w} = \mathrm{softmax}\!\left( \mathrm{MLP}(\mathbf{q}) + \boldsymbol\varepsilon \right)\in\mathbb{R}^{4},
\end{equation}
where $\boldsymbol\varepsilon$ removes unavailable views.
The shape embedding $\mathbf{h}_f$ then sums the weighted outputs of the four views $\nu$,
\begin{equation}
\mathbf{h}_f=\mathrm{LayerNorm}\Bigl(\sum_{\nu}w_\nu\,\mathrm{MLP}_\nu\bigl(\mathbf{v}_{f,\nu}\bigr)\Bigr).
\end{equation}

The metric channel restores absolute size from the element-wise log of part- and face-level measurements $\mathbf{u}_P\in\mathbb{R}^{d_P}$ and $\mathbf{u}_f\in\mathbb{R}^{d_f}$, with the log of undefined entries set to zero.
An order descriptor $\boldsymbol\psi_f\in\mathbb{R}^{d_\psi}$ encodes each face's rank among geometrically identical faces,
\begin{equation}
\mathbf{s}_f = \mathbf{h}_f + \mathrm{MLP}(\log[\mathbf{u}_P;\mathbf{u}_f]) + \mathrm{MLP}(\boldsymbol\psi_f).
\end{equation}

\subsection{Metric-Aware Pair Interaction}\label{sec:method:pair}
The encoder sees each part alone, so face features are first exchanged across parts.
We write $\mathbf{s}^A_i,\mathbf{u}^A_i$ for face $i$ of $A$ and $\mathbf{s}^B_j,\mathbf{u}^B_j$ for face $j$ of $B$.
Self-attention shared by both parts refines each part $P\in\{A,B\}$ into $\mathbf{s}^{(0),P}=\mathrm{SelfAttn}(\mathbf{s}^{P})$, and a global and a face-level exchange follow,
\begin{equation}
\begin{gathered}
\mathbf{s}^{(1),P}=\mathrm{Attn}\bigl(\mathbf{s}^{(0),P},\,\mathrm{QueryAttn}(\boldsymbol\Gamma,\mathbf{s}^{(0)})\bigr),\\
\mathbf{s}^{(n+1),P}=\mathrm{CrossAttn}\bigl(\mathbf{s}^{(n),P},\mathbf{s}^{(n),\bar P}\bigr),
\end{gathered}
\end{equation}
where $\mathbf{s}^{(0)}$ holds both parts, learnable relation tokens $\boldsymbol\Gamma$ read it through two QueryAttn layers with fixed keys and values, and every face reads the summary through $\mathrm{Attn}$.
Two rounds of CrossAttn, $n=1,2$, then let every face attend to the other part $\bar P$ and give $\mathbf{a}_i=\mathbf{s}^{(3),A}_i$ and $\mathbf{b}_j=\mathbf{s}^{(3),B}_j$.

For each face pair $(i,j)$, a Size-Ratio Kernel compares absolute radius, diameter, perimeter, and area ($\alpha\in\mathcal{A}$) at $n^{\alpha}_{\lambda}$ bandwidths $\lambda^{\alpha}_m$ from tight to loose tolerance,
\begin{equation}
g^{\alpha,m}_{ij} = \beta^{\alpha}_{ij}\exp\!\left(-\frac{|\log u^{\alpha,A}_i - \log u^{\alpha,B}_j|}{\lambda^{\alpha}_m}\right),
\end{equation}
where $u^{\alpha,A}_i$ is the $\alpha$-th component of $\mathbf{u}^A_i$, $\beta^{\alpha}_{ij}\in\{0,1\}$ masks attributes undefined on either face, and the responses form $\mathbf{g}_{ij}\in\mathbb{R}^{\sum_\alpha n^{\alpha}_{\lambda}}$.
Because the sizes are absolute rather than divided by $\mu_P$, faces of equal size agree even when the two parts differ in overall size, while a common rescaling of both parts leaves the log difference unchanged for radius and area; for diameter and perimeter the logarithm is taken after a fixed offset, so their difference depends on the scale (Appendix~\ref{app:further}).
A first-order term encodes each pair from its own features alone,
\begin{equation}
\mathbf{z}_{ij} = \mathrm{MLP}\bigl([\mathbf{a}_i;\,\mathbf{b}_j;\,\mathbf{g}_{ij}]\bigr).
\end{equation}
As input to axial attention, Pair Construction combines $\mathbf{g}_{ij}$ with symmetric functions of $\mathbf{a}_i$ and $\mathbf{b}_j$,
\begin{equation}
\mathbf{p}_{ij} = \mathrm{MLP}\bigl([\mathbf{a}_i + \mathbf{b}_j;\, |\mathbf{a}_i - \mathbf{b}_j|;\, \mathbf{a}_i \odot \mathbf{b}_j;\, \mathbf{g}_{ij}]\bigr).
\end{equation}

Joint scoring requires each pair to attend to the competing pairs that share a face, so we arrange the pair vectors into a grid $\mathcal{P} \in \mathbb{R}^{M \times N \times d}$ with $\mathcal{P}_{ij}=\mathbf{p}_{ij}$, rows indexing $F_A$ and columns $F_B$.
Two rounds of axial attention, each along rows and then columns, let every pair aggregate context from all other pairs that share face $i$ or face $j$,
\begin{equation}
\boldsymbol{\delta}_{ij} = \mathrm{MLP}_{\mathbf{0}}\!\bigl(\mathrm{LayerNorm}(\mathrm{AxialAttn}(\mathcal{P}))\bigr)_{ij},
\end{equation}
which residually corrects the first-order term $\mathbf{z}_{ij}$ and yields the interaction map read by the decoder,
\begin{equation}
\mathbf{c}_{ij} = \tanh\bigl(\mathbf{z}_{ij} + \boldsymbol{\delta}_{ij}\bigr) \in \mathbb{R}^{d}.
\end{equation}
Zero-initializing the last layer of $\mathrm{MLP}_{\mathbf{0}}$ keeps early training governed by $\mathbf{z}_{ij}$, with $\boldsymbol{\delta}_{ij}$ learned incrementally.

\subsection{Constraint-Set Decoder}\label{sec:method:decoder}
Given the interaction map $\mathbf{c}$, the decoder constructs the constraint set $S\subseteq\mathcal{E}_x$ by selecting atoms $C=(i,j,t,o)$ one at a time, choosing the face pair, type, and orientation of each atom jointly in a single softmax.
At each step, the partial set $\tilde{S}$ of atoms selected so far is summarized into a state
\begin{equation}
\boldsymbol{\sigma}=\mathrm{MLP}([\bar{\mathbf{c}};\mathop{\mathrm{mean}}\limits_{\makebox[0pt]{$\scriptstyle C\in\tilde{S}$}}\tanh(\mathbf{c}_{ij}{+}\mathbf{e}_C);\mathrm{Emb}(|\tilde{S}|)]),
\end{equation}
where $\bar{\mathbf{c}}$ averages $\mathbf{c}$ over all pairs and $\mathbf{e}_C$ embeds the joint type-orientation label $(t,o)$.
Each candidate $C\in\mathcal{E}_x\setminus\tilde{S}$ (\S\ref{sec:setup}), that is, each atom not yet selected, is scored as
\begin{equation}
\ell_{C}=\mathrm{MLP}\bigl(\tanh(\boldsymbol{\sigma}+\mathbf{c}_{ij}+\mathbf{e}_C+\mathbf{r}_C)\bigr),
\end{equation}
where $\mathbf{r}_C$ averages embedded same-part geometric relations between the faces of $C$ and those of each atom already in $\tilde{S}$, and every mean over an empty $\tilde{S}$ is zero.
A \textsc{Stop} logit $\ell_{\textsc{Stop}}=\mathrm{MLP}(\boldsymbol{\sigma})$ ends the set at any step, and a softmax over $\{\ell_C\}_{C\in\mathcal{E}_x\setminus\tilde{S}}$ and $\ell_{\textsc{Stop}}$ yields the policy $\pi_{\tilde{S}}$.

Since a constraint set is unordered, we define its probability by marginalizing over all $|S|!$ insertion orders.
Let $\Pi(S)$ denote the orderings $\boldsymbol{\omega}=(C_1,\dots,C_{|S|})$ of $S$, and let $\tilde{S}_n=\{C_1,\dots,C_{n-1}\}$ be the partial set before step $n$, with $\tilde{S}_1=\varnothing$.
An ordering terminated by \textsc{Stop} has probability
\begin{equation}
p_\theta(\boldsymbol{\omega}\mid x)=\prod_{n=1}^{|S|}\pi_{\tilde{S}_n}(C_n)\cdot\pi_{S}(\textsc{Stop}),
\end{equation}
and the set probability sums over all orderings,
\begin{equation}
p_\theta(S\mid x)=\sum_{\boldsymbol{\omega}\in\Pi(S)}p_\theta(\boldsymbol{\omega}\mid x).
\end{equation}
Since $\boldsymbol{\sigma}$ and $\mathbf{r}_C$ average over $\tilde{S}$, the policy depends only on its content, so orderings reaching the same subset share one state, and a subset-lattice dynamic program computes the sum exactly with one decoder evaluation per subset, at most 16 as our verified sets have $|S|\le4$ (Proposition~\ref{prop:lattice-dp}).

During training, we minimize the set-level objective of Eq.~\eqref{eq:obj}, which rewards probability mass on any verified set rather than only on one arbitrary reference set.
At test time, beam search over orderings produces a short list $\mathcal{B}$ of candidate constraint sets.
Since a beam score covers only one ordering of a set and thus underestimates $p_\theta(S\mid x)$, we deduplicate $\mathcal{B}$, drop the empty set, and rescore each remaining set exactly with the subset-lattice DP, returning
\begin{equation}
\hat{S}_1,\dots,\hat{S}_K=\operatorname*{top\text{-}\mathit{K}}_{S\in\mathcal{B}}\,p_\theta(S\mid x).
\end{equation}

\begin{table*}[!t]
    \centering
    \caption{Results on 2{,}733 test pairs with at most 100 faces per part. Scores are percentages from one run per learned method (seed~42). Hit@5 is the primary metric. Underlining marks the best baseline in each column and bold marks the best overall result. RT-MLE and MR-MLE are UniCon variants with alternative objectives. $\dagger$ denotes adaptation from a related CAD task.}
    \label{tab:main}
    \small
    \setlength{\tabcolsep}{7pt}
    \renewcommand{\arraystretch}{1.1}
    \begin{tabular}{l*{9}{r}}
        \toprule
        \multirow{2}{*}{\textbf{Method}}
        & \multicolumn{3}{c}{\textbf{Hit@$K$}}
        & \multicolumn{3}{c}{\textbf{CoverAcc@$K$}}
        & \multicolumn{3}{c}{\textbf{BestSetF1@$K$}} \\
        \cmidrule(lr){2-4}\cmidrule(lr){5-7}\cmidrule(lr){8-10}
        & 1 & 3 & 5 & 1 & 3 & 5 & 1 & 3 & 5 \\
        \midrule
        \rowcolor{tabgray}\multicolumn{10}{l}{\textit{Non-learning baselines}} \\
        \rowcolor{tabgray}GRM
        & 0.00 & 0.07 & 0.07 & 7.06 & 8.12 & 8.42 & 9.42 & 11.00 & 11.17 \\
        \rowcolor{tabgray}NN-Transfer
        & 2.63 & 3.00 & 3.11 & 4.17 & 4.65 & 4.76 & 9.47 & 10.44 & 10.55 \\
        \midrule
        \rowcolor{tabgreen}\multicolumn{10}{l}{\textit{CAD joint prediction}} \\
        \rowcolor{tabgreen}JoinABLe$^\dagger$~\cite{Willis2022Joinable}
        & 9.33 & 16.14 & 19.98 & 10.83 & 16.94 & 21.33 & 31.65 & 49.07 & 56.36 \\
        \midrule
        \rowcolor{tabblue}\multicolumn{10}{l}{\textit{Strategies for learning from multiple valid answers}} \\
        \rowcolor{tabblue}AAGNet+BCE~\cite{Wu2024AAGNet}
        & 8.27 & 14.71 & 19.14 & 9.59 & 15.99 & 21.08 & 28.21 & 46.18 & 54.18 \\
        \rowcolor{tabblue}DETR-Set~\cite{Carion2020End}
        & 15.33 & 29.16 & 36.70 & 26.49 & 40.21 & 47.35 & 42.93 & 55.85 & 61.98 \\
        \rowcolor{tabblue}Union-BCE
        & 14.20 & 33.22 & 41.46 & 20.31 & 38.20 & 47.27 & 47.96 & 64.39 & 70.70 \\
        \rowcolor{tabblue}CVAE~\cite{Kihyuk2015Learning}
        & 17.27 & 35.89 & 44.57 & 19.21 & 37.80 & 46.29 & 48.58 & 65.35 & 71.97 \\
        \rowcolor{tabblue}MCL~\cite{Abner2012Multiple}
        & 29.53 & 52.29 & 60.81 & 31.72 & 54.12 & 62.61 & 51.87 & 71.13 & 77.62 \\
        \rowcolor{tabblue}CC~\cite{Read2011Classifier}
        & 29.93 & 53.38 & 61.98 & 32.42 & 55.36 & 63.85 & 51.88 & 71.51 & 77.73 \\
        \rowcolor{tabblue}Hard-EM~\cite{Min2019Discrete}
        & \underline{31.87} & \underline{55.36} & \underline{66.74} & \underline{34.65} & \underline{57.45} & \underline{68.46} & \underline{53.36} & \underline{72.18} & \underline{79.69} \\
        \midrule
        \rowcolor{tabcream}\multicolumn{10}{l}{\textit{Our method}} \\
        \rowcolor{tabcream}MR-MLE
        & 31.69 & 54.52 & 64.36 & 34.39 & 56.53 & 66.01 & 53.71 & 72.08 & 78.76 \\
        \rowcolor{tabcream}RT-MLE
        & 31.91 & 56.93 & 65.46 & 35.16 & 59.42 & 67.62 & 54.48 & 73.42 & 79.38 \\
        \rowcolor{tabcream}UniCon (ours)
        & \textbf{33.70} & \textbf{58.32} & \textbf{69.12} & \textbf{36.77} & \textbf{60.48} & \textbf{71.13} & \textbf{54.65} & \textbf{73.84} & \textbf{81.63} \\
        \bottomrule
    \end{tabular}
\end{table*}

\section{Experiments}
\label{sec:experiments}

We address seven research questions, first comparing UniCon with baselines (RQ1) and measuring each module's contribution (RQ2).
We then analyze design choices within the encoder (RQ3), pair interaction (RQ4), and decoder (RQ5).
Finally, we test transfer to other B-Rep tasks (RQ6) and visualize the equivalent sets UniCon recovers (RQ7).

\begin{figure*}[t]
    \centering
    \begin{subfigure}[t]{0.3\textwidth}
        \centering
        \includegraphics[width=\linewidth]{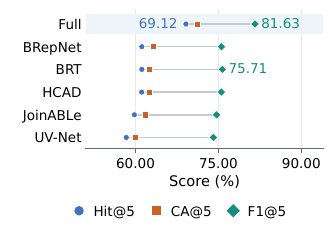}
        \caption{Encoder replacement~\cite{Jayaraman2021UvNet,Lambourne2021BrepNET,Colligan2022Hierarchical,Willis2022Joinable,Zou2025Bringing}.}
        \label{fig:rq2_encoder}
    \end{subfigure}\hfill
    \begin{subfigure}[t]{0.32\textwidth}
        \centering
        \includegraphics[width=\linewidth]{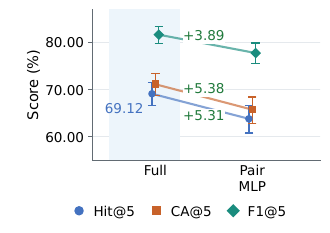}
        \caption{Pair interaction replacement.}
        \label{fig:rq2_matching}
    \end{subfigure}\hfill
    \begin{subfigure}[t]{0.32\textwidth}
        \centering
        \includegraphics[width=\linewidth]{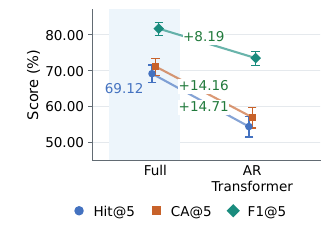}
        \caption{Decoder replacement.}
        \label{fig:rq2_decoding}
    \end{subfigure}
    \caption{Whole-module replacement (RQ2):
(a) five B-Rep encoders, (b) independent pair MLP, (c) autoregressive pointer Transformer.
Hit@5/CA@5/F1@5: Hit/CoverAcc/BestSetF1 at top-5.
Green values give the gap to Full. All runs use seed~42. Full is the model of Table~\ref{tab:main}; the variants are retrained under the original ablation configuration, each with its own checkpoint.
Error bars: assembly-clustered bootstrap 95\% CI.}
    \label{fig:ablation}
\end{figure*}
\begin{figure*}[!t]
    \centering
    \captionsetup[subfigure]{font=footnotesize}
    \begin{subfigure}[t]{0.24\textwidth}
        \centering
        \includegraphics[width=\linewidth]{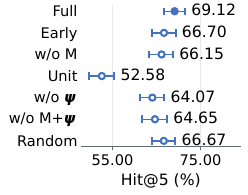}
        \caption{RQ3: Hit@5 per variant.}
        \label{fig:rq3_variants}
    \end{subfigure}\hfill
    \begin{subfigure}[t]{0.24\textwidth}
        \centering
        \includegraphics[width=\linewidth]{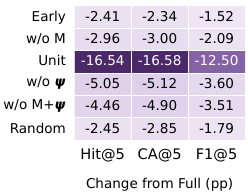}
        \caption{RQ3: change from Full.}
        \label{fig:rq3_metrics}
    \end{subfigure}\hfill
    \begin{subfigure}[t]{0.24\textwidth}
        \centering
        \includegraphics[width=\linewidth]{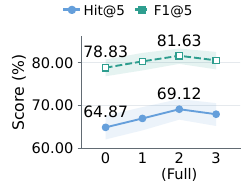}
        \caption{RQ4: axial attention.}
        \label{fig:rq4_axial_rounds}
    \end{subfigure}\hfill
    \begin{subfigure}[t]{0.24\textwidth}
        \centering
        \includegraphics[width=\linewidth]{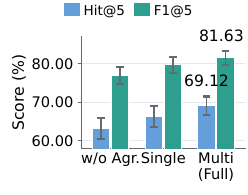}
        \caption{RQ4: size agreement.}
        \label{fig:rq4_agreement}
    \end{subfigure}

    \medskip
    \begin{subfigure}[t]{0.48\textwidth}
        \centering
        \includegraphics[width=\linewidth]{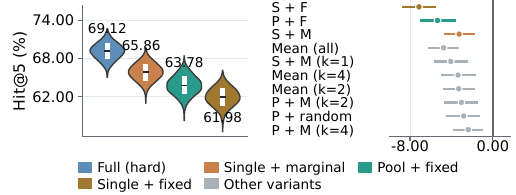}
        \caption{RQ5: objective.}
        \label{fig:rq5_objective_hit5}
    \end{subfigure}\hfill
    \begin{subfigure}[t]{0.24\textwidth}
        \centering
        \includegraphics[width=\linewidth]{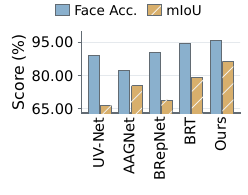}
        \caption{RQ6: face segmentation.}
        \label{fig:rq6_fusion360}
    \end{subfigure}\hfill
    \begin{subfigure}[t]{0.24\textwidth}
        \centering 
        \includegraphics[width=\linewidth]{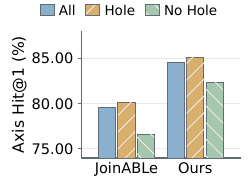}
        \caption{RQ6: joint prediction.}
        \label{fig:rq6_joinable}
    \end{subfigure}
    \caption{Components (RQ3 to RQ5) and transfer (RQ6).
(a,b) Unit: constant physical scale. Early: early metric injection. M: metric channel. Random: random inputs.
(d) Agr.: size agreement. Single/Multi: one/several bandwidths.
(a--e) Full and variants use the configurations in Fig.~\ref{fig:ablation}.
(e) Full = P+M. S/P: single target/full pool. F/M: fixed/marginalized order. $k$: sets kept per pair.
Hit@5/CA@5/F1@5: Hit/CoverAcc/BestSetF1 at top-5.
Error bars as in Fig.~\ref{fig:ablation}; in (e), right: paired difference from Full.}
    \label{fig:component}
\end{figure*}

\subsection{Experimental Setup}
\label{sec:exp_setup}
\paragraph{Datasets and Metrics.}
The full corpus contains 32{,}955 part pairs covering 3.30M constraint combinations, re-processed from existing B-Rep assembly corpora and split 8:1:1 into training, validation, and test partitions; the constraint-prediction results below use the 2{,}733 test pairs with at most 100 faces per part.
Each pair $x$ comes with a pool $\mathcal{G}_x$ of verified constraint sets (\S\ref{sec:setup}), and predictions are scored only against it without a solver.
We report Hit@$K$, CoverAcc@$K$ (which also accepts supersets of a pool member), and BestSetF1@$K$ for $K\in\{1,3,5\}$, with Hit@5 as the primary metric (Appendix~\ref{app:metrics}).
RQ6 additionally uses JoinABLe joint prediction~\cite{Willis2022Joinable} and Fusion~360 face segmentation~\cite{Lambourne2021BrepNET} with their original splits and metrics.

\subsection{Baselines}
\label{sec:baselines}

We compare with three groups of baselines that share our split, part-pair inputs, and top-5 protocol (Appendix~\ref{sec:app:baselines}).
Non-learning baselines include Geometric Rule Matching (GRM) and Nearest-Neighbor Constraint Transfer (NN-Transfer).
The CAD joint prediction baseline is JoinABLe~\cite{Willis2022Joinable}, adapted to predict constraint sets.
Strategies for learning from multiple valid answers include Union-BCE, Classifier Chain (CC)~\cite{Read2011Classifier}, Hard-EM~\cite{Min2019Discrete}, MCL~\cite{Abner2012Multiple}, DETR-Set~\cite{Carion2020End}, CVAE~\cite{Kihyuk2015Learning}, and AAGNet+BCE~\cite{Wu2024AAGNet}.
We also report two UniCon variants trained with other objectives, using one random verified set per step (RT-MLE) or the mean log-likelihood over all verified sets (MR-MLE).

\paragraph{Implementation Details.}
All learned methods use a face embedding dimension of $d=256$, and the Face view samples a $G{\times}G$ grid with $G=10$ ($N_p=100$).
Models are trained for 200 epochs with AdamW (peak learning rate $2{\times}10^{-4}$, weight decay $10^{-3}$, 5-epoch warmup, cosine decay), a global batch of 32, and BF16 mixed precision on four NVIDIA A100 GPUs.
Each learned method uses the EMA checkpoint with the best validation Hit@5.
Inference uses beam width 32, exactly rescores up to 11 distinct sets with the subset-lattice DP, and returns the top five, so a set below fifth by beam score can still be returned.

\subsection{Main Results (RQ1)}
\label{sec:main_results}

On the test partition, UniCon outperforms all ten baselines on every metric (Table~\ref{tab:main}).
UniCon reaches 69.12\% Hit@5, 2.38 points above Hard-EM (66.74\%). Its CoverAcc@5 and BestSetF1@5 reach 71.13\% and 81.63\%, respectively.
Non-learning baselines stay below 4\% Hit@5, and GRM reaches 8.42\% CoverAcc@5 and 0.07\% Hit@5, so its predictions more often contain a verified set than match one exactly.
Comparing training objectives, one fixed target (CC) gives 61.98\% Hit@5, mean log-likelihood objectives over verified sets reach 64.36\% (MR-MLE) and 65.46\% (RT-MLE), and UniCon's set-level objective with order marginalization reaches 69.12\%.
Methods that score atoms independently (JoinABLe, Union-BCE, and AAGNet+BCE) stay at or below 41.46\% Hit@5, suggesting that each atom should be chosen in the context of the others.

\begin{figure*}[!t]
    \centering
    \begin{subfigure}[t]{0.49\textwidth}
        \centering
        \includegraphics[width=\linewidth]{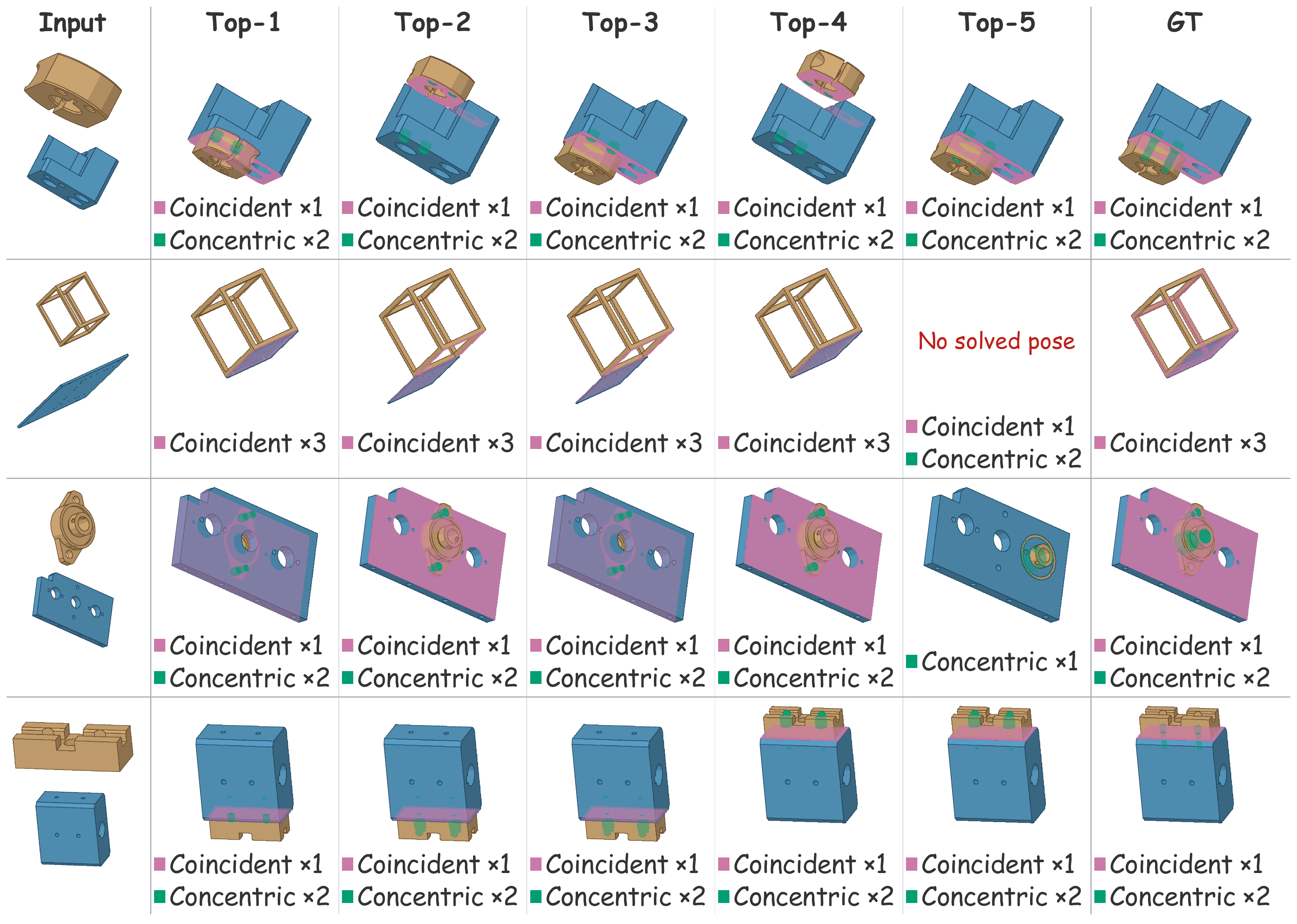}
        \caption{Top-5 sets predicted by UniCon.}
        \label{fig:rq7_topk}
    \end{subfigure}\hfill
    \begin{subfigure}[t]{0.49\textwidth}
        \centering
        \includegraphics[width=\linewidth]{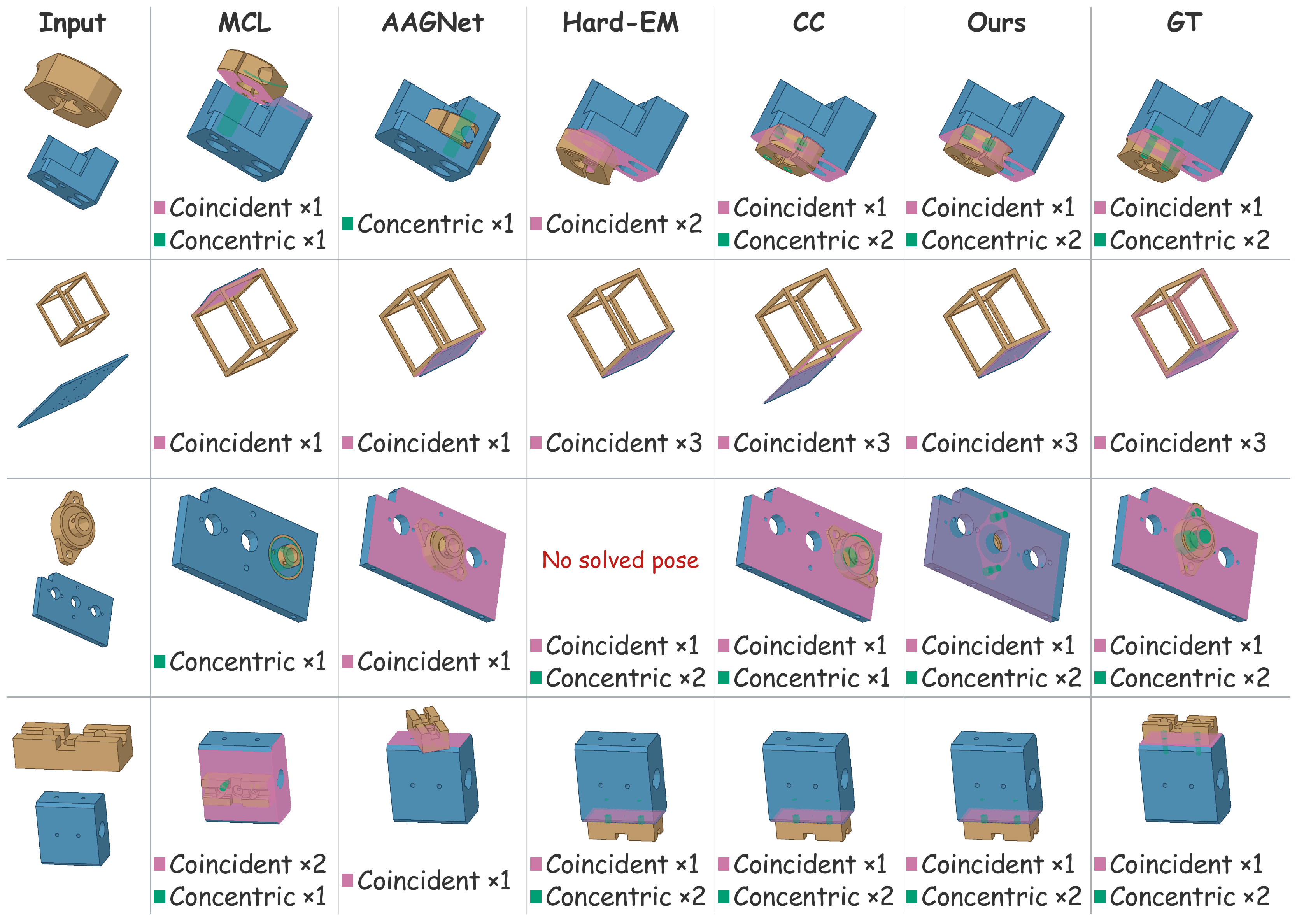}
        \caption{Top-1 sets predicted by different methods.}
        \label{fig:rq7_models}
    \end{subfigure}
    \caption{Qualitative results on test pairs (RQ7).
    Each set is solved into a relative pose, and its atoms are drawn as face pairs (pink: Coincident, green: Concentric).
    GT is the recorded set, AAGNet denotes AAGNet+BCE, and no solved pose means the set is inconsistent.}
    \label{fig:rq7}
\end{figure*}
\subsection{Ablation Study (RQ2)}
\label{sec:ablation}

We replace one module at a time with a standard counterpart (Fig.~\ref{fig:ablation}).
RQ2 to RQ5 use the same 2{,}733 test pairs and seed~42 as Table~\ref{tab:main}, and compare against the same Full model; each variant is trained separately and has its own checkpoint.
Replacing the encoder with five evaluated B-Rep encoders, the pair interaction with an independent pair MLP, or the decoder with an autoregressive pointer Transformer lowers Hit@5 by 7.98 to 10.79, 5.31, and 14.71 points, respectively.
All three metrics decline, so each module contributes.
The replacements are not parameter-matched, the encoder swap also changes input preprocessing, and the decoder swap changes the objective and search.
The decoder swap causes the largest Hit@5 drop, so set-level decoding with its objective matters most.

\subsection{Scale-Decoupled B-Rep Encoder (RQ3)}
\label{sec:rq3}

Fixing the physical scale to a constant with the architecture unchanged (Unit) costs 16.54 points of Hit@5 (Fig.~\ref{fig:component}\subref{fig:rq3_metrics}).
Unit is the largest drop on every metric, 16.58 points of CoverAcc@5 and 12.50 of BestSetF1@5.
The two injections are complementary: alone, $\boldsymbol\psi_f$ gains 1.50 points over the plain encoder (w/o M+$\boldsymbol\psi$) and the metric channel loses 0.59, yet together they add 4.46 (Fig.~\ref{fig:component}\subref{fig:rq3_variants}).
Earlier metric injection (Early) costs 2.41 points.

\subsection{Metric-Aware Pair Interaction (RQ4)}
\label{sec:rq4}

Removing axial attention costs 4.24 points of Hit@5 and lowers every metric, so each pair benefits from seeing the competing pairs that share its faces (Fig.~\ref{fig:component}\subref{fig:rq4_axial_rounds}).
One or three rounds trail the default two by 2.16 and 1.17 points, and the count was not reselected on the test set.
Removing size agreement costs more, 5.89 points of Hit@5 and 4.51 of BestSetF1@5 (Fig.~\ref{fig:component}\subref{fig:rq4_agreement}).
A single bandwidth with the same parameter count reaches 66.30\% Hit@5, 2.82 points below the multi-bandwidth model and about half of this gap; comparing face sizes at several tolerances is therefore necessary.

\subsection{Constraint-Set Decoder (RQ5)}
\label{sec:rq5}

We train the same model on one target set (Single) or the full pool (Pool), with a fixed or marginalized order (Fig.~\ref{fig:component}\subref{fig:rq5_objective_hit5}).
Order marginalization adds 3.88 points of Hit@5 for Single and 5.34 for Pool, and the pool adds 1.79 under a fixed order.
When each training pair keeps only $k$ random verified sets, Hit@5 rises from 65.06\% at $k{=}1$ to 66.08\% at $k{=}2$ and 69.12\% with the full pool.
This agrees with Proposition~\ref{prop:pool}, under which a larger pool tightens the bound on the negative log-likelihood of the recorded classes.

\subsection{Transfer to Other B-Rep Tasks (RQ6)}
\label{sec:rq6}

We test whether our encoder transfers to two other B-Rep tasks (Figs.~\ref{fig:component}\subref{fig:rq6_fusion360} and~\ref{fig:component}\subref{fig:rq6_joinable}).
Each task keeps its original head, loss, and split. We report one seed-42 run per task for our encoder and published overall scores for the baselines.
On Fusion~360 face segmentation~\cite{Lambourne2021BrepNET}, it reaches 95.90\% face accuracy and 86.38\% mIoU, above BRT~\cite{Zou2025Bringing} at 94.48\% and 79.23\%, with the larger gain on mIoU.
On JoinABLe joint-axis prediction~\cite{Willis2022Joinable}, it raises axis Hit@1 from 79.53\% to 84.58\%, and the gain holds on both the Hole and No Hole subsets.
The scale-decoupled face features are thus also useful beyond constraint prediction.

\subsection{Qualitative Results (RQ7)}
\label{sec:rq7}

Figure~\ref{fig:rq7}\subref{fig:rq7_topk} shows the top-5 sets of UniCon for four test pairs.
Most sets keep the recorded constraint types but select different face pairs.
Errors appear at low ranks, as inconsistent or under-constrained sets.
In Fig.~\ref{fig:rq7}\subref{fig:rq7_models}, AAGNet+BCE predicts one atom per pair and MCL at most two for three pairs, leaving the pose under-constrained.
Hard-EM gives wrong types for the first pair and an inconsistent set for the third, and CC misses one Concentric atom on the third.
Only UniCon matches the recorded constraint types for all four pairs, each with a solved pose.

\section{Conclusion}
\label{sec:conclusion}

We cast assembly constraint prediction between two B-Rep parts as predicting a set of atoms whose valid answers form a pool of verified sets.
UniCon combines a Scale-Decoupled B-Rep Encoder, a Metric-Aware Pair Interaction, and a Constraint-Set Decoder trained by marginalizing over the pool.
On 2{,}733 held-out pairs, it surpasses ten baselines on every metric and reaches 69.12\% Hit@5.
Ablations show that absolute size, multi-tolerance size agreement, and marginalization over orders and sets each contribute.
The encoder also improves Fusion~360 face segmentation and JoinABLe joint-axis prediction.
Two limitations remain.
Five candidates cannot expose every member of a large pool, and pools are not exhaustive, so valid predictions outside them get no credit.
Future work will extend UniCon to more constraint types and multi-part assemblies.



{
    \small
    \bibliographystyle{ieeenat_fullname}
    \bibliography{main}

\begin{thebibliography}{95}
\providecommand{\natexlab}[1]{#1}
\providecommand{\url}[1]{\texttt{#1}}
\expandafter\ifx\csname urlstyle\endcsname\relax
  \providecommand{\doi}[1]{doi: #1}\else
  \providecommand{\doi}{doi: \begingroup \urlstyle{rm}\Url}\fi

\bibitem[Ballegeer and Benoit(2026{\natexlab{a}})]{Ballegeer2026FoV}
Matteo Ballegeer and Dries~F. Benoit.
\newblock {FoV-Net: Rotation-Invariant CAD B-rep Learning via Field-of-View Ray
  Casting}.
\newblock In \emph{CVPR}, pages 3024--3034, 2026{\natexlab{a}}.

\bibitem[Ballegeer and Benoit(2026{\natexlab{b}})]{Ballegeer2026SO3}
Matteo Ballegeer and Dries~F. Benoit.
\newblock {SO(3)-Equivariant Learning on CAD Boundary Representations}.
\newblock \emph{arXiv preprint arXiv:2611.05449}, 2026{\natexlab{b}}.

\bibitem[Bao et~al.(2026)Bao, Wu, Xiang, Liu, Liu, Dong, Liu, and
  Wang]{Bao2026PART}
Ruchao Bao, Wenzheng Wu, Chucheng Xiang, Zhongyuan Liu, Yuan Liu, Jinxin Dong,
  Ligang Liu, and Ziqi Wang.
\newblock {PART: Learning 3D Part Assembly and Retrieval with Transformers}.
\newblock \emph{arXiv preprint arXiv:2609.19872}, 2026.

\bibitem[Bekker and Davis(2020)]{Bekker2020Learning}
Jessa Bekker and Jesse Davis.
\newblock {Learning from positive and unlabeled data: a survey}.
\newblock \emph{Mach. Learn.}, 109\penalty0 (4):\penalty0 719--760, 2020.

\bibitem[Bengio et~al.(2021)Bengio, Jain, Korablyov, Precup, and
  Bengio]{Bengio2021Flow}
Emmanuel Bengio, Moksh Jain, Maksym Korablyov, Doina Precup, and Yoshua Bengio.
\newblock {Flow Network based Generative Models for Non-Iterative Diverse
  Candidate Generation}.
\newblock In \emph{NeurIPS}, pages 27381--27394, 2021.

\bibitem[Bengio et~al.(2023)Bengio, Lahlou, Deleu, Hu, Tiwari, and
  Bengio]{Bengio2023GFlowNet}
Yoshua Bengio, Salem Lahlou, Tristan Deleu, Edward~J. Hu, Mo Tiwari, and
  Emmanuel Bengio.
\newblock {GFlowNet Foundations}.
\newblock \emph{JMLR}, 24\penalty0 (210):\penalty0 1--55, 2023.

\bibitem[Berant et~al.(2013)Berant, Chou, Frostig, and
  Liang]{Berant2013Semantic}
Jonathan Berant, Andrew Chou, Roy Frostig, and Percy Liang.
\newblock {Semantic Parsing on {F}reebase from Question-Answer Pairs}.
\newblock In \emph{EMNLP}, pages 1533--1544, 2013.

\bibitem[Bettig and Hoffmann(2011)]{Bettig2011Geometric}
Bernhard Bettig and Christoph~M. Hoffmann.
\newblock {Geometric Constraint Solving in Parametric Computer-Aided Design}.
\newblock \emph{ASME JCISE}, 11\penalty0 (2):\penalty0 021001, 2011.

\bibitem[Carion et~al.(2020)Carion, Massa, Synnaeve, Usunier, Kirillov, and
  Zagoruyko]{Carion2020End}
Nicolas Carion, Francisco Massa, Gabriel Synnaeve, Nicolas Usunier, Alexander
  Kirillov, and Sergey Zagoruyko.
\newblock {End-to-End Object Detection with Transformers}.
\newblock In \emph{ECCV}, pages 213--229, 2020.

\bibitem[Casey et~al.(2025)Casey, Zhang, Ishida, Thompson, Khasahmadi,
  Lambourne, Jayaraman, and Willis]{Casey2025Aligning}
Evan Casey, Tianyu Zhang, Shu Ishida, John~Roger Thompson, Amir Khasahmadi,
  Joseph~George Lambourne, Pradeep~Kumar Jayaraman, and Karl~D.D. Willis.
\newblock {Aligning Constraint Generation with Design Intent in Parametric
  CAD}.
\newblock In \emph{ICCV}, pages 8613--8622, 2025.

\bibitem[Chen et~al.(2026)Chen, Fu, Hei, Liu, Chen, Xie, Fan, and
  Cai]{Chen2026CADMate}
Jiali Chen, DingBa Fu, Xusen Hei, Yuhang Liu, Yiyang Chen, Jiayuan Xie, Wenqi
  Fan, and Yi Cai.
\newblock {{CADM}ate: Generating {CAD} Assembly Plan with Geometric
  Chain-of-Thought and Spatial Physical Rewards}.
\newblock In \emph{ACL}, pages 18324--18348, 2026.

\bibitem[Chen et~al.(2022)Chen, Li, Turpin, Jacobson, and Garg]{Chen2022Neural}
Yun-Chun Chen, Haoda Li, Dylan Turpin, Alec Jacobson, and Animesh Garg.
\newblock {Neural Shape Mating: Self-Supervised Object Assembly With
  Adversarial Shape Priors}.
\newblock In \emph{CVPR}, pages 12724--12733, 2022.

\bibitem[Cheng et~al.(2026)Cheng, Zhai, Xu, Cheng, Fan, Feng, and
  Zeng]{Cheng2026Design}
Xi Cheng, Chenxi Zhai, Jie Xu, Hang Cheng, Mingyu Fan, Pingfa Feng, and Long
  Zeng.
\newblock {A Design-Intent-Preserving Agent Harness for Parametric CAD
  Modeling}.
\newblock \emph{arXiv preprint arXiv:2609.22688}, 2026.

\bibitem[Cobbe et~al.(2021)Cobbe, Kosaraju, Bavarian, Chen, Jun, Kaiser,
  Plappert, Tworek, Hilton, Nakano, Hesse, and Schulman]{Cobbe2021Training}
Karl Cobbe, Vineet Kosaraju, Mohammad Bavarian, Mark Chen, Heewoo Jun, Lukasz
  Kaiser, Matthias Plappert, Jerry Tworek, Jacob Hilton, Reiichiro Nakano,
  Christopher Hesse, and John Schulman.
\newblock {Training Verifiers to Solve Math Word Problems}.
\newblock arXiv preprint arXiv:2110.14168, 2021.

\bibitem[Colligan et~al.(2022)Colligan, Robinson, Nolan, Hua, and
  Cao]{Colligan2022Hierarchical}
Andrew~R. Colligan, Trevor~T. Robinson, Declan~C. Nolan, Yang Hua, and Weijuan
  Cao.
\newblock {Hierarchical CADNet: Learning from B-Reps for Machining Feature
  Recognition}.
\newblock \emph{Comput.-Aided Des.}, 147:\penalty0 103226, 2022.

\bibitem[Cour et~al.(2011)Cour, Sapp, and Taskar]{Cour2011Learning}
Timothee Cour, Ben Sapp, and Ben Taskar.
\newblock {Learning from Partial Labels}.
\newblock \emph{JMLR}, 12\penalty0 (42):\penalty0 1501--1536, 2011.

\bibitem[da~Silva et~al.(2026)da~Silva, Mesquita, and
  Lahlou]{Silva2026Particle}
Tiago da Silva, Diego Mesquita, and Salem Lahlou.
\newblock {Particle {GFlowNets}: Rethinking Generative Marginalization Models}.
\newblock In \emph{UAI}, pages 6366--6383, 2026.

\bibitem[Dai et~al.(2026)Dai, Pan, Tang, and Gao]{Dai2026Automatic}
Ziheng Dai, Wanbin Pan, Zhihong Tang, and Shuming Gao.
\newblock {Automatic assembly modeling through attention-based assembly feature
  mate prediction and assembly feature pattern recognition}.
\newblock \emph{arXiv preprint arXiv:2610.14633}, 2026.

\bibitem[Dietterich et~al.(1997)Dietterich, Lathrop, and
  Lozano-P{\'{e}}rez]{Dietterich1997Solving}
Thomas~G. Dietterich, Richard~H. Lathrop, and Tom{\'{a}}s Lozano-P{\'{e}}rez.
\newblock {Solving the multiple instance problem with axis-parallel
  rectangles}.
\newblock \emph{Artif. Intell.}, 89\penalty0 (1--2):\penalty0 31--71, 1997.

\bibitem[Dong et~al.(2026{\natexlab{a}})Dong, Chenbo, Li, and Wu]{Dong2026MUSE}
Xiaoyu Dong, Zeng Chenbo, Zhi Li, and Xiao-Ming Wu.
\newblock {MUSE: Benchmarking Assembly Structure and Interface Geometry in
  Multi-Component Text-to-CAD Generation}.
\newblock \emph{arXiv preprint arXiv:2605.28579}, 2026{\natexlab{a}}.

\bibitem[Dong et~al.(2026{\natexlab{b}})Dong, Zou, Li, Deng, Zhou, Yang, Cai,
  Wen, Cai, and Shi]{Dong2026AssemCAD}
Yurui Dong, Shu Zou, Siqi Li, Nianchen Deng, Hongbin Zhou, Xuemeng Yang,
  Pinlong Cai, Licheng Wen, Xinyu Cai, and Botian Shi.
\newblock {ASSEMCAD: Production-Ready CAD Assembly Generation from Natural
  Language}.
\newblock \emph{arXiv preprint arXiv:2607.05123}, 2026{\natexlab{b}}.

\bibitem[Du et~al.(2026)Du, Sun, Xi, and Li]{Du2026CIT}
Yali Du, Hui Sun, San-Zhuo Xi, and Ming Li.
\newblock {CIT-CAD: Constraint Intent Tree-based CAD Code Generation and
  Verification}.
\newblock \emph{arXiv preprint arXiv:2609.07434}, 2026.

\bibitem[Errandonea et~al.(2026)Errandonea, Mazuelas, Lozano, and
  Dasgupta]{Errandonea2026Learnability}
Nicol{\'a}s~A. Errandonea, Santiago Mazuelas, Jose~A. Lozano, and Sanjoy
  Dasgupta.
\newblock {Learnability with Partial Labels and Adaptive Nearest Neighbors}.
\newblock In \emph{AISTATS}, pages 3439--3447, 2026.

\bibitem[Feng et~al.(2020)Feng, Lv, Han, Xu, Niu, Geng, An, and
  Sugiyama]{Feng2020Provably}
Lei Feng, Jiaqi Lv, Bo Han, Miao Xu, Gang Niu, Xin Geng, Bo An, and Masashi
  Sugiyama.
\newblock {Provably Consistent Partial-Label Learning}.
\newblock In \emph{NeurIPS}, pages 10948--10960, 2020.

\bibitem[Fischler and Bolles(1981)]{Fischler1981Random}
Martin~A. Fischler and Robert~C. Bolles.
\newblock {Random sample consensus: a paradigm for model fitting with
  applications to image analysis and automated cartography}.
\newblock \emph{Commun. ACM}, 24\penalty0 (6):\penalty0 381--395, 1981.

\bibitem[Ganin et~al.(2021)Ganin, Bartunov, Li, Keller, and
  Saliceti]{Ganin2021Computer}
Yaroslav Ganin, Sergey Bartunov, Yujia Li, Ethan Keller, and Stefano Saliceti.
\newblock {Computer-Aided Design as Language}.
\newblock In \emph{NeurIPS}, pages 5885--5897, 2021.

\bibitem[Giannone et~al.(2026)Giannone, Doris, Nobari, Xu, Srivastava, and
  Ahmed]{Giannone2026GIFT}
Giorgio Giannone, Anna~C. Doris, Amin~Heyrani Nobari, Kai Xu, Akash Srivastava,
  and Faez Ahmed.
\newblock {{GIFT}: Bootstrapping Image-to-{CAD} Program Synthesis via Geometric
  Feedback}.
\newblock In \emph{ICML}, pages 34961--34995, 2026.

\bibitem[Gong et~al.(2025)Gong, Bisht, and Xu]{Gong2025Conformal}
Xiuwen Gong, Nitin Bisht, and Guandong Xu.
\newblock {Conformal Prediction for Partial Label Learning}.
\newblock In \emph{AAAI}, pages 16862--16870, 2025.

\bibitem[Guu et~al.(2017)Guu, Pasupat, Liu, and Liang]{Guu2017Language}
Kelvin Guu, Panupong Pasupat, Evan Liu, and Percy Liang.
\newblock {From Language to Programs: Bridging Reinforcement Learning and
  Maximum Marginal Likelihood}.
\newblock In \emph{ACL}, pages 1051--1062, 2017.

\bibitem[Guzm{\'a}n-Rivera et~al.(2012)Guzm{\'a}n-Rivera, Batra, and
  Kohli]{Abner2012Multiple}
Abner Guzm{\'a}n-Rivera, Dhruv Batra, and Pushmeet Kohli.
\newblock {Multiple Choice Learning: Learning to Produce Multiple Structured
  Outputs}.
\newblock In \emph{NeurIPS}, 2012.

\bibitem[Hanneke et~al.(2026)Hanneke, Mansouri, Pour, Shaeiri, and
  Wang]{Hanneke2026PAC}
Steve Hanneke, Farnam Mansouri, Alireza~F. Pour, Amirreza Shaeiri, and Kun
  Wang.
\newblock {PAC Learning with Multiple Correct Answers}.
\newblock \emph{arXiv preprint arXiv:2611.05133}, 2026.

\bibitem[Hao et~al.(2026)Hao, Liu, Guo, Wang, Gan, and Shi]{Hao2026PPBrep}
Jiacheng Hao, Chunying Liu, Hao Guo, Ruohan Wang, Hongping Gan, and Yilei Shi.
\newblock {PP-Brep: Few-Shot B-rep Classification with Hybrid Graph
  Representation}.
\newblock In \emph{CVPR}, pages 41616--41625, 2026.

\bibitem[Hu et~al.(2021)Hu, Kleiner, Pernot, Zhang, Huang, Zhao, and
  Yeung]{Hu2021Geometric}
Hao Hu, Mathias Kleiner, Jean-Philippe Pernot, Chao Zhang, Yanjia Huang, Qian
  Zhao, and Sunny Yeung.
\newblock {Geometric Over-Constraints Detection: A Survey}.
\newblock \emph{Arch. Comput. Methods Eng.}, 28\penalty0 (7):\penalty0
  4331--4355, 2021.

\bibitem[Huang et~al.(2020)Huang, Zhan, Fan, Mo, Shao, Chen, Guibas, and
  Dong]{Huang2020Generative}
Jialei Huang, Guanqi Zhan, Qingnan Fan, Kaichun Mo, Lin Shao, Baoquan Chen,
  Leonidas Guibas, and Hao Dong.
\newblock {Generative 3D Part Assembly via Dynamic Graph Learning}.
\newblock In \emph{NeurIPS}, pages 6315--6326, 2020.

\bibitem[Ilse et~al.(2018)Ilse, Tomczak, and Welling]{Ilse2018Attention}
Maximilian Ilse, Jakub Tomczak, and Max Welling.
\newblock {Attention-based Deep Multiple Instance Learning}.
\newblock In \emph{ICML}, pages 2127--2136, 2018.

\bibitem[Jayaraman et~al.(2021)Jayaraman, Sanghi, Lambourne, Willis, Davies,
  Shayani, and Morris]{Jayaraman2021UvNet}
Pradeep~Kumar Jayaraman, Aditya Sanghi, Joseph~G. Lambourne, Karl~D.D. Willis,
  Thomas Davies, Hooman Shayani, and Nigel Morris.
\newblock {UV-Net: Learning From Boundary Representations}.
\newblock In \emph{CVPR}, pages 11703--11712, 2021.

\bibitem[Jiang and Jang(2026)]{Jiang2026Masked}
Heinrich Jiang and Jennifer Jang.
\newblock {Masked Topology Modeling for Self-Supervised Learning on Parametric
  CAD}.
\newblock \emph{arXiv preprint arXiv:2607.20642}, 2026.

\bibitem[Jin and Ghahramani(2002)]{Jin2002Learning}
Rong Jin and Zoubin Ghahramani.
\newblock {Learning with Multiple Labels}.
\newblock In \emph{NeurIPS}, 2002.

\bibitem[Jones et~al.(2021)Jones, Hildreth, Chen, Baran, Kim, and
  Schulz]{Jones2021AutoMate}
Benjamin Jones, Dalton Hildreth, Duowen Chen, Ilya Baran, Vladimir~G. Kim, and
  Adriana Schulz.
\newblock {AutoMate: a dataset and learning approach for automatic mating of
  CAD assemblies}.
\newblock \emph{ACM TOG}, 40\penalty0 (6):\penalty0 227:1--227:18, 2021.

\bibitem[Jones et~al.(2025)Jones, Zhang, H{\"{a}}hnlein, Matusik, Ahmad, Kim,
  and Schulz]{Jones2025Solver}
Ben~T. Jones, Zihan Zhang, Felix H{\"{a}}hnlein, Wojciech Matusik, Maaz Ahmad,
  Vladimir Kim, and Adriana Schulz.
\newblock {A Solver-Aided Hierarchical Language for LLM-Driven CAD Design}.
\newblock \emph{CGF}, 44\penalty0 (7):\penalty0 e70250, 2025.

\bibitem[Kabisov et~al.(2026)Kabisov, Kirichuk, Volkov, Barannikov, Savrasov,
  Konushin, Kuznetsov, and Zhemchuzhnikov]{Kabisov2026CADReasoner}
Soslan Kabisov, Vsevolod Kirichuk, Andrey Volkov, Marina Barannikov, Gennadiy
  Savrasov, Anton Konushin, Andrey Kuznetsov, and Dmitrii Zhemchuzhnikov.
\newblock {CADReasoner: Iterative Program Editing for CAD Reverse Engineering}.
\newblock In \emph{CVPR Findings}, pages 6143--6153, 2026.

\bibitem[Karadeniz et~al.(2025)Karadeniz, Mallis, Rukhovich, Cherenkova, Kacem,
  and Aouada]{Karadeniz2025MiCADangelo}
Ahmet~Serdar Karadeniz, Dimitrios Mallis, Danila Rukhovich, Kseniya Cherenkova,
  Anis Kacem, and Djamila Aouada.
\newblock {MiCADangelo: Fine-Grained Reconstruction of Constrained CAD Models
  from 3D Scans}.
\newblock In \emph{NeurIPS}, pages 82830--82848, 2025.

\bibitem[Kiryo et~al.(2017)Kiryo, Niu, du~Plessis, and
  Sugiyama]{Kiryo2017Positive}
Ryuichi Kiryo, Gang Niu, Marthinus~C du Plessis, and Masashi Sugiyama.
\newblock {Positive-Unlabeled Learning with Non-Negative Risk Estimator}.
\newblock In \emph{NeurIPS}, 2017.

\bibitem[Kluger et~al.(2020)Kluger, Brachmann, Ackermann, Rother, Yang, and
  Rosenhahn]{Kluger2020CONSAC}
Florian Kluger, Eric Brachmann, Hanno Ackermann, Carsten Rother, Michael~Ying
  Yang, and Bodo Rosenhahn.
\newblock {CONSAC: Robust Multi-Model Fitting by Conditional Sample Consensus}.
\newblock In \emph{CVPR}, pages 4634--4643, 2020.

\bibitem[Lambourne et~al.(2021)Lambourne, Willis, Jayaraman, Sanghi, Meltzer,
  and Shayani]{Lambourne2021BrepNET}
Joseph~G. Lambourne, Karl~D.D. Willis, Pradeep~Kumar Jayaraman, Aditya Sanghi,
  Peter Meltzer, and Hooman Shayani.
\newblock {BRepNet: A Topological Message Passing System for Solid Models}.
\newblock In \emph{CVPR}, pages 12773--12782, 2021.

\bibitem[Lee et~al.(2025)Lee, Min, Lee, Park, and Cho]{Lee2025Combinative}
Nahyuk Lee, Juhong Min, Junhong Lee, Chunghyun Park, and Minsu Cho.
\newblock {Combinative Matching for Geometric Shape Assembly}.
\newblock In \emph{ICCV}, pages 9540--9549, 2025.

\bibitem[Lee-St.John and Sidman(2013)]{LeeStJohn2013Combinatorics}
Audrey Lee-St.John and Jessica Sidman.
\newblock {Combinatorics and the rigidity of CAD systems}.
\newblock \emph{Comput.-Aided Des.}, 45\penalty0 (2):\penalty0 473--482, 2013.

\bibitem[Li et~al.(2026{\natexlab{a}})Li, Bai, Dai, Guo, Gan, and
  Shi]{Li2026AutoRegressive}
Jiahao Li, Yunpeng Bai, Yongkang Dai, Hao Guo, Hongping Gan, and Yilei Shi.
\newblock {AutoRegressive Generation with B-rep Holistic Token Sequence
  Representation}.
\newblock In \emph{CVPR}, pages 24363--24372, 2026{\natexlab{a}}.

\bibitem[Li et~al.(2024)Li, Mo, Duan, Wang, Zhang, and Shao]{Li2024Category}
Yichen Li, Kaichun Mo, Yueqi Duan, He Wang, Jiequan Zhang, and Lin Shao.
\newblock {Category-Level Multi-Part Multi-Joint 3D Shape Assembly}.
\newblock In \emph{CVPR}, pages 3281--3291, 2024.

\bibitem[Li et~al.(2026{\natexlab{b}})Li, Liu, Liu, and
  Matejka]{Li2026Composable}
Yuanbo Li, Vivian Liu, Sean Liu, and Justin Matejka.
\newblock {Composable CAD: Sketch-to-CAD Program Synthesis in Parts}.
\newblock \emph{arXiv preprint arXiv:2611.01165}, 2026{\natexlab{b}}.

\bibitem[Li et~al.(2026{\natexlab{c}})Li, Wu, Wu, and Fu]{Li2026Masked}
Yifei Li, Kang Wu, Wenming Wu, and Xiao-Ming Fu.
\newblock {Masked BRep Autoencoder via Hierarchical Graph Transformer}.
\newblock In \emph{ECCV}, pages 612--630, 2026{\natexlab{c}}.

\bibitem[Lightman et~al.(2024)Lightman, Kosaraju, Burda, Edwards, Baker, Lee,
  Leike, Schulman, Sutskever, and Cobbe]{Lightman2024Let}
Hunter Lightman, Vineet Kosaraju, Yuri Burda, Harrison Edwards, Bowen Baker,
  Teddy Lee, Jan Leike, John Schulman, Ilya Sutskever, and Karl Cobbe.
\newblock {Let's Verify Step by Step}.
\newblock In \emph{ICLR}, pages 39578--39601, 2024.

\bibitem[Lv et~al.(2020)Lv, Xu, Feng, Niu, Geng, and Sugiyama]{Lv2020Proden}
Jiaqi Lv, Miao Xu, Lei Feng, Gang Niu, Xin Geng, and Masashi Sugiyama.
\newblock {Progressive Identification of True Labels for Partial-Label
  Learning}.
\newblock In \emph{ICML}, pages 6500--6510, 2020.

\bibitem[Mallis et~al.(2026)Mallis, Wang, Karadeniz, Ricci, Kacem, and
  Aouada]{Mallis2026CADTests}
Dimitrios Mallis, Marco Wang, Ahmet~Serdar Karadeniz, Elisa Ricci, Anis Kacem,
  and Djamila Aouada.
\newblock {Text-to-CAD Evaluation with CADTests}.
\newblock \emph{arXiv preprint arXiv:2605.07807}, 2026.

\bibitem[Michelucci and Foufou(2006)]{Michelucci2006Geometric}
Dominique Michelucci and Sebti Foufou.
\newblock {Geometric constraint solving: The witness configuration method}.
\newblock \emph{Comput.-Aided Des.}, 38\penalty0 (4):\penalty0 284--299, 2006.

\bibitem[Min et~al.(2019)Min, Chen, Hajishirzi, and
  Zettlemoyer]{Min2019Discrete}
Sewon Min, Danqi Chen, Hannaneh Hajishirzi, and Luke Zettlemoyer.
\newblock {A Discrete Hard {EM} Approach for Weakly Supervised Question
  Answering}.
\newblock In \emph{EMNLP-IJCNLP}, pages 2851--2864, 2019.

\bibitem[Mohlin et~al.(2020)Mohlin, Sullivan, and
  Bianchi]{Mohlin2020Probabilistic}
David Mohlin, Josephine Sullivan, and G{\'{e}}rald Bianchi.
\newblock {Probabilistic Orientation Estimation with Matrix Fisher
  Distributions}.
\newblock In \emph{NeurIPS}, pages 4884--4893, 2020.

\bibitem[Murphy et~al.(2021)Murphy, Esteves, Jampani, Ramalingam, and
  Makadia]{Murphy2021ImplicitPDF}
Kieran~A Murphy, Carlos Esteves, Varun Jampani, Srikumar Ramalingam, and Ameesh
  Makadia.
\newblock {Implicit-PDF: Non-Parametric Representation of Probability
  Distributions on the Rotation Manifold}.
\newblock In \emph{ICML}, pages 7882--7893, 2021.

\bibitem[Nehme and Ahmed(2026)]{Nehme2026StepCAD}
Ghadi Nehme and Faez Ahmed.
\newblock {StepCAD: Mesh-to-CAD Code Generation via LLM Policy and
  Geometry-Guided Search}.
\newblock \emph{arXiv preprint arXiv:2610.03799}, 2026.

\bibitem[Para et~al.(2021)Para, Bhat, Guerrero, Kelly, Mitra, Guibas, and
  Wonka]{Para2021SketchGen}
Wamiq Para, Shariq Bhat, Paul Guerrero, Tom Kelly, Niloy Mitra, Leonidas
  Guibas, and Peter Wonka.
\newblock {SketchGen: Generating Constrained CAD Sketches}.
\newblock In \emph{NeurIPS}, pages 5077--5088, 2021.

\bibitem[Pitteri et~al.(2019)Pitteri, Ramamonjisoa, Ilic, and
  Lepetit]{Pitteri2019Object}
Giorgia Pitteri, Micha{\"e}l Ramamonjisoa, Slobodan Ilic, and Vincent Lepetit.
\newblock {On Object Symmetries and 6D Pose Estimation from Images}.
\newblock In \emph{3DV}, pages 614--622, 2019.

\bibitem[Pour et~al.(2026)Pour, Mansouri, and Ben-David]{Pour2026Learning}
Alireza~F. Pour, Farnam Mansouri, and Shai Ben-David.
\newblock {Learning with Multiple Correct Answers -- Regret Bounds under
  Different Feedback Models}.
\newblock \emph{arXiv preprint arXiv:2602.09402}, 2026.

\bibitem[Qi et~al.(2026{\natexlab{a}})Qi, Wang, Xu, Chu, Zhao, Liu, Ding, Ma,
  and Gao]{Qi2026Pointer}
Dacheng Qi, Chenyu Wang, Jingwei Xu, Tianzhe Chu, Zibo Zhao, Wen Liu, Wenrui
  Ding, Yi Ma, and Shenghua Gao.
\newblock {Pointer-CAD: Unifying B-Rep and Command Sequences via Pointer-based
  Edges \& Faces Selection}.
\newblock In \emph{CVPR}, pages 17377--17387, 2026{\natexlab{a}}.

\bibitem[Qi et~al.(2026{\natexlab{b}})Qi, Wang, Xu, Ma, and
  Gao]{Qi2026PointerV2}
Dacheng Qi, Chenyu Wang, Jingwei Xu, Yi Ma, and Shenghua Gao.
\newblock {Pointer-CAD V2: Plan-Then-Construct CAD Generation with
  Dimension-Aware Parametric Precision}.
\newblock In \emph{ECCV}, pages 282--300, 2026{\natexlab{b}}.

\bibitem[Qiao et~al.(2023)Qiao, Xu, and Geng]{Qiao2023Decompositional}
Congyu Qiao, Ning Xu, and Xin Geng.
\newblock {Decompositional Generation Process for Instance-Dependent Partial
  Label Learning}.
\newblock In \emph{ICLR}, 2023.

\bibitem[Qin et~al.(2026)Qin, Xu, Shen, Qiao, Lin, Zhang, Pi, Xu, Yu, Wang, and
  Komura]{Qin2026Autoregressive}
Dafei Qin, Rui Xu, Zeyu Shen, Kaichun Qiao, Hongyang Lin, Qixuan Zhang, Huaijin
  Pi, Lan Xu, Jingyi Yu, Wenping Wang, and Taku Komura.
\newblock {Autoregressive B-Rep Shape Generation with Parametric Surfaces}.
\newblock In \emph{SIGGRAPH}, pages 15:1--15:11, 2026.

\bibitem[Rahman and Pokharel(2026)]{Rahman2026Rethinking}
Ratun Rahman and Atit Pokharel.
\newblock {Rethinking Structured Generation: Can Graph-Based Reasoning Resolve
  Ambiguity?}
\newblock \emph{arXiv preprint arXiv:2610.31681}, 2026.

\bibitem[Read et~al.(2011)Read, Pfahringer, Holmes, and
  Frank]{Read2011Classifier}
Jesse Read, Bernhard Pfahringer, Geoff Holmes, and Eibe Frank.
\newblock {Classifier chains for multi-label classification}.
\newblock \emph{Mach. Learn.}, 85\penalty0 (3):\penalty0 333--359, 2011.

\bibitem[Seff et~al.(2020)Seff, Ovadia, Zhou, and Adams]{Seff2020Sketchgraphs}
Ari Seff, Yaniv Ovadia, Wenda Zhou, and Ryan~P. Adams.
\newblock {SketchGraphs: A Large-Scale Dataset for Modeling Relational Geometry
  in Computer-Aided Design}.
\newblock In \emph{ICML Object-Oriented Learning Workshop}, 2020.

\bibitem[Seff et~al.(2022)Seff, Zhou, Richardson, and Adams]{Seff2022Vitruvion}
Ari Seff, Wenda Zhou, Nick Richardson, and Ryan~P. Adams.
\newblock {Vitruvion: A Generative Model of Parametric CAD Sketches}.
\newblock In \emph{ICLR}, 2022.

\bibitem[Sell\'{a}n et~al.(2022)Sell\'{a}n, Chen, Wu, Garg, and
  Jacobson]{Sellan2022Breaking}
Silvia Sell\'{a}n, Yun-Chun Chen, Ziyi Wu, Animesh Garg, and Alec Jacobson.
\newblock {Breaking Bad: A Dataset for Geometric Fracture and Reassembly}.
\newblock In \emph{NeurIPS}, pages 38885--38898, 2022.

\bibitem[Selsam et~al.(2019)Selsam, Lamm, B{\"{u}}nz, Liang, de~Moura, and
  Dill]{Selsam2019Learning}
Daniel Selsam, Matthew Lamm, Benedikt B{\"{u}}nz, Percy Liang, Leonardo de
  Moura, and David~L. Dill.
\newblock {Learning a {SAT} Solver from Single-Bit Supervision}.
\newblock In \emph{ICLR}, 2019.

\bibitem[Shui et~al.(2026)Shui, Guan, Zhang, Hu, Zhang, Xu, and
  Yu]{Shui2026ArtiCAD}
Yuan Shui, Yandong Guan, Zhanwei Zhang, Juncheng Hu, Jing Zhang, Dong Xu, and
  Qian Yu.
\newblock {ArtiCAD: Articulated CAD Assembly Design via Multi-Agent Code
  Generation}.
\newblock \emph{arXiv preprint arXiv:2604.10992}, 2026.

\bibitem[Snell et~al.(2025)Snell, Lee, Xu, and Kumar]{Snell2025Scaling}
Charlie Snell, Jaehoon Lee, Kelvin Xu, and Aviral Kumar.
\newblock {Scaling LLM Test-Time Compute Optimally Can be More Effective than
  Scaling Parameters for Reasoning}.
\newblock In \emph{ICLR}, pages 10131--10165, 2025.

\bibitem[Sohn et~al.(2015)Sohn, Yan, and Lee]{Kihyuk2015Learning}
Kihyuk Sohn, Xinchen Yan, and Honglak Lee.
\newblock {Learning Structured Output Representation using Deep Conditional
  Generative Models}.
\newblock In \emph{NeurIPS}, 2015.

\bibitem[Sun et~al.(2026)Sun, Ma, Wu, Zeng, Chen, Wang, and
  Long]{Sun2026Brep2Shape}
Yuanxu Sun, Yuezhou Ma, Haixu Wu, Guanyang Zeng, Muye Chen, Jianmin Wang, and
  Mingsheng Long.
\newblock {{B}rep2{S}hape: Boundary and Shape Representation Alignment via
  Self-supervised Transformers}.
\newblock In \emph{ICML}, pages 116989--117008, 2026.

\bibitem[Tuan et~al.(2026)Tuan, Tsui, Ugrinovic, Kitani, and
  Ma]{Tuan2026SNAP3D}
Yu-Rou Tuan, Hao-Tang Tsui, Nicol{\'a}s Ugrinovic, Kris Kitani, and Xiaoxuan
  Ma.
\newblock {SNAP3D: Physically Grounded 3D Parts for Assembly from a Single
  Image}.
\newblock \emph{arXiv preprint arXiv:2609.13146}, 2026.

\bibitem[Vergez et~al.(2025)Vergez, Polette, and Pernot]{Vergez2025Multi}
Lucas Vergez, Arnaud Polette, and Jean-Philippe Pernot.
\newblock {Multi-part kinematic constraint prediction for automatic generation
  of CAD model assemblies using graph convolutional networks}.
\newblock \emph{Comput.-Aided Des.}, 178:\penalty0 103805, 2025.

\bibitem[Wang et~al.(2024)Wang, Xiao, Li, Feng, Niu, Chen, and
  Zhao]{Wang2024PiCO}
Haobo Wang, Ruixuan Xiao, Yixuan Li, Lei Feng, Gang Niu, Gang Chen, and Junbo
  Zhao.
\newblock {PiCO+: Contrastive Label Disambiguation for Robust Partial Label
  Learning}.
\newblock \emph{IEEE TPAMI}, 46\penalty0 (5):\penalty0 3183--3198, 2024.

\bibitem[Wang et~al.(2026{\natexlab{a}})Wang, Lu, Dong, Bei, Zeng, Liu, Lin,
  Pan, Zhang, Hou, Zheng, Guo, Meng, Lyu, Zheng, Wang, Bai, Qian, Zhangzixin,
  Pan, Shi, Ma, Yang, He, Chen, Jin, Chen, and Gowda]{Wang2026OmniCAD}
Mingjia Wang, Taiting Lu, Ziwei Dong, Sisong Bei, Jingying Zeng, Runze Liu,
  Kaiyuan Lin, Hongxing Pan, Kai Zhang, Yizheng Hou, Yangshoudu Zheng, Chenchen
  Guo, Weiyuan Meng, Shubin Lyu, Zhijun Zheng, Dexu Wang, Xinyu Bai, Shurui
  Qian, Zhangzixin, Mengyu Pan, Guoliang Shi, Ling Ma, Yifan Yang, Qi He,
  Yi-Chao Chen, Yincheng Jin, Sung-Liang Chen, and Mahanth Gowda.
\newblock {OmniCAD: A Large-Scale Benchmark for 3D Spatial Reasoning in
  Robotics Assemblies}.
\newblock \emph{arXiv preprint arXiv:2608.22637}, 2026{\natexlab{a}}.

\bibitem[Wang et~al.(2026{\natexlab{b}})Wang, Ma, Xie, Niu, and
  Sugiyama]{Wang2026Rethinking}
Wei Wang, Tianhao Ma, Ming-Kun Xie, Gang Niu, and Masashi Sugiyama.
\newblock {Rethinking Consistent Multi-Label Classification Under Inexact
  Supervision}.
\newblock In \emph{ICLR}, pages 102638--102663, 2026{\natexlab{b}}.

\bibitem[Whitammer et~al.(2022)Whitammer, Jain, Bengio, Sun, and
  Bengio]{Malkin2022Trajectory}
Esmeralda~S Whitammer, Moksh Jain, Emmanuel Bengio, Chen Sun, and Yoshua
  Bengio.
\newblock {Trajectory balance: Improved credit assignment in GFlowNets}.
\newblock In \emph{NeurIPS}, pages 5955--5967, 2022.

\bibitem[Willis et~al.(2022)Willis, Jayaraman, Chu, Tian, Li, Grandi, Sanghi,
  Tran, Lambourne, Solar-Lezama, and Matusik]{Willis2022Joinable}
Karl~D.D. Willis, Pradeep~Kumar Jayaraman, Hang Chu, Yunsheng Tian, Yifei Li,
  Daniele Grandi, Aditya Sanghi, Linh Tran, Joseph~G. Lambourne, Armando
  Solar-Lezama, and Wojciech Matusik.
\newblock {JoinABLe: Learning Bottom-Up Assembly of Parametric CAD Joints}.
\newblock In \emph{CVPR}, pages 15849--15860, 2022.

\bibitem[Wu et~al.(2024{\natexlab{a}})Wu, Wang, and Zhang]{Wu2024Distilling}
Dong-Dong Wu, Deng-Bao Wang, and Min-Ling Zhang.
\newblock {Distilling Reliable Knowledge for Instance-Dependent Partial Label
  Learning}.
\newblock In \emph{AAAI}, pages 15888--15896, 2024{\natexlab{a}}.

\bibitem[Wu et~al.(2024{\natexlab{b}})Wu, Lei, Peng, and Gao]{Wu2024AAGNet}
Hongjin Wu, Ruoshan Lei, Yibing Peng, and Liang Gao.
\newblock {AAGNet: A graph neural network towards multi-task machining feature
  recognition}.
\newblock \emph{Robot. Comput.-Integr. Manuf.}, 86:\penalty0 102661,
  2024{\natexlab{b}}.

\bibitem[Yang et~al.(2026)Yang, Yuan, and Jing]{Yang2026Intent2CAD}
Jinbo Yang, Mingyue Yuan, and Shikai Jing.
\newblock {Intent2CAD: How Semantic-Parametric Supervision Shapes Text-to-CAD
  Generation}.
\newblock \emph{arXiv preprint arXiv:2611.03449}, 2026.

\bibitem[Yao et~al.(2026)Yao, Wu, Zheng, Xing, and Fu]{Yao2026BRepMAE}
Can Yao, Kang Wu, Zuheng Zheng, Siyuan Xing, and Xiao-Ming Fu.
\newblock {BRepMAE: Self-Supervised Masked BRep Autoencoders for Machining
  Feature Recognition}.
\newblock \emph{arXiv preprint arXiv:2602.22701}, 2026.

\bibitem[Yin et~al.(2026)Yin, Lin, and Kong]{Yin2026Multimodal}
Zehe Yin, Weixin Lin, and Xiangbiao Kong.
\newblock {A multimodal benchmark for editable constraint preserving history
  based CAD modeling}.
\newblock \emph{Discov. Artif. Intell.}, 6\penalty0 (1):\penalty0 1022, 2026.

\bibitem[Yuan et~al.(2026)Yuan, Zhao, Molodyk, Hu, and Chen]{Yuan2026Clarify}
Bo Yuan, Zelin Zhao, Petr Molodyk, Bin Hu, and Yongxin Chen.
\newblock {Clarify Before You Draw: Proactive Agents for Robust Text-to-{CAD}
  Generation}.
\newblock In \emph{ICML}, pages 152241--152268, 2026.

\bibitem[Zelikman et~al.(2022)Zelikman, Wu, Mu, and Goodman]{Zelikman2022STaR}
Eric Zelikman, Yuhuai Wu, Jesse Mu, and Noah Goodman.
\newblock {STaR: Bootstrapping Reasoning With Reasoning}.
\newblock In \emph{NeurIPS}, pages 15476--15488, 2022.

\bibitem[Zhang et~al.(2025{\natexlab{a}})Zhang, Cherian, Rodriguez, Deng, and
  Gould]{Zhang2025ManualPA}
Jiahao Zhang, Anoop Cherian, Cristian Rodriguez, Weijian Deng, and Stephen
  Gould.
\newblock {Manual-PA: Learning 3D Part Assembly from Instruction Diagrams}.
\newblock In \emph{ICCV}, pages 6304--6314, 2025{\natexlab{a}}.

\bibitem[Zhang et~al.(2025{\natexlab{b}})Zhang, Hosseini, Bansal, Kazemi,
  Kumar, and Agarwal]{Zhang2025Generative}
Lunjun Zhang, Arian Hosseini, Hritik Bansal, Seyed~Mehran Kazemi, Aviral Kumar,
  and Rishabh Agarwal.
\newblock {Generative Verifiers: Reward Modeling as Next-Token Prediction}.
\newblock In \emph{ICLR}, pages 12476--12505, 2025{\natexlab{b}}.

\bibitem[Zhang et~al.(2026)Zhang, Wang, Gretton, Ying, Dijk, Titsias, and
  Shi]{Zhang2026Variational}
Yangtian Zhang, Zhe Wang, Arthur Gretton, Zhitao Ying, David~Van Dijk, Michalis
  Titsias, and Jiaxin Shi.
\newblock {Variational Learning for Insertion-based Generation}.
\newblock In \emph{ICML}, pages 158884--158901, 2026.

\bibitem[Zheng et~al.(2026)Zheng, Dong, Li, Jing, Han, Shen, Song, and
  Yang]{Zheng2026ReliCAD}
Peng Zheng, Xintong Dong, Chuanyang Li, Jiaxin Jing, Chuqi Han, Hailong Shen,
  Yanzhi Song, and Zhouwang Yang.
\newblock {ReliCAD: From Uncertain LLM Generation to Reliable Parametric CAD
  Modeling}.
\newblock \emph{arXiv preprint arXiv:2609.22325}, 2026.

\bibitem[Zou and Zhu(2025)]{Zou2025Bringing}
Qiang Zou and Lizhen Zhu.
\newblock {Bringing Attention to CAD: Boundary Representation Learning via
  Transformer}.
\newblock \emph{Comput.-Aided Des.}, 189:\penalty0 103940, 2025.

\end{thebibliography}
}

\appendix
\clearpage
\pagenumbering{arabic}
\pdfstringdefDisableCommands{\def\thepage{appendix.\arabic{page}}}
\maketitlesupplementary

\section{Deferred Proofs}\label{app:proofs}

In this section, $C=(i,j,t,o)$ denotes a candidate atom, $S\subseteq\mathcal{E}_x$ a constraint set, and $\tilde{S}$ a partial set of the decoder, as in \S\ref{sec:setup} and \S\ref{sec:method:decoder}.
Symbols introduced below are local to these proofs, and each is defined where it first appears.

\subsection{Structure of the classes}\label{app:proofs:struct}

\begin{lemma}[Disjointness]\label{lem:disjoint}
Let $D_1,\dots,D_r$ be the distinct target solution sets of a pair and $\mathcal{V}_x^{(k)}=\{S\subseteq\mathcal{E}_x\mid\mathrm{Sol}_x(S)=D_k\}$.
Then $\mathcal{V}_x^{(k)}\cap\mathcal{V}_x^{(l)}=\varnothing$ for all $k\neq l$.
\end{lemma}

\begin{proof}
Because $\mathrm{Sol}_x$ is single-valued, $S\in\mathcal{V}_x^{(k)}\cap\mathcal{V}_x^{(l)}$ would give $D_k=\mathrm{Sol}_x(S)=D_l$, thus contradicting $D_k\neq D_l$.
\end{proof}

Fix a target $D=\mathrm{Sol}_x(S_0)\neq\varnothing$ for some $S_0\subseteq\mathcal{E}_x$ and let $\mathcal{V}_x=\{S\subseteq\mathcal{E}_x\mid\mathrm{Sol}_x(S)=D\}$, $\mathcal{E}_x^D=\{C\in\mathcal{E}_x\mid D\subseteq\mathcal{M}_C\}$, and $\mathrm{Min}(\mathcal{V}_x)$ the set of inclusion-minimal members of $\mathcal{V}_x$, its \emph{minimal generators}.
For the class $\mathcal{V}_x^{(k)}$ of \S\ref{sec:setup}, $D=D_k$ and $\mathcal{E}_x^{D}=E_k$.
Only the intersection form of Eq.~\eqref{eq:solver} is used, which implies antitonicity.
No linearity, genericity, rank bound, or matroid structure is assumed.

\begin{theorem}\label{thm:main}
Write $E=\mathcal{E}_x^D$ once and for all.
Then:
\begin{enumerate}
\item \emph{Containment.} Every set $S\in\mathcal{V}_x$ satisfies $S\subseteq E$.
\item \emph{Saturation.} $E\in\mathcal{V}_x$ and is the unique maximum of $\mathcal{V}_x$, containing every member of the class $\mathcal{V}_x$.
\item \emph{Monotonicity.} If $S\in\mathcal{V}_x$ and $S\subseteq S'\subseteq E$ then $S'\in\mathcal{V}_x$ as well, since every atom of $S'$ lies in $E$.
\item \emph{Generator form.} With $[G,E]=\{S\mid G\subseteq S\subseteq E\}$,
      \begin{equation}\label{eq:generator-form}
      \begin{aligned}
          \mathcal{V}_x
          &= \bigl\{S\subseteq E\mid
            \exists\,G\in\mathrm{Min}(\mathcal{V}_x),\,G\subseteq S\bigr\}\\
          &= \bigcup_{G\in\mathrm{Min}(\mathcal{V}_x)}\bigl[G,\,E\bigr].
      \end{aligned}
      \end{equation}
\end{enumerate}
Hence $\mathcal{V}_x$ is an up-set of $2^{E}$ with maximum $E$, determined by its minimal generators $\mathrm{Min}(\mathcal{V}_x)$ through Eq.~\eqref{eq:generator-form}.
\end{theorem}

\begin{proof}
\textit{(1) Containment.}
Let $S\in\mathcal{V}_x$ and $C\in S$.
By Eq.~\eqref{eq:solver}, $\mathrm{Sol}_x(S)\subseteq\mathcal{M}_C$, and $\mathrm{Sol}_x(S)=D$, so $C\in E$.

\medskip\noindent\textit{(2) Saturation.}
Every $C\in E$ satisfies $D\subseteq\mathcal{M}_C$, so $D\subseteq\bigcap_{C\in E}\mathcal{M}_C=\mathrm{Sol}_x(E)$.
Conversely, $S_0\subseteq E$ by part~(1), so antitonicity gives $\mathrm{Sol}_x(E)\subseteq\mathrm{Sol}_x(S_0)=D$.
Hence $\mathrm{Sol}_x(E)=D$ and $E\in\mathcal{V}_x$.
By part~(1) it contains every other member, so it is the unique maximum of $\mathcal{V}_x$ itself.

\medskip\noindent\textit{(3) Monotonicity.}
Let $S\in\mathcal{V}_x$ and $S\subseteq S'\subseteq E$.
Antitonicity gives $\mathrm{Sol}_x(S')\subseteq\mathrm{Sol}_x(S)=D$, and $D\subseteq\mathcal{M}_C$ for every $C\in S'\subseteq E$ gives $D\subseteq\mathrm{Sol}_x(S')$.
Hence $\mathrm{Sol}_x(S')=D$, so $S'$ is indeed a member of $\mathcal{V}_x$, as claimed.

\medskip\noindent\textit{(4) Generator form.}
For $\supseteq$: if $G\in\mathrm{Min}(\mathcal{V}_x)$ and $G\subseteq S\subseteq E$ then $S\in\mathcal{V}_x$ by part~(3) applied to $G$.
For $\subseteq$: let $S\in\mathcal{V}_x$.
By part~(1), $S\subseteq E$.
The power set $2^S$ is finite and contains a member of $\mathcal{V}_x$, namely $S$, so it contains a member $G$ of $\mathcal{V}_x$ that is minimal within $2^S$.
This $G$ is inclusion-minimal in $\mathcal{V}_x$ as well, so $G\in\mathrm{Min}(\mathcal{V}_x)$ and $G\subseteq S$, as required.

The final statement collects parts~(2)--(4): by part~(3) $\mathcal{V}_x$ is upward closed in $2^E$, by part~(2) its maximum is $E$, and by part~(4) it is recovered from $\mathrm{Min}(\mathcal{V}_x)$ via Eq.~\eqref{eq:generator-form} above.
\end{proof}

The proof uses the intersection form of Eq.~\eqref{eq:solver} in parts~(1)--(3) and no property of $SE(3)$ or of how each $\mathcal{M}_C$ is defined, so the theorem holds for any map $S\mapsto\bigcap_{C\in S}\mathcal{M}_C$ on a finite ground set, which is why no genericity hypothesis appears.
Antitonicity alone does not suffice: an antitone map with $\mathrm{Sol}(\{a\})=\mathrm{Sol}(\{b\})\supsetneq\mathrm{Sol}(\{a,b\})$ gives the class $\{\{a\},\{b\}\}$, which has no maximum at all.

When a pair admits several recorded assemblies, the theorem applies to each class $\mathcal{V}_x^{(k)}$ separately, with maximum $E_k$ and generators $\mathrm{Min}(\mathcal{V}_x^{(k)})$.
The union $\bigcup_k\mathcal{V}_x^{(k)}$ is a disjoint union (Lemma~\ref{lem:disjoint}) of up-sets of the different cubes $2^{E_k}$, not an up-set of $2^{\mathcal{E}_x}$: adding to a member of $\mathcal{V}_x^{(k)}$ an atom outside $E_k$ leaves that class and may enter none.
For $r\ge2$ it has no maximum unless some $D_l$ lies in every other $D_k$, and $E_k\cup E_l$ need not belong to it for $k\neq l$, so the closure below is applied to each class $k$ separately.

\begin{corollary}[Canonical representatives]\label{cor:canonical}
Each class has a canonical member, its maximum $\mathcal{E}_x^D$, and a canonical description, the antichain $\mathrm{Min}(\mathcal{V}_x)$.
Given a verified $S$ with $D=\mathrm{Sol}_x(S)$, a minimal generator is obtained by initializing a working set $H\gets\mathcal{E}_x^D$ and deleting, in one pass over its atoms, each $C$ whose removal keeps $H$ in $\mathcal{V}_x$.
This uses $L$ tests of the form $D\subseteq\mathcal{M}_C$ and at most $L$ solver calls.
\end{corollary}

\begin{proof}
$\mathcal{E}_x^D$ is obtained by testing $D\subseteq\mathcal{M}_C$ for each of the $L$ candidates, with no solver call, and is the unique maximum of $\mathcal{V}_x$ by Theorem~\ref{thm:main}(2).
The pass keeps $H$ in $\mathcal{V}_x$ and makes one solver call per atom of $\mathcal{E}_x^D$.
Let $G$ be its output and suppose some $G'\subsetneq G$ lies in $\mathcal{V}_x$.
Pick $C\in G\setminus G'$ and let $H\supseteq G$ be the working set when $C$ was examined.
Then $G'\subseteq H\setminus\{C\}\subseteq\mathcal{E}_x^D$, so $H\setminus\{C\}\in\mathcal{V}_x$ by Theorem~\ref{thm:main}(3) and $C$ would have been deleted.
Hence no proper subset of $G$ lies in $\mathcal{V}_x$, so $G\in\mathrm{Min}(\mathcal{V}_x)$.
\end{proof}

By Theorem~\ref{thm:main}(2)--(3), $E_k$ and every set between a verified member and $E_k$ can therefore be added to $\mathcal{G}_x^{(k)}$ at zero solver cost.
Such a closure must be taken per assembly $k$, since the union over $k$ generally admits no maximum.

\subsection{Pool completeness}\label{app:proofs:pool}

\begin{proposition}\label{prop:pool}
Let $\mathcal{L}$ be the objective of Eq.~\eqref{eq:obj} on the pool $\mathcal{G}_x=\bigcup_k\mathcal{G}_x^{(k)}$ with $\mathcal{G}_x^{(k)}\subseteq\mathcal{V}_x^{(k)}$.
Let $Z_\theta(x)=\sum_k\sum_{S\in\mathcal{V}_x^{(k)}}p_\theta(S\mid x)$ be the mass of the recorded classes and $\mathcal{L}_{\mathrm{cls}}=-\log Z_\theta(x)$ its negative log-likelihood.
Write $\gamma_\theta(x)=1-\sum_{S\in\mathcal{G}_x}p_\theta(S\mid x)/Z_\theta(x)$ for the share of that mass on unverified members, those outside $\mathcal{G}_x$.
Then:
\begin{enumerate}
\item $\mathcal{L}-\mathcal{L}_{\mathrm{cls}}=-\log\bigl(1-\gamma_\theta(x)\bigr)\ge0$ pointwise, with equality iff $\gamma_\theta(x)=0$, i.e.\ all class mass lies in $\mathcal{G}_x$.
\item If $\mathcal{G}_x\subseteq\mathcal{G}_x'\subseteq\bigcup_k\mathcal{V}_x^{(k)}$, the objective $\mathcal{L}'$ of Eq.~\eqref{eq:obj} on $\mathcal{G}_x'$ satisfies $\mathcal{L}'\le\mathcal{L}$ pointwise, a tighter bound.
\item Every minimizer $\hat\theta$ of $\mathcal{L}$ satisfies, for every $\theta$,
      \begin{equation}\label{eq:pool-gap}
          \mathcal{L}_{\mathrm{cls}}(\hat\theta)
          \le\mathcal{L}_{\mathrm{cls}}(\theta)-\log\bigl(1-\gamma_\theta(x)\bigr).
      \end{equation}
\end{enumerate}
\end{proposition}

\begin{proof}
By Lemma~\ref{lem:disjoint} the classes are disjoint, so $Z_\theta(x)$ is the mass of $\bigcup_k\mathcal{V}_x^{(k)}$, which contains $\mathcal{G}_x'\supseteq\mathcal{G}_x$.
Hence $\sum_{\mathcal{G}_x}p_\theta\le\sum_{\mathcal{G}_x'}p_\theta\le Z_\theta$.
Part~(1) follows from $\sum_{\mathcal{G}_x}p_\theta=\bigl(1-\gamma_\theta(x)\bigr)Z_\theta(x)$, and part~(2) by monotonicity of $\log$.
For part~(3), $\mathcal{L}_{\mathrm{cls}}(\hat\theta)\le\mathcal{L}(\hat\theta)\le\mathcal{L}(\theta)$ by part~(1) and the minimality of $\hat\theta$, and part~(1) at $\theta$ gives Eq.~\eqref{eq:pool-gap}.
The same argument applies verbatim to objectives averaged over $x$, with $\mathbb{E}_x\bigl[-\log\bigl(1-\gamma_\theta(x)\bigr)\bigr]$ as the last term of Eq.~\eqref{eq:pool-gap}.
\end{proof}

Parts~(1) and~(2) alone do not make the two objectives share minimizers.
Take $r=1$, $\Theta=\{\theta_1,\theta_2\}$, $\mathcal{V}_x^{(1)}=\{S,S'\}$, $\mathcal{G}_x=\{S\}$, $p_{\theta_1}(S)=0.1$, $p_{\theta_1}(S')=0.8$, $p_{\theta_2}(S)=0.4$ and $p_{\theta_2}(S')=0$.
Then $\mathcal{L}_{\mathrm{cls}}$ prefers $\theta_1$ (mass~$0.9>0.4$), whereas $\mathcal{L}$ prefers $\theta_2$ (mass~$0.4>0.1$).
Part~(3) still holds, since at $\theta_1$ it allows a gap of $-\log\bigl(1-\gamma_{\theta_1}(x)\bigr)=\log 9$, as $\gamma_{\theta_1}(x)=8/9$ and $Z_{\theta_1}(x)=0.9$.

Part~(1) also delimits what the pool statistics of Appendix~\ref{app:dataset:statistics} can show.
The pool size counts verified alternatives, whereas $\gamma_\theta(x)$ depends on the model mass of the class members outside the pool, so the gap is not estimated from \cref{fig:dataset_key_statistics}.
Part~(2) compares the two objectives at the same $\theta$, so the gains of models trained on larger pools in \S\ref{sec:rq5} are consistent with this bound but not implied by it.

\subsection{Tractability of the subset-lattice DP}\label{app:proofs:lattice}

Write $\pi_{\tilde{S}}$ for the decoder policy at a partial set $\tilde{S}$ (\S\ref{sec:method:decoder}), a distribution over the unselected candidates and \textsc{Stop}.
The set probability $p_\theta(S\mid x)=\sum_{\boldsymbol{\omega}\in\Pi(S)}p_\theta(\boldsymbol{\omega}\mid x)$ sums over all $|S|!$ insertion orderings, which is infeasible to enumerate already for moderate $|S|$, unlike the $2^{|S|}$ subsets of $S$.

\begin{proposition}\label{prop:lattice-dp}
Suppose $\pi_{\tilde{S}}$ depends on the partial set $\tilde{S}$ but not on the insertion order of its atoms.
Define the forward mass $\Phi$ by setting $\Phi(\varnothing)=1$ and, for $\varnothing\neq\tilde{S}\subseteq S$,
\begin{equation}\label{eq:lattice-recursion}
    \Phi(\tilde{S})=\sum_{C\in\tilde{S}}\Phi(\tilde{S}\setminus\{C\})\,
    \pi_{\tilde{S}\setminus\{C\}}(C).
\end{equation}
Then $p_\theta(S\mid x)=\Phi(S)\,\pi_S({\normalfont\textsc{Stop}})$, computed with one policy evaluation per subset of $S$ and $O(2^{|S|}|S|)$ further operations in $O(2^{|S|})$ space for storing all the values of $\Phi$.
\end{proposition}

\begin{proof}
We show by induction on $|\tilde{S}|$ that $\Phi(\tilde{S})$ is the total probability of the orderings of $\tilde{S}$, excluding \textsc{Stop}.
The case $\tilde{S}=\varnothing$ is immediate.
An ordering of $\tilde{S}$ is an ordering of $\tilde{S}\setminus\{C\}$ followed by its last atom $C$.
Since the policy at each prefix depends only on the prefix set, its probability is that of the ordering of $\tilde{S}\setminus\{C\}$ times $\pi_{\tilde{S}\setminus\{C\}}(C)$.
Summing over $C$ and applying the induction hypothesis gives Eq.~\eqref{eq:lattice-recursion}.
Every ordering of $S$ then stops at the same set $S$, contributing the common factor $\pi_S(\textsc{Stop})$.
Processing the subsets of $S$ in increasing cardinality, each $\Phi(\tilde{S})$ combines $|\tilde{S}|$ previously stored values, which gives the stated cost.
\end{proof}

The decoder of \S\ref{sec:method:decoder} meets the hypothesis: $\boldsymbol{\sigma}$ averages over the atoms of $\tilde{S}$ and includes $\mathrm{Emb}(|\tilde{S}|)$, $\mathbf{r}_C$ averages over the atoms of $\tilde{S}$, and the softmax runs over $\mathcal{E}_x\setminus\tilde{S}$, so $\pi_{\tilde{S}}$ is a function of the set $\tilde{S}$ and not of its order.
The interaction map $\mathbf{c}$ and the descriptor $\boldsymbol\psi_f$ are computed once from the pair before decoding begins, so neither depends on $\tilde{S}$.

For the training objective of Eq.~\eqref{eq:obj}, the proposition is applied to each member of $\mathcal{G}_x$ independently, at a total of $\sum_{S\in\mathcal{G}_x}2^{|S|}$ policy evaluations, each a softmax over at most $L+1$ actions, so the cost is linear in the pool size and in $L$ and exponential only in the size $|S|$ of each individual set.

At test time the same DP rescores the at most 11 distinct sets in the short list $\mathcal{B}$.
This takes one decoder evaluation per distinct subset state, at most $11\cdot2^{s}$ for sets holding at most $s$ atoms, and fewer still when candidates share atoms.

\subsection{Intent ceiling}\label{app:proofs:ceiling}

The intended assembly $\tau\in[r]$ is a random variable jointly distributed with $x$, with conditional law $\Pr(\tau=k\mid x)$.
A method draws internal randomness $\xi$, independent of $\tau$ given $x$, and returns a list $(\hat{S}_1,\dots,\hat{S}_K)$ determined by $(x,\xi)$.
A \emph{validity-only} verifier accepts $S$ iff $\mathrm{Sol}_x(S)\in\{D_1,\dots,D_r\}$.
By Lemma~\ref{lem:disjoint} an accepted $S$ lies in exactly one class, whose index we write $k(S)$.
The estimate of the intended assembly is $\hat\tau=k(\hat{S}_{i^\star})$ for the first accepted candidate $\hat{S}_{i^\star}$, and $\hat\tau=\bot$ if none is accepted.

\begin{proposition}[Intent ceiling]\label{prop:intent-ceiling}
For every such method, every list length $K$, and every possible joint law of $(x,\tau)$,
\begin{equation}\label{eq:intent}
    \Pr[\hat\tau=\tau]
    \le \mathbb{E}_x\!\left[\max_k\Pr(\tau=k\mid x)\right].
\end{equation}
Equality holds for an oracle that knows $\Pr(\tau\mid x)$ and puts a recorded set of the most probable assembly first.
\end{proposition}

\begin{proof}
Acceptance of $\hat{S}_i$ depends on $\hat{S}_i$ and $x$ only, so $i^\star$ and $\hat\tau$ are functions of $(x,\xi)$.
Because $\xi$ is independent of $\tau$ conditional on $x$ alone, and because $\Pr(\tau=\bot\mid x)=0$,
\begin{equation}\label{eq:condbound}
    \Pr[\hat\tau=\tau\mid x,\xi]
    = \Pr\bigl(\tau=\hat\tau(x,\xi)\mid x\bigr)
    \le \max_k\Pr(\tau=k\mid x).
\end{equation}
Averaging over $\xi$ and then over $x$ gives Eq.~\eqref{eq:intent}.
No step involves $K$.
For the oracle, let $k^\star=\arg\max_k\Pr(\tau=k\mid x)$ and let $\hat{S}_1$ be the recorded set $S_{k^\star}$.
Since it is accepted, $\hat\tau=k^\star$ and Eq.~\eqref{eq:condbound} then holds with equality for every $x$.
\end{proof}

The pool is deduplicated across occurrences (Appendix~\ref{app:dataset:pipeline}) and keeps no frequencies, so $\Pr(\tau\mid x)$ is not estimated from the data.
Eq.~\eqref{eq:intent} holds for every such law and is not evaluated numerically.
It is vacuous when $r=1$ and informative only for pairs that have several assemblies.

\section{Dataset Construction and Analysis}
\label{app:dataset}

\subsection{Construction Pipeline}
\label{app:dataset:pipeline}
Algorithm~\ref{alg:pipeline} transforms raw CAD assembly documents into verified positive pools of face-level constraint sets: it extracts geometric inputs, generates constraint atoms, enumerates minimal combinations that reach a rank-based completion target, verifies each combination independently, and fuses results across geometrically identical part pairs.
Each pool $\mathcal{G}_x$ is a finite set of verified positive sets rather than an exhaustive enumeration of all feasible combinations, and atoms within a set hold a conjunctive relationship while sets within a pool are alternatives for the same pair.

\begin{algorithm*}[!t]
\caption{Constraint Set Dataset Construction}
\label{alg:pipeline}
\small
\DontPrintSemicolon
\KwIn{CAD assembly documents with instances, Mates, and reference configurations}
\KwOut{Part-pair dataset $\{(x,\,\mathcal{G}_x)\}$}

\tcp{Geometry extraction and face mapping}
\ForEach{assembly}{
    extract instances, Mate types and parameters, and endpoint geometry\;
    export B-Rep and bind file identity by cryptographic hash\;
    \ForEach{part $P$}{
        compute $\mu_P$, map endpoints to B-Rep faces in the part-local frame, and verify surface type and geometry\;
        translate $P$ to its centroid, rotate it by $R_P \sim \mathrm{Uniform}(SO(3))$, and store $T_P$ and $\tilde{T}_P$\;
    }
}

\tcp{Part-pair extraction}
\ForEach{constrained instance pair $\kappa$}{
    \lIf{endpoints, assets, or transforms not verifiable}{skip $\kappa$}
    compute $T^* = \tilde{T}_A T_A^{-1} T_B \tilde{T}_B^{-1}$\;
}

\tcp{Atom generation}
\ForEach{verified occurrence $\kappa$}{
    \ForEach{$(i,j) \in F_A \times F_B$}{
        generate $C=(i,j,t,o)$ for $t \in \mathcal{T}$ if analytic criterion holds under $T^*$, with $o$ read at $T^*$\;
    }
    \lIf{any Mate type $\notin \mathcal{T}$ or fails geometric check}{skip $\kappa$}
    normalize by equation signature $\to \mathcal{Q} = \{q_1,\dots,q_{|\mathcal{Q}|}\}$\;
    discard $q$ with $\operatorname{rank} J_q(T^*) = 0$\;
}

\tcp{Constraint set construction and verification}
\ForEach{verified occurrence $\kappa$}{
    $r^* \leftarrow \operatorname{rank} \bigl[J_{q_1}(T^*)^\top \;\cdots\; J_{q_{|\mathcal{Q}|}}(T^*)^\top\bigr]^\top$\;
    $\mathcal{G}_\kappa \leftarrow \varnothing$\;
    \ForEach{$S \in \operatorname{rank\_minimal\_bases} (\mathcal{Q},\,r^*)$}{
        solve $S$ using part geometry only ($T^*$ not used as initialization)\;
        $n_S \leftarrow 0$; $f_S \leftarrow 0$\;
        \ForEach{solved pose $T$}{
            $n_S \leftarrow n_S + 1$\;
            \lIf{residual$(S,T) > 10^{-4}$ \textbf{or} rank inconsistent \textbf{or} pose inconsistent with $T^*$ \textbf{or} interference check fails}{$f_S \leftarrow f_S + 1$}
        }
        \lIf{$n_S > 0$ \textbf{and} $f_S = 0$}{$\mathcal{G}_\kappa \leftarrow \mathcal{G}_\kappa \cup \{S\}$}
    }
}

\tcp{Deduplication and fusion}
\ForEach{group $\mathcal{O}_x$ sharing the same part geometry}{
    verify rigid mapping and face bijection\;
    remap face indices and invert the pose if the part order is swapped\;
    \lIf{remapped residual $> 10^{-4}$}{skip occurrence}
    $\mathcal{G}_x \leftarrow \operatorname{Unique}\!\Bigl( \bigcup_{\kappa\in\mathcal{O}_x} \operatorname{Map}_{\kappa\to x}(\mathcal{G}_\kappa) \Bigr)$\;
}
\KwRet{$\{(x,\,\mathcal{G}_x) : |\mathcal{G}_x| \ge 1\}$}
\end{algorithm*}

\subsubsection{Geometric Inputs and Reference Pose}
We construct face-level constraint set labels from raw CAD assembly documents that carry instance-level context, mating relationships, and reference configurations.
Each part $P$ is translated to its centroid $\bar{\mathbf{y}}$ and rotated by $R_P \sim \mathrm{Uniform}(SO(3))$, giving augmented points $\tilde{\mathbf{y}} = R_P(\mathbf{y} - \bar{\mathbf{y}})$.
We write $\tilde{T}_P$ for this map and $T_P$ for the pose of $P$ in its assembly.
Each constrained instance pair with verified endpoints and transforms is an occurrence $\kappa$, and its reference relative pose, denoted $T^*$ throughout, is
\begin{equation}
T^* = \tilde{T}_A\,T_A^{-1}\,T_B\,\tilde{T}_B^{-1}.
\end{equation}

\subsubsection{Atom Generation and Orientation}  
All cross-part face combinations $F_A \times F_B$ are enumerated, and atoms $C = (i,j,t,o)$ are generated for $t \in \mathcal{T} = \{\textsc{Coincident}, \textsc{Concentric}, \textsc{Tangent}\}$ when the analytic criterion holds under $T^*$, with the orientation $o$ of the outward normals read at $T^*$.
This use of $T^*$ is confined to label construction.
At test time every surface-type-compatible triple $(i,j,t)$ contributes both orientations to $\mathcal{E}_x$, so the candidate set needs no reference pose (\S\ref{sec:setup}).
The orientation $o$ is the mate alignment of the source CAD system, anti-aligned when the outward normals of the two faces are opposite at the contact and aligned when they coincide, both taken at $T^*$.
Anti-aligned keeps the material of the two parts on opposite sides of the common tangent plane, which is how a physical pairing touches, whereas aligned keeps it on the same side and corresponds to one part embedding in the other.
A concave face has its outward normal pointing into the cavity, so a shaft tangent to a bore is anti-aligned, and inner and outer tangency follow from $o$ together with the convexity of the two faces rather than forming separate labels.
Any instance pair containing a Mate type outside $\mathcal{T}$ is excluded in full from the pool, and the exclusion acts on the occurrence before fusion, so other occurrences of the same part pair can still contribute verified sets.
The generated atoms are normalized by constraint equation signature into groups $\mathcal{Q} = \{q_1, \dots, q_{|\mathcal{Q}|}\}$, and those with
\begin{equation}
\operatorname{rank} J_q(T^*) = 0
\end{equation}
are discarded, where $J_q(T^*)$ is the Jacobian of the residual of $q$ with respect to a pose perturbation at $T^*$, since a group of rank zero imposes no first-order constraint on the pose.
Mate types outside $\mathcal{T}$, such as distance, angle, parallel, and perpendicular, are excluded for two reasons.
The atom $(i,j,t,o)$ records a face-pair contact with a discrete alignment, so distance and angle would each need an additional continuous parameter, while parallel and perpendicular state a non-contact relation that neither the analytic criterion above nor the interference check of the verification stage is defined against at all, so such Mates are dropped.

\subsubsection{Minimal Combinations and Verification}
Stacking the Jacobians of all groups at $T^*$ in a fixed row order gives the rank used as the completion target
\begin{equation}
r^* = \operatorname{rank}\!\begin{bmatrix}
  J_{q_1}(T^*) \\ \vdots \\ J_{q_{|\mathcal{Q}|}}(T^*)
\end{bmatrix},
\end{equation}
and a subset $S \subseteq \mathcal{Q}$ is a minimal valid combination when
\begin{equation}
\operatorname{rank} J_S(T^*) = r^*, \quad
\forall\, q \in S:\;
\operatorname{rank} J_{S \setminus \{q\}}(T^*) < r^*.
\end{equation}
Each combination is solved independently with $T^*$ not used as an initialization.
A combination enters $\mathcal{G}_\kappa$ only when the solver returns at least one solution and every returned solution passes every check, so a solution outside the recorded class excludes it.
The residuals of $S$ and the source Mates are below $10^{-4}$, the rank and null space at $T$ are consistent with $r^*$, $T$ is consistent with $T^*$, and the two solids pass the interference check.
The pose check compares $T$ with $T^*$ directly; a placement that differs from $T^*$ by a symmetry of the parts is still counted as inconsistent.
Every check of Algorithm~\ref{alg:pipeline} uses the tolerances of Table~\ref{tab:app-tolerances}, with $\sigma_{\max}$ the largest singular value of the matrix.
Interference is measured with OpenCascade, and a diameter bound only selects thread-check cases, with accepted exceptions keeping their policy labels unchanged in the release.

\begin{table}[t]
    \centering
    \caption{Tolerances enforced by the pipeline of Algorithm~\ref{alg:pipeline}.
    Set verification applies per candidate combination.
    Cross-occurrence fusion applies when geometrically identical pairs are merged.}
    \label{tab:app-tolerances}
    \small
    \setlength{\tabcolsep}{2pt}
    \begin{tabular}{@{}ll@{}}
        \toprule
        Check                            & Tolerance \\
        \midrule
        \multicolumn{2}{@{}l}{\itshape Set verification} \\
        Residual, per component          & $10^{-4}$ \\
        Pose vs.\ $T^*$, transl.         & $0.001$\,mm \\
        Pose vs.\ $T^*$, rot.            & $0.001^\circ$ \\
        Null-space proj. dist.           & $10^{-4}$ \\
        Numerical-rank floor             & $\max(10^{-7},10^{-7}\sigma_{\max})$ \\
        \addlinespace[2pt]
        Solid overlap, general           & $0.001$\,mm$^3$, contact permitted \\
        \quad shaft-in-bore, in fit      & $0.1$\,mm diametral \\
        \quad shaft-in-bore, outside fit & $0.001$\,mm$^3$ \\
        \quad simplified thread          & $0.001$\,mm$^3$ new and total \\
        Thread-check diam. bound         & $2.0$\,mm \\
        \midrule
        \multicolumn{2}{@{}l}{\itshape Cross-occurrence fusion} \\
        Rigid map, linear dev.           & $10^{-5}$\,mm \\
        Volume $|V-V'|$, mm$^3$          & $\max(10^{-6},10^{-9}\max(V,V'))$ \\
        Area $|A_f-A_{f'}|$, mm$^2$      & $\max(10^{-7},10^{-9}\max(A_f,A_{f'}))$ \\
        Remapped residual                & $10^{-4}$ \\
        \bottomrule
    \end{tabular}
\end{table}

\subsubsection{Cross-Occurrence Fusion and Deduplication} 
Geometrically identical part pairs arising from different occurrences or assemblies are merged using a verified rigid-body mapping and face bijection, with face indices remapped and residuals recomputed after mapping.
The final pool then collects and aggregates the verified combinations across all contributing occurrences of the pair:
\begin{equation}\label{eq:app-pool}
\mathcal{G}_x = \operatorname{Unique}\!\left(
  \bigcup_{\kappa \in \mathcal{O}_x} \operatorname{Map}_{\kappa \to x}
  (\mathcal{G}_\kappa)
\right),
\end{equation}
where $\mathcal{O}_x$ is the set of occurrences mapped to $x$ and sets within $\mathcal{G}_x$ remain alternatives.
Occurrences whose mapped reference poses coincide record the same assembly $k$, and their sets form $\mathcal{G}_x^{(k)}$, so the pool $\mathcal{G}_x=\bigcup_k\mathcal{G}_x^{(k)}$ is grouped by its recorded assembly, as in \S\ref{sec:setup} of the main text.

Deduplication first checks exact STEP file identity.
For distinct files, volume, area, and inertia invariants shortlist candidate matches, and each candidate rigid mapping is verified against the representative geometry through solid differences in both directions, common trimmed-face areas and their differences, boundary-vertex distances in both directions, and a one-to-one mapping of the faces.
The linear, volume, and area deviations are bounded by the tolerances of Table~\ref{tab:app-tolerances}, with $V,V'$ the volumes of the two solids and $A_f,A_{f'}$ the areas of matched faces, and when symmetry admits several mappings the bounded search keeps one verified mapping.
A source relative pose is transformed into the representative frames by the mappings of the two parts and inverted when the part order is swapped, face indices are remapped through the verified bijections, and the residuals are evaluated again in the representative frames.
Atoms of different occurrences are never combined into one set.
The verified mapping induces a one-to-one correspondence between the faces of the two copies, through which the sets of the second occurrence are rewritten in the face indices of the first.
A rewritten set already present in the pool is discarded and one that differs from every member is kept as a further alternative, so deduplication acts on sets rather than on occurrences.
Swapping the part order leaves $o$ unchanged, since each normal is fixed by its solid and $o$ records whether the normals agree or oppose each other.

\subsection{Dataset Statistics}
\label{app:dataset:statistics}

\begin{figure*}[t]
    \centering
    \begin{subfigure}[t]{.295\textwidth}
        \centering
        \includegraphics[width=\linewidth,height=1.404in]{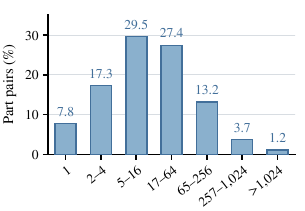}
        \caption{Records per pair.}
        \label{fig:dataset_key_statistics_a}
    \end{subfigure}%
    \begin{subfigure}[t]{.22925\textwidth}
        \centering
        \includegraphics[width=\linewidth,height=1.404in]{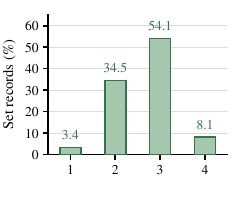}
        \caption{Atoms per set.}
        \label{fig:dataset_key_statistics_b}
    \end{subfigure}%
    \begin{subfigure}[t]{.18575\textwidth}
        \centering
        \includegraphics[width=\linewidth,height=1.404in]{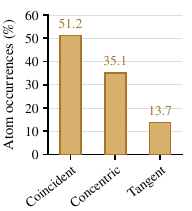}
        \caption{Occurrences by type.}
        \label{fig:dataset_key_statistics_c}
    \end{subfigure}%
    \begin{subfigure}[t]{.29\textwidth}
        \centering
        \includegraphics[width=\linewidth,height=1.404in]{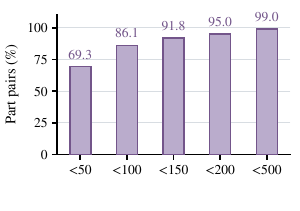}
        \caption{Faces per part pair.}
        \label{fig:dataset_key_statistics_d}
    \end{subfigure}%
    \caption{Statistics of the full dataset (32,955 part pairs and 3,295,590 constraint combinations).
    (a) Percentage of part pairs in each bin of combination records per pair.
    (b) Percentage of combination records with each number of constraint atoms.
    (c) Share of all atom occurrences for each constraint type.
    Each atom is counted once per record in which it appears.
    (d) Cumulative percentage of pairs for which both parts have fewer faces than the indicated threshold.}
    \label{fig:dataset_key_statistics}
\end{figure*}

The full dataset contains 32,955 part pairs and 3,295,590 constraint combinations (\cref{fig:dataset_key_statistics}).
Each target is a complete set of typed face-to-face constraints.
Of these pairs, 92.2\% carry more than one combination record (\cref{fig:dataset_key_statistics}a): 17.3\% have two to four records, 56.9\% have five to 64, and 18.1\% have more than 64.
Combinations are short, with one atom in 3.4\% of records, two in 34.5\%, three in 54.1\%, and four in 8.1\% (\cref{fig:dataset_key_statistics}b).
Coincident accounts for 51.2\% of atom occurrences, Concentric for 35.1\%, and Tangent for 13.7\% (\cref{fig:dataset_key_statistics}c).
The verified pools do not enumerate all valid sets.
Both parts have fewer than 100 faces in 86.10\% of pairs and fewer than 200 in 95.03\% (\cref{fig:dataset_key_statistics}d).
These statistics characterize the task as predicting variable-length constraint sets with multiple acceptable verified outputs.
The 3,295,590 combinations are alternative constraint sets over the same 32,955 pairs rather than independent samples, so they do not multiply the geometric diversity of the benchmark.
That diversity is set by the parts: the collection holds 678 pair groups and 24,236 distinct part geometries, and most geometries appear in only one or two pairs, so the underlying variety stays far below the combination count.

\section{Experiments}
\label{app:experiments}

This section supplements \S\ref{sec:experiments} with the setup behind its results and with analyses that do not fit in the main text.
\S\ref{sec:app:baselines} gives the implementation of every baseline and \S\ref{app:metrics} the full metric definitions, including the diagnostic.
\S\ref{app:impl} covers the architecture, training, and inference configuration, and \S\ref{app:ablation} the sweeps behind the ablation settings.
\S\ref{app:search} and~\ref{app:further} report the search-stage breakdown and the sensitivity to rescaling, \S\ref{app:dataset:audit}--\ref{app:diversity} the out-of-pool audit, the error analysis, atom-level precision and recall, further qualitative results, and top-5 diversity, and \S\ref{app:significance} the paired bootstrap tests.
\S\ref{app:data-corpus} describes the data corpus and the split leakage check, and \S\ref{app:fusion360-classwise} the class-wise transfer results.
Unless stated otherwise, all results in this appendix use the seed-42 checkpoint and the same 2{,}733 test pairs with at most 100 faces per part as Table~\ref{tab:main}. Captions name any result that uses another checkpoint or test subset.

\subsection{Baseline Implementation Details}
\label{sec:app:baselines}

This appendix describes the implementation of every baseline in \S\ref{sec:baselines} and provides the full definition of each evaluation metric in \S\ref{sec:exp_setup}.
All methods receive the same part-pair inputs, are trained on the same split, and return five complete constraint sets evaluated under the same protocol.
CC, Hard-EM, RT-MLE, and MR-MLE keep the UniCon encoder and pair interaction unchanged and differ in the per-pair training objective, so their rows of Table~\ref{tab:main} compare objectives on a shared backbone.
CC and Hard-EM also differ from UniCon in decoding and search: CC emits a set in one fixed canonical order, both search with beam width 5, whereas UniCon marginalizes over orders and searches with beam width 32 followed by exact rescoring.
The remaining learned baselines use their own encoders and inference procedures, so comparisons with them reflect differences across whole systems rather than objectives alone, a looser control.

\paragraph{Non-learning baselines.}
\begin{itemize}
    \item \textbf{Geometric Rule Matching (GRM)} proposes \textsc{Concentric} constraints between cylindrical faces of equal radius, \textsc{Coincident} constraints between planar faces, and \textsc{Tangent} constraints between cylindrical and planar or cylindrical faces with compatible dimensions.
Candidate sets are ranked by dimensional agreement, and the top five are returned as its predicted constraint sets for the pair.
    \item \textbf{Nearest-Neighbor Constraint Transfer (NN-Transfer)} retrieves the most similar training part pair in a learned part-embedding space and transfers its verified sets through correspondences between geometrically matching faces.
    Up to five verified sets of the retrieved pair are returned after correspondence remapping.
    If fewer are available, the next nearest neighbor fills the remaining slots.
\end{itemize}

\paragraph{CAD joint prediction.}
\begin{itemize}
    \item \textbf{JoinABLe}~\cite{Willis2022Joinable} predicts joints between B-Rep entities.
    We restrict its input to faces and adapt its pairwise prediction to our constraint types, which also requires predicting the orientation of each atom alongside its type.
    Complete sets are composed by greedily selecting the top-scoring atoms until no remaining face pair improves the set score, and the five highest-scoring complete sets are returned as its predictions.
\end{itemize}
JoinABLe is trained on a single annotated set per sample, following its original setting.
The dagger~($\dagger$) in Table~\ref{tab:main} marks this adaptation, whereas \S\ref{sec:rq6} keeps its original task.

\paragraph{Strategies for learning from multiple valid answers.}
\begin{itemize}
    \item \textbf{Union-BCE} treats every atom as an independent binary label, with the union of all verified sets as positives.
    At test time, the top-scoring atoms are assembled into five complete sets by a greedy threshold search over the atom scores, stopping at five.
    \item \textbf{Classifier Chain (CC)}~\cite{Read2011Classifier} models a set as a sequence in a fixed canonical order and is trained on one fixed verified set.
    Five candidate sets are produced by beam search over the chain, with width five.
    \item \textbf{Hard-EM}~\cite{Min2019Discrete} maximizes the likelihood of only the currently most probable verified set at each step, updated each epoch, and uses the same beam search as CC at inference, with the same beam width.
    \item \textbf{Multiple Choice Learning (MCL)}~\cite{Abner2012Multiple} gives the decoder five heads trained with a relaxed winner-takes-all loss, and each head returns one set at test time.
    \item \textbf{DETR-Set}~\cite{Carion2020End} predicts atoms in parallel slots matched to a verified set by Hungarian assignment during training.
    Five candidates are produced by sampling the slot outputs independently at test time.
    \item \textbf{CVAE}~\cite{Kihyuk2015Learning} models the multiplicity of valid sets through a latent variable, and five candidates are produced by sampling the latent code five times and decoding each draw independently at test time.
    \item \textbf{AAGNet+BCE}~\cite{Wu2024AAGNet} combines the AAGNet face encoder with a pair MLP scorer under independent multi-label training, and set assembly follows Union-BCE at test time, exactly as in that baseline.
\end{itemize}

\paragraph{UniCon variants.}
\begin{itemize}
    
    \item \textbf{Multi-Reference MLE (MR-MLE)} averages the negative log-likelihood over all verified sets of the pool with equal weight at each training step.
    \item \textbf{Random-Target MLE (RT-MLE)} samples one verified set from $\mathcal{G}_x$ as the target at each training step.
    With uniform draws it is a stochastic form of MR-MLE, matching its pool average in expectation.
\end{itemize}
Both keep UniCon's architecture and inference, with beam search and exact rescoring of the short list.
Table~\ref{tab:app-objectives} contrasts the per-pair objectives that use verified sets.
UniCon's objective is the only one that sums probability over the pool before taking the logarithm.
RT-MLE and MR-MLE score a set with the order-marginalized $p_\theta(S\mid x)$ of Eq.~\eqref{eq:obj}, as UniCon does, so they differ from UniCon only in how verified sets are combined; CC instead scores a set in one fixed canonical order.
RT-MLE is the closest variant but never exceeds UniCon: on BestSetF1 the margin is 0.17 points at $K=1$, 0.42 at $K=3$, and 2.25 at $K=5$, and on exact-match Hit it is 1.79, 1.39, and 3.66 points.

\begin{table}[t]
    \centering
    \small
    \caption{Per-pair objectives using verified sets.
    $p(S\mid x)$ is each method's set likelihood, and $p_\theta$ sums over all orderings (\S\ref{sec:method:decoder}).}
    \label{tab:app-objectives}
    \begin{tabular}{ll}
        \toprule
        Method  & Objective \\
        \midrule
        CC      & $-\log p(S_0\mid x)$ for a fixed $S_0\in\mathcal{G}_x$ \\
        Hard-EM & $-\log p(S^\star\mid x)$, $S^\star=\arg\max_{S\in\mathcal{G}_x}p(S\mid x)$ \\
        RT-MLE  & $-\log p(S'\mid x)$, $S'$ drawn from $\mathcal{G}_x$ per step \\
        MR-MLE  & $-\frac{1}{|\mathcal{G}_x|}\sum_{S\in\mathcal{G}_x}\log p(S\mid x)$ \\
        UniCon  & $-\log\sum_{S\in\mathcal{G}_x}p_\theta(S\mid x)$ \\
        \bottomrule
    \end{tabular}
\end{table}

\subsection{Evaluation Metrics}\label{app:metrics}

This section defines the three primary metrics reported in Table~\ref{tab:main} and one diagnostic used in later appendices.

Let $\hat{S}_1,\dots,\hat{S}_K$ be the $K$ highest-ranked sets returned for a pair $x$ (\S\ref{sec:method:decoder}), and let $\mathcal{G}_x$ be its pool of verified sets (\S\ref{sec:setup}).
We report $K\in\{1,3,5\}$ with Hit@5 as the primary metric, and every metric is averaged over the test pairs.
A prediction outside $\mathcal{G}_x$ counts as incorrect even if it is physically valid, since no solver is invoked at evaluation time.

\textbf{Hit@$K$} measures whether any of the top-$K$ returned predictions exactly matches a member of the pool,
\begin{equation}
    \text{Hit@}K = \mathbf{1}\!\left[\exists\, i \leq K,\, \hat{S}_i \in \mathcal{G}_x\right].
\end{equation}
An exact match needs the same atoms $C=(i,j,t,o)$, so face pair, type, and orientation of every atom must agree.

\textbf{CoverAcc@$K$} relaxes exact match and asks whether any top-$K$ prediction contains a pool member as a subset,
\begin{equation}
    \text{CoverAcc@}K = \mathbf{1}\!\left[\exists\, i \leq K,\, \exists\, S^* \in \mathcal{G}_x,\, S^* \subseteq \hat{S}_i\right].
\end{equation}
This relaxation suits constraint sets because each class is upward closed in $2^{E_k}$.
Adding an atom $C\in E_k$ to a member of $\mathcal{V}_x^{(k)}$ yields another member (Theorem~\ref{thm:main}), so a prediction $\hat{S}_i\supseteq S^*$ with $\hat{S}_i\subseteq E_k$ produces the same assembly, whereas a prediction that omits an atom of $S^*$ may under-constrain the pair.
The inclusion is therefore checked in one direction only, and $\text{CoverAcc@}K\ge\text{Hit@}K$ holds pointwise.
Because no solver is invoked, the check cannot verify $\hat{S}_i\subseteq E_k$, so a prediction that adds an atom incompatible with $D_k$ is also credited.
CoverAcc@$K$ therefore credits supersets that no solver would accept, so it is optimistic relative to Hit@$K$, but it does not certify that the returned set is valid, which requires a solver call.
Concretely, 4.97\% of all top-5 predictions fail to yield a valid pose under the solver (\S\ref{app:errors}), so at least 95.03\% of pairs have a valid prediction among their five.
CoverAcc@5 is far below that fraction, so it is not an upper bound on how often a valid or correct assembly is reachable; it should be read as an optimistic score relative to Hit rather than as an estimate of feasibility.

\textbf{BestSetF1@$K$} reports the maximum atom-level Dice coefficient over the top-$K$ predictions and the pool,
\begin{equation}
    \text{BestSetF1@}K = \max_{i \leq K,\, S^* \in \mathcal{G}_x} \frac{2\,|\hat{S}_i \cap S^*|}{|\hat{S}_i| + |S^*|},
\end{equation}
which credits near-misses that are correct on most atoms.

\begin{table}[t]
    \centering
    \small
    \caption{Hit@5, Coverage@5, and CoverAcc@5 by pool size and by the number $n_x$ of distinct constraint sets in the original labels of a pair, before pool expansion; $n_x$ counts sets rather than assemblies.
Each grouping partitions the same test pairs, and $n_x\le|\mathcal{G}_x|$ because every original set is kept in the pool, so pairs with $n_x=1$ can still have $|\mathcal{G}_x|>1$.}
    \label{tab:app-slices}
    \footnotesize
    \setlength{\tabcolsep}{3pt}
    \begin{tabular}{lrrrr}
        \toprule
        Slice               & Share (\%) & Hit@5 (\%) & Coverage@5 (\%) & CoverAcc@5 (\%) \\
        \midrule
        All                 & 100.0 & 69.12 & 10.76 & 71.13 \\
        $|\mathcal{G}_x|>1$ & 95.8 & 69.70 & 8.75 & 71.46 \\
        $|\mathcal{G}_x|=1$ & 4.2 & 56.03 & 56.03 & 63.79 \\
        $n_x>1$             & 42.9 & 66.33 & 6.64 & 67.69 \\
        $n_x=1$             & 57.1 & 71.22 & 13.85 & 73.72 \\
        \bottomrule
    \end{tabular}
\end{table}

\textbf{Diagnostics.}
One further quantity complements Table~\ref{tab:main} but is excluded from it because it depends on pool size rather than model quality alone and is most useful as a diagnostic tool rather than as a benchmark.
Coverage@5 is the fraction of the pool recovered by the top-5 list of a method,
\begin{equation}
    \text{Coverage@5} = \frac{\left|\left\{S^* \in \mathcal{G}_x \mid \exists\, i \leq 5,\, \hat{S}_i = S^*\right\}\right|}{|\mathcal{G}_x|},
\end{equation}
which is capped at $\min(1,5/|\mathcal{G}_x|)$ for every method, including an oracle given $\mathcal{G}_x$.
It counts alternative formulations of one assembly separately.
The intended assembly is not identifiable from geometry alone (Proposition~\ref{prop:intent-ceiling}), so it is not a target.
Table~\ref{tab:app-slices} reports it next to Hit@5 or CoverAcc@5.
The pool-size split asks whether the ranker finds one of several verified sets, and the original-label split, which partitions the pairs by how many distinct constraint sets their labels hold before expansion, asks whether pairs annotated with several sets are harder.

Pairs whose pool holds a single verified set have the lowest Hit@5 at 56.03\%. They account for 4.2\% of the test pairs. Their assembly-clustered 95\% bootstrap interval spans [46.29, 65.81]\%.
Coverage@5 equals Hit@5 on that slice, since the denominator is one, and the two quantities separate only where the pool is larger.
Pairs whose original labels hold several distinct constraint sets score 4.89 percentage points lower on Hit@5 than pairs whose labels hold one. Coverage@5 and CoverAcc@5 also decrease on that slice.
Pairs with more than one verified set reach 69.70\% Hit@5, 0.58 percentage points above the overall result.

\textbf{Confidence intervals.}
The error bars in Figs.~\ref{fig:ablation} and~\ref{fig:component} are 95\% bootstrap intervals over 2,000 replicates. Each replicate resamples source assemblies and includes all test pairs from each sampled assembly.

\subsection{Model Implementation Details}
\label{app:impl}

Table~\ref{tab:app-arch} lists the architecture settings of UniCon, and the training and inference settings are given in \S\ref{sec:baselines}.

\begin{table}[t]
    \centering
    \small
    \caption{Architecture settings of UniCon.}
    \label{tab:app-arch}
    \begin{tabular}{ll}
        \toprule
        Component                    & Setting \\
        \midrule
        Face embedding               & $d=256$ \\
        Face view                    & $G\times G$ grid, $G=10$, $N_p=100$ \\
        Topology view                & 3 rounds over the coedge graph \\
        Part Context view            & 4-head self-attention \\
        QGF                          & $n_q=12$, $\mathbf{q}\in\mathbb{R}^{24}$ \\
        Metric channel               & $d_P=7$, $d_f=10$ \\
        Order descriptor             & $d_\psi=6$ \\
        SelfAttn                     & 1 layer shared by both parts \\
        QueryAttn                    & 2 layers, 16 relation tokens \\
        CrossAttn                    & 2 rounds, one weight set per part \\
        Size-Ratio Kernel            & $\sum_\alpha n^\alpha_\lambda=14$ \\
        Axial attention              & 2 rounds, rows then columns \\
        Decoder width                & 512 \\
        Relation term $\mathbf{r}_C$ & 13 channels per part, $4\times13=52$ \\
        \bottomrule
    \end{tabular}
\end{table}

\paragraph{Order descriptor.}
The descriptor $\boldsymbol\psi_f$ groups the faces of one part by a discrete geometric key.
A first-level key holds the surface type, the quantized area and radius, and the face-reversal flag, where the quantizer rounds $\log v$ to three decimals for $v>0$ and assigns a common sentinel otherwise.
The second-level key adds the number of distinct adjacent faces and the sorted multiset of their first-level keys, and faces with equal second-level keys form a group.
Key equality is an operational criterion and does not certify a rigid symmetry of the part.
Within a group of size $g$, faces are ranked in their stored order.
The six entries of $\boldsymbol\psi_f$ are the stored face index divided by $\max(1,|F_P|-1)$, an indicator of $g>1$, the rank divided by $\max(1,g-1)$, indicators of the first and the last face of a group with $g>1$, and $\log g/\log 50$.
Tied faces can therefore receive different descriptors through their stored order.
The Random entry of Fig.~\ref{fig:component}\subref{fig:rq3_variants} applies a fixed permutation to the pair-geometry rows that reach the pair grid, drawn once per part from the master seed and reused at every step.
It moves each 15-dimensional row with its moving-face column and leaves the face tokens, the labels, and the indices in place, so the distribution of the geometric values is preserved while their correspondence to the face pairs is destroyed entirely.

\paragraph{Quality scores.}
Table~\ref{tab:app-qgf} lists the $n_q=12$ quality scores $\boldsymbol\rho$ and their known bits $\mathbf{k}$, in the order of the cache builder and final feature specification.
Fractions are means of the indicated Boolean masks, where a known score of zero contributes $(0,1)$ to $\mathbf{q}$ and an unknown one $(0,0)$.
All entries feed one MLP that outputs the four view weights, so a score tied to one view can affect the others, and the mask $\boldsymbol\varepsilon$ is computed separately.
The Face view is available if any grid point is valid, the Topology view if the face topology is valid, and the Edge view if an incident edge has valid topology and a valid curve sample.
The Part Context view is available to faces with an available local view, and a part with no such face is rejected outright during the construction of the feature cache.

\begin{table}[t]
    \centering
    \small
    \caption{Quality scores $\boldsymbol\rho$ of QGF and their known bits $\mathbf{k}$.
    Edge-based fractions are 0 for a face without incident edges.}
    \label{tab:app-qgf}
    \begin{tabular}{lc}
        \toprule
        Score                                        & $\mathbf{k}$ \\
        \midrule
        UV grid valid fraction                       & 1 \\
        Trim-known fraction                          & 1 \\
        Curvature valid fraction                     & 1 \\
        Face numerically valid                       & 1 \\
        Face topology valid                          & 1 \\
        Edge curve valid fraction                    & 1 \\
        Boundary measurement valid fraction          & 1 \\
        Edge numerical valid fraction                & 1 \\
        Surface integration succeeded (always 1)     & 1 \\
        Unit conversion verified (always 1)          & 1 \\
        Local frame reliability (always unavailable) & 0 \\
        Mesh fallback available (always 0)           & 1 \\
        \bottomrule
    \end{tabular}
\end{table}

\subsection{Ablation Details}
\label{app:ablation}

In Fig.~\ref{fig:ablation}\subref{fig:rq2_encoder}, HCAD denotes Hierarchical CADNet~\cite{Colligan2022Hierarchical}.
Table~\ref{tab:app-rq3} lists the four combinations of the metric channel M and $\boldsymbol\psi_f$ behind the differences reported in \S\ref{sec:rq3} above.

\begin{table}[t]
    \centering
    \small
    \caption{Metric channel M and order descriptor $\boldsymbol\psi_f$ in RQ3.
    All four rows use the setting of Fig.~\ref{fig:component}\subref{fig:rq3_variants}.}
    \label{tab:app-rq3}
    \begin{tabular}{cclr}
        \toprule
        M      & $\boldsymbol\psi_f$ & Label in Fig.~\ref{fig:component}\subref{fig:rq3_variants} & Hit@5 (\%) \\
        \midrule
        \xmark & \xmark              & w/o M+$\boldsymbol\psi$                                    & 64.65 \\
        \xmark & \cmark              & w/o M                                                      & 66.15 \\
        \cmark & \xmark              & w/o $\boldsymbol\psi$                                      & 64.07 \\
        \cmark & \cmark              & Full                                                       & 69.12 \\
        \bottomrule
    \end{tabular}
\end{table}

\paragraph{Size-Ratio Kernel.}
Radius uses $\{0.01,0.03,0.1,0.3,1.0\}$, diameter and perimeter share $\{0.05,0.2,1.0\}$, and area uses $\{0.1,0.5,2.0\}$, so the counts are 5, 3, 3, and 3.
The bandwidths are fixed constants and are not learned, and each response is an exponential kernel on the difference of log sizes, which makes them dimensionless rather than tolerances in millimetres.
Diameter and perimeter are logged after adding a fixed offset $\varepsilon=0.01\,\mathrm{mm}$, which keeps the logarithm finite for vanishing sizes and is the only length scale in the kernel.
Area is defined on every face, so $\beta^{\mathrm{area}}_{ij}\equiv1$.
The Single variant of \S\ref{sec:rq4} keeps one fixed bandwidth per attribute and repeats each response to the original width, at $0.1$ for radius, $0.2$ for diameter and perimeter, and $0.5$ for area, which matches the parameter count while representing a single scale.
In Table~\ref{tab:app-rq3}, comparing the rows with and without M yields a Hit@5 difference of $+2.96$ percentage points with $\boldsymbol\psi_f$ and $-0.59$ points without it.
The corresponding paired assembly-bootstrap 95\% intervals are $[1.48, 4.49]$ and $[-2.02, 0.83]$ points.
Full uses the main model configuration, as described in Fig.~\ref{fig:ablation}.

\paragraph{Width and grid.}
The encoder width and the Face-view grid were fixed in a preliminary tuning sweep, and the selected setting ($G=10$, $d=256$) is the default for every later result, including Table~\ref{tab:main}.

\begin{table}[t]
    \centering
    \small
    \caption{Hit@5 for Face-view grid size and encoder width settings. The default ($G=10$, $d=256$) reaches 69.12\%. $\Delta$ is relative to the default in percentage points.}
    \label{tab:app-sweep}
    \footnotesize
    \setlength{\tabcolsep}{3pt}
    \begin{tabular}{lrrr}
        \toprule
        Setting           & Hit@5 & $\Delta$ & Parameters \\
        \midrule
        $G=6$             & 68.39 & -0.73 & 10.77\,M \\
        $G=8$             & 69.05 & -0.07 & 10.77\,M \\
        $G=10$ (default)  & 69.12 & 0.00  & 10.77\,M \\
        $G=12$            & 69.01 & -0.11 & 10.77\,M \\
        $d=128$           & 68.79 & -0.33 & 4.96\,M \\
        $d=256$ (default) & 69.12 & 0.00  & 10.77\,M \\
        \bottomrule
    \end{tabular}
\end{table}

Table~\ref{tab:app-sweep} reports the sweep, across which Hit@5 stays within 0.73 points of the default.
At a fixed 10.77\,M parameters the grid size moves Hit@5 by at most 0.73 points, while halving the encoder width to $d=128$ removes 5.81\,M parameters at a cost of 0.33 points.

\paragraph{Training face-count upper bound.}
UniCon uses a training upper bound of 100 faces per part.
For bounds of 30, 50, 70, 100, 150, 200, and 500 faces, scoring each model on the test pairs within its own bound moves the overall Hit@5 from 73.84\% to 65.95\%.
This decline reflects the harder pairs that larger bounds admit rather than a loss of accuracy within a face-count bin: the seven bounds differ by at most 4.4 points in every bin they share and show no monotone trend, and on the 1{,}644 pairs with at most 30 faces Hit@5 stays between 73.84\% and 76.28\%.
A bound of 100 faces therefore trades reach against training cost; it accommodates the 86.10\% of pairs whose parts both have fewer than 100 faces (Fig.~\ref{fig:dataset_key_statistics}d).

\subsection{Search and Latency}
\label{app:search}

\begin{figure}[t]
    \centering
    \includegraphics[width=0.95\linewidth]{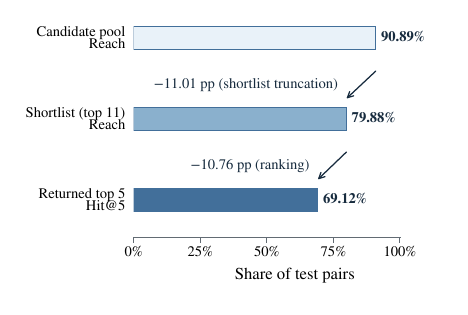}
    \caption{Candidate-pool reach, top-11 short-list reach, and Hit@5 for the returned sets on the test pairs of Table~\ref{tab:app-stages}.
    Arrows show the percentage-point loss between stages.}
    \label{fig:app-search}
\end{figure}

We locate pool hits at three nested stages of inference, all with the same test pairs as denominator: the completed distinct nonempty beam candidates, the short list of at most 11 sets, and the five sets returned after exact rescoring.
A pair counts at a stage if any of its sets there belongs to $\mathcal{G}_x$ (Fig.~\ref{fig:app-search}).
Returning the top five of the same short list by beam score isolates the effect of the exact DP rescoring.
At Hit@1, exact rescoring adds 2 hits and removes 2. At Hit@5, it adds 2 hits and removes 4.
A separate reranking analysis compared 26 strategies, including MBR-F1, equivalence-signature probability merging, length correction, and \textsc{Stop}-probability correction. Exact DP rescoring matched or exceeded their Hit@5 in that analysis.

\begin{table}[t]
    \centering
    \small
    \caption{Hit rates and reach (\%) on the test pairs of Table~\ref{tab:main}.
    Reach is the percentage of pairs with a pool member anywhere among the candidates at that stage.
    The beam-score row gives Hit@5 on the same short list before exact rescoring.}
    \label{tab:app-stages}
    \begin{tabular}{lrrrr}
        \toprule
        Stage                & Reach & Hit@1 & Hit@3 & Hit@5 \\
        \midrule
        Beam candidates      & 90.89 & 33.70 & 58.32 & 69.19 \\
        Short list (11 sets) & 79.88 & 33.70 & 58.32 & 69.19 \\
        Returned top five    & --    & 33.70 & 58.32 & 69.12 \\
        Beam-score ordering  & --    & --    & --    & 69.19 \\
        \bottomrule
    \end{tabular}
\end{table}

Truncating the beam to the short list lowers reach by 11.01 percentage points. Returning the top five costs a further 10.76 points (Table~\ref{tab:app-stages}). At Hit@5, beam-score ordering reaches 69.19\% and exact rescoring reaches 69.12\%.

Tables~\ref{tab:app-latency} and~\ref{tab:app-beam} share the timing panel on a single NVIDIA A100-PCIE-40GB.
We time inference at batch size one in FP32 and synchronise the GPU at stage boundaries.
After eight warm-up pairs, we time all four widths on the same 256 randomly sampled test pairs (seed 42), balancing the order of the widths across pairs.
We retain the preprocessed input cache of these pairs across widths and rerun the encoder for each width.
Each timing run starts with the input assembly and ends when the decoder returns its five predicted constraint sets.
\begin{table}[t]
    \centering
    \small
    \caption{Per-pair inference time at beam width 32 on the 256-pair timing subset of Table~\ref{tab:app-beam}. Total time includes an average of 0.8\,ms per pair outside the two stage timers. The model has 10.77\,M parameters and peaks at 4{,}884\,MiB of allocated GPU memory.}
    \label{tab:app-latency}
    \footnotesize
    \setlength{\tabcolsep}{4pt}
    \begin{tabular}{lrrr}
        \toprule
        Stage                       & Mean (ms) & Median (ms) & 95th (ms) \\
        \midrule
        Encoding and input assembly & 204.6 & 196.3 & 312.9 \\
        Beam search and rescoring & 150.0 & 135.0 & 269.1 \\
        \midrule
        Total & 355.4 & 340.9 & 548.0 \\
        \bottomrule
    \end{tabular}
\end{table} 
At width 32, beam search takes 130.2\,ms per pair on average, and exact rescoring adds 19.8\,ms.

\paragraph{Beam width.}
The width of the beam fixes the recall of the short list and therefore bounds what the DP can return.
We sweep widths 8, 16, 32, and 64 and report Hit@5 and the per-pair search and rescoring time at each setting (Table~\ref{tab:app-beam}).
Width 4 is excluded because a list of four distinct sets cannot supply five predictions.
At each width, we rescore up to 11 shortlisted sets exactly and return the five highest-scoring ones.
\begin{table}[t]
    \centering
    \small
    \caption{Beam width sweep.
    Hit@5 is on the same test pairs as Table~\ref{tab:main}. Timing columns report mean decoder times on the 256-pair panel from this test set, starting after encoding. Every short list contains at least five distinct sets.}
    \label{tab:app-beam}
    \footnotesize
    \setlength{\tabcolsep}{4pt}
    \begin{tabular}{rrrr}
        \toprule
        Width & Hit@5 & Search + rescore (ms) & Search only (ms) \\
        \midrule
        8 & 68.13 & 109.0 & 84.9 \\
        16 & 68.94 & 118.6 & 95.6 \\
        32 & 69.12 & 150.0 & 130.2 \\
        64 & 69.08 & 265.1 & 248.2 \\
        \bottomrule
    \end{tabular}
\end{table}
Width 64 lowers Hit@5 by 0.04 percentage points relative to width 32. Mean decoder time is 150.0\,ms at width 32 and 265.1\,ms at width 64. The main results in Table~\ref{tab:main} use width 32.

\subsection{Further Analyses}
\label{app:further}

\paragraph{Rescaling.}
Under a common rescaling of both parts by $s\in\{0.5,1,2,5\}$, we rescale the cached geometric measurements analytically, multiplying lengths by $s$, areas by $s^2$, and area moments by $s^4$, and then rebuild the derived features and recompute the kernel responses, the metric embeddings, and the mapped-back predictions, comparing them with those at $s=1$.
The sampling points and the face topology are held fixed, so the comparison isolates the scale dependence of the features rather than of the discretization.

\begin{table}[t]
    \centering
    \small
    \caption{Sensitivity to a common rescaling of both parts.
    Agreement is with the run at $s=1$.
    Kernel max dev.\ is the largest absolute change of any response channel over all face pairs of the test pairs.
    For each pair, the $K=5$ Jaccard score compares the two unordered collections of returned constraint sets. We report the mean across pairs.}
    \label{tab:app-rescale}
    \footnotesize
    \setlength{\tabcolsep}{4pt}
    \begin{tabular}{rrrrr}
        \toprule
        $s$ & Kernel max dev. & Top-1 agree. & $K=5$ Jaccard & Hit@5 \\
        \midrule
        0.5 & 0.0279 & 69.78 & 69.33 & 68.39 \\
        1.0 & 0               & 100.00       & 100.00        & 69.12 \\
        2.0 & 0.0148 & 72.70 & 71.80 & 67.36 \\
        5.0 & 0.0240 & 51.88 & 51.90 & 63.01 \\
        \bottomrule
    \end{tabular}
\end{table}

The radius and area channels are exactly invariant, since their logarithms enter without an offset, whereas diameter and perimeter take the logarithm after the offset $\varepsilon$, so the rescaled difference is $\log\bigl((u_i+\varepsilon/s)/(u_j+\varepsilon/s)\bigr)$ and depends on $s$.
The first-order deviation from the offset scales with $\varepsilon\,|1/s-1|$.
Hit@5 is 68.39\%, 67.36\%, and 63.01\% at $s=0.5$, $2$, and $5$, respectively. The per-face channel masks agree with the $s=1$ masks on every test pair. Ordered agreement at $K=5$ is 13.79\%, 16.36\%, and 4.76\% at the same scales.

\paragraph{Redundancy and part complexity.}
Deleting each atom of a verified set in turn and re-solving the remainder from the solution found for the full set tests whether the set is inclusion-minimal: unchanged local degrees of freedom mark the atom redundant, an increase marks it essential, and any other outcome leaves it undecided. Single deletions suffice, since if some proper subset of a member $S$ of $\mathcal{V}_x^{(k)}$ is also a member, then by Theorem~\ref{thm:main}(1) and~(3) so is $S\setminus\{C\}$ for any atom $C$ of $S$ outside it.

Every pool member is inclusion-minimal, so no member of the pool strictly contains another.
Among the 2,733 top-1 predictions, one set contains a removable atom, 2 of the 4,836 atoms the audit could decide are redundant (0.04\%), and 119 sets could not be decided; counting those as redundant bounds the share of pairs with a redundant prediction at 4.39\%.
Test pairs binned by the face count $\max(|F_A|,|F_B|)$ give Hit@5 and CoverAcc@5 in each bin of Table~\ref{tab:app-complexity}.

\begin{table}[t]
    \centering
    \small
    \caption{Hit@5 and CoverAcc@5 (\%) for UniCon on the same test pairs as Table~\ref{tab:main}, grouped by the face count of the larger part.}
    \label{tab:app-complexity}
    \begin{tabular}{lrrr}
        \toprule
        Faces   & Pairs   & Hit@5 & CoverAcc@5 \\
        \midrule
        3--30   & 1{,}644 & 76.28 & 78.16 \\
        31--50  & 613     & 63.46 & 65.09 \\
        51--70  & 289     & 52.60 & 55.71 \\
        71--100 & 187     & 50.27 & 52.94 \\
        \bottomrule
    \end{tabular}
\end{table}

Hit@5 falls across successive face-count bins from 76.28\% in the 3--30 bin to 50.27\% in the 71--100 bin, a gap of 26.01 percentage points.

\begin{figure*}[t]
    \centering
    \begin{subfigure}[b]{0.3\linewidth}
        \centering
        \includegraphics[width=\linewidth]{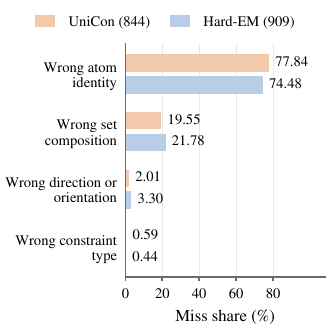}
        \caption{Error categories.}
        \label{fig:app-errors}
    \end{subfigure}
    \hfill
    \begin{subfigure}[b]{0.36\linewidth}
        \centering
        \includegraphics[width=\linewidth]{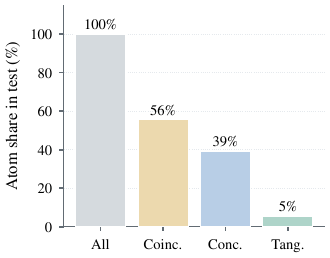}
        \caption{Atom share by constraint type.}
        \label{fig:app-atom-share}
    \end{subfigure}
    \hfill
    \begin{subfigure}[b]{0.3\linewidth}
        \centering
        \includegraphics[width=\linewidth]{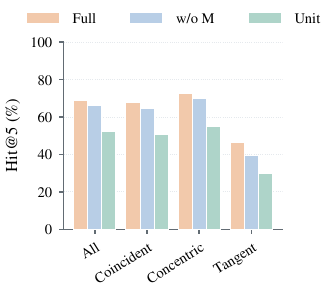}
        \caption{Hit@5 by constraint type.}
        \label{fig:app-type-hit5}
    \end{subfigure}
    \caption{Error analysis and per-type breakdown.
    (a)~Error categories among test pairs with no top-5 pool hit.
    Percentages are over the 844 UniCon misses and 909 Hard-EM misses.
    (b)~Share of test atoms by constraint type.
    (c)~Hit@5 for the full model and two ablated variants, over all 2{,}733 test pairs and over the pairs whose verified pool contains at least one atom of each type.
    The type subsets overlap and hold 2{,}397 (Coincident), 2{,}448 (Concentric), and 198 (Tangent) pairs.}
    \label{fig:app-error-type}
\end{figure*}

\subsection{Hits Outside the Pool}
\label{app:dataset:audit}

Hit@$K$ scores predictions against the pool only, so a valid set outside the pool counts as a miss.
For each method, we draw 300 pairs uniformly from its misses. UniCon has 844 misses and Hard-EM has 909. We verify their five predictions with the solver and the acceptance tests of Appendix~\ref{app:dataset:pipeline}. Let $h$ denote Hit@5 as a fraction.
A pair is recovered if any prediction reproduces one of its recorded assemblies, and solver failures and undetermined cases are reported separately.
With $\hat{q}$ the recovered fraction of the sampled pairs, out-of-pool hits add an estimated $100(1-h)\hat{q}$ points to Hit@5.
Table~\ref{tab:app-solver-audit} gives the outcome of the audit.

\begin{table}[t]
    \centering
    \small
    \caption{Solver audit on 300 misses per method, sampled uniformly from the pool misses.
    Undetermined pairs stay in $\hat{q}$ and its interval.
    The interval is a two-sided 95\% Clopper--Pearson interval for the confirmed recovery fraction.}
    \label{tab:app-solver-audit}
    \begin{tabular}{lrr}
        \toprule
        Quantity                   & UniCon & Hard-EM \\
        \midrule
        Sampled pairs              & 300 & 300 \\
        Recovered                  & 0 & 2 \\
        Refuted                    & 210 & 225 \\
        Undetermined               & 90 & 73 \\
        $\hat{q}$ (95\% CI)        & 0.00\% $[0.00, 1.22]$ & 0.67\% $[0.08, 2.39]$ \\
        Solver calls               & 1,500 & 1,500 \\
        \bottomrule
    \end{tabular}
\end{table}

The audit confirms 0 recoveries for UniCon and 2 for Hard-EM. The solver leaves 90 UniCon pairs and 73 Hard-EM pairs undetermined. Counting all undetermined pairs as recoverable gives sample recovery fractions of 30.00\% and 25.00\%, respectively.

\subsection{Error Analysis}
\label{app:errors}

A missing pool hit has several distinct causes, and a single error rate hides which of them dominates.
Table~\ref{tab:app-error-cats} and Fig.~\ref{fig:app-errors} summarize the category shares among the misses of each method.
For each missed pair, we compare its five predictions with the verified sets in $\mathcal{G}_x$.
A pair has a set composition error if no prediction matches the size of any verified set.
Among equal-sized matches, we check the face pairs, then their constraint types, then their directions or orientations.
The first level at which all candidate matches fail determines the category.
The separate solver audit checks whether a prediction outside $\mathcal{G}_x$ reproduces a recorded assembly.

\begin{table}[t]
    \centering
    \small
    \caption{Share of top-5 pool misses by error category.
    Percentages are over the 844 UniCon misses and 909 Hard-EM misses.
    The last row reports confirmed recoveries among audited misses.}
    \label{tab:app-error-cats}
    \footnotesize
    \setlength{\tabcolsep}{4pt}
    \begin{tabular}{lrr}
        \toprule
        Category                       & UniCon  & Hard-EM \\
        \midrule
        Wrong atom identity            & 77.84\% & 74.48\% \\
        Wrong set composition          & 19.55\% & 21.78\% \\
        Wrong direction or orientation & 2.01\%  & 3.30\% \\
        Wrong constraint type          & 0.59\%  & 0.44\% \\
        \midrule
        Out-of-pool (solver audit)     & 0/300 & 2/300 \\
        \bottomrule
    \end{tabular}
\end{table}

Face identity accounts for the largest share of misses for both methods (77.84\% for UniCon, 74.48\% for Hard-EM).
Direction or orientation errors account for 2.01\% of UniCon misses and 3.30\% of Hard-EM misses.

\begin{figure*}
    \centering
    \includegraphics[width=\linewidth]{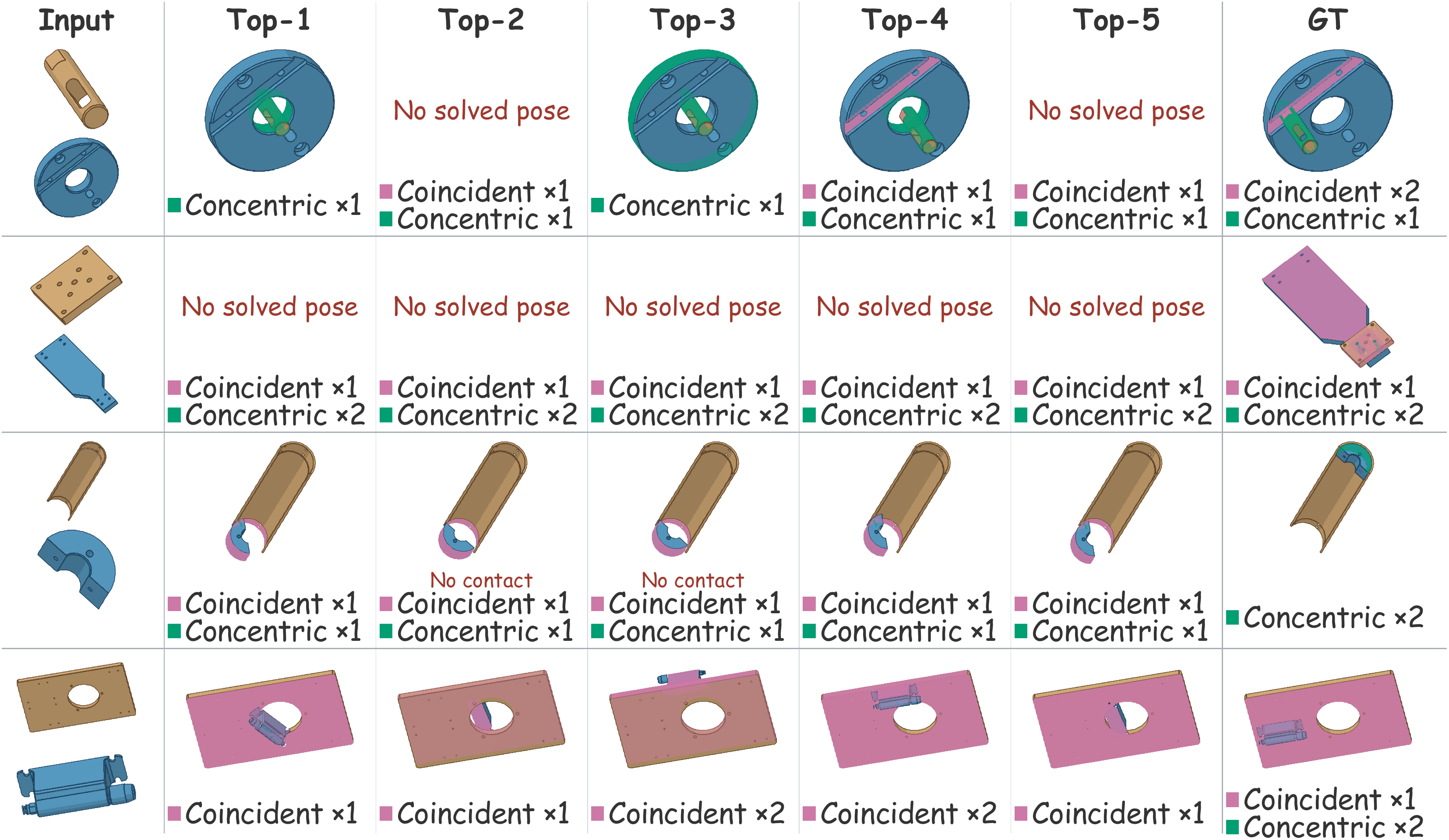}
    \caption{Representative solver failure modes among top-5 predictions.
    ``No solved pose'' indicates constraints with no feasible solution.
    ``No contact'' indicates a valid pose with no physical contact between the two solids.
Pink denotes Coincident and green denotes Concentric.}
\label{fig:app-solver-fail}
\end{figure*}
\paragraph{Constraint types.}
The three types differ in how much geometry the score must recover, and Concentric is the one that depends on absolute size.
In the test partition their atom shares are 55.6\% (Coincident), 39.0\% (Concentric), and 5.4\% (Tangent), which differ from Fig.~\ref{fig:dataset_key_statistics}(c) because they are measured on the test partition, not over all 32,955 part pairs of the full dataset.
Fig.~\ref{fig:app-type-hit5} gives Hit@5, both overall and per constraint type, for the full model together with its two ablated variants in each case.

Removing the metric channel costs 3.05, 2.78, and 7.07 points on the Coincident, Concentric, and Tangent subsets, and 2.96 points overall, with paired-bootstrap 95\% intervals over source groups of [1.48, 4.67], [1.24, 4.34], and [1.12, 12.56]. The loss is therefore largest on Tangent, the weakest type throughout; its subset holds only 198 pairs, which makes that interval the widest, yet it still excludes zero.

\paragraph{Solver failure rate.}
4.97\% of top-5 predictions fail to produce a valid pose. An over-constrained set has no solution, and an under-constrained set leaves a solution space of positive dimension.

\paragraph{Solver failure modes.}
Fig.~\ref{fig:app-solver-fail} shows four representative failure patterns among top-5 predictions: the predictions in rows~1 and~2 that do not yield a valid pose are counted in the 4.97\%, whereas rows~3 and~4 return valid poses that do not reproduce the recorded assembly.
Row~1 over-constrains: Coincident\,$\times$\,1 with Concentric\,$\times$\,1 conflicts on the annular part, whereas the recorded set uses Coincident\,$\times$\,2 and Concentric\,$\times$\,1.
Row~2 fails in all five predictions, each inconsistent with the part geometry.
Row~3 returns a valid pose in which the two solids do not touch, so the selected faces are not mating surfaces.
Row~4 predicts only Coincident atoms, one or two per set, whereas the recorded set is Coincident\,$\times$\,1 with Concentric\,$\times$\,2; each prediction seats the bracket on the plate but not in the hole, so the returned pose is valid yet differs from the recorded assembly.

\begin{figure*}
    \centering
    \includegraphics[width=0.95\linewidth]{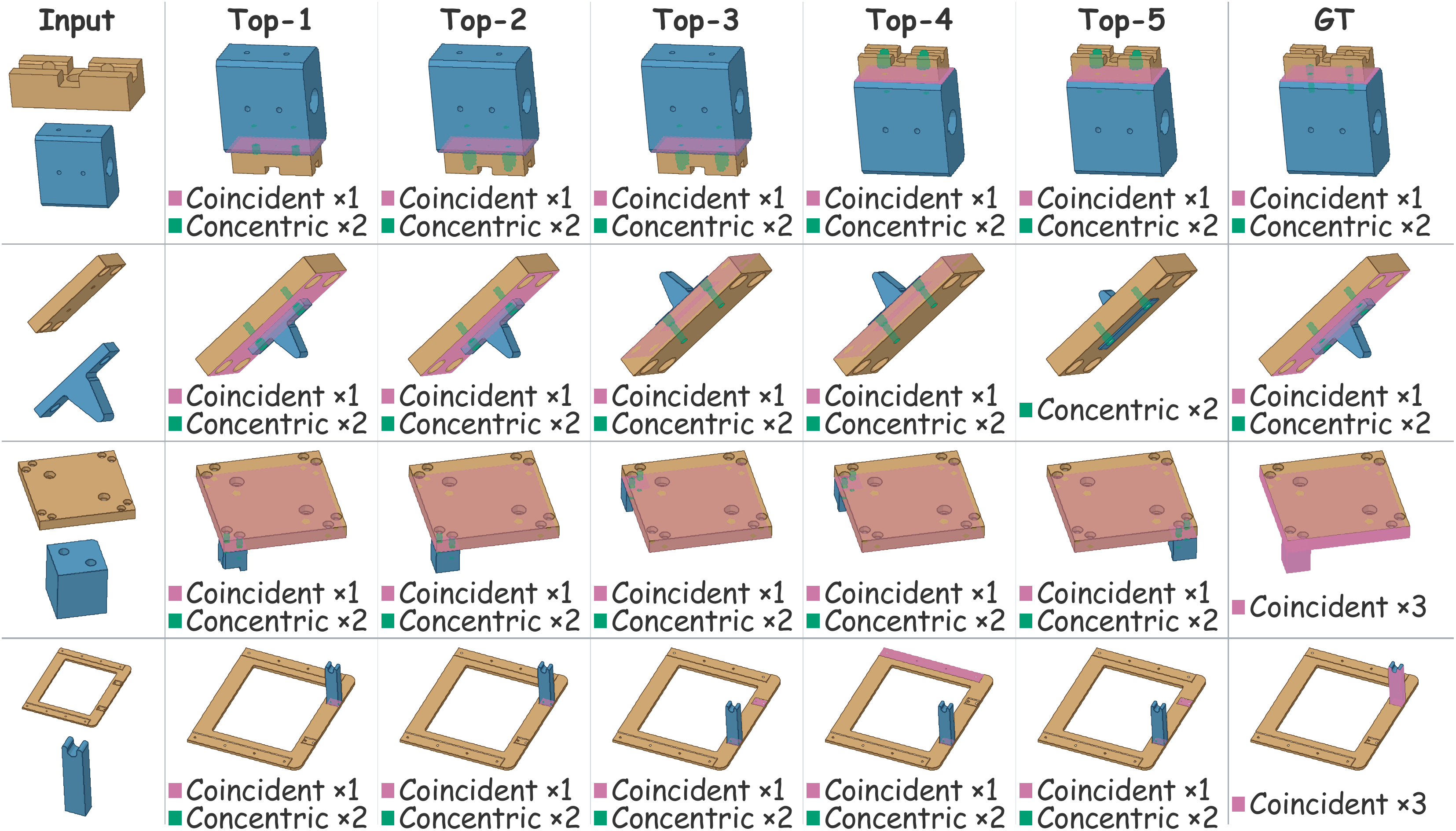}
    \caption{Equivalent constraint sets on symmetric parts.
Rows~3--4: UniCon's predictions and the recorded ground truth produce the same assembly up to a symmetry of the parts but differ in face indices or constraint types.
Pink denotes Coincident and green denotes Concentric.}
\label{fig:app-equiv}
\end{figure*}

\paragraph{Equivalent constraint sets and symmetric geometry.}
Hit@$K$ requires an exact match to a pool member, so a prediction that produces the correct assembly through a geometrically equivalent but differently labelled constraint set counts as a miss.
Rows~3--4 of Fig.~\ref{fig:app-equiv} show two such cases.
In row~3, UniCon predicts Coincident\,$\times$\,1 and Concentric\,$\times$\,2 while the recorded set uses Coincident\,$\times$\,3.
The solver confirms both formulations fully constrain the pose, and the four-fold symmetry of the plate and block multiplies equivalent face-index assignments beyond what the pool enumerates.
Row~4 shows a square frame with four-fold rotational symmetry: the tab fits equally at any corner, each placement yielding a distinct constraint set that fixes the same configuration up to that symmetry, yet none matches the annotated indices.
Both show that Hit@$K$ systematically underestimates true accuracy on pairs with symmetric geometry.

\subsection{Atom-Level Precision and Recall}
\label{app:atom-pr}

Hit@$K$ and CoverAcc@$K$ operate at the set level: a set matches or it does not.
This section complements them with atom precision and recall, the share of predicted atoms found in the nearest pool member and vice versa.

\begin{figure}[t]
    \centering
    \includegraphics[width=\linewidth]{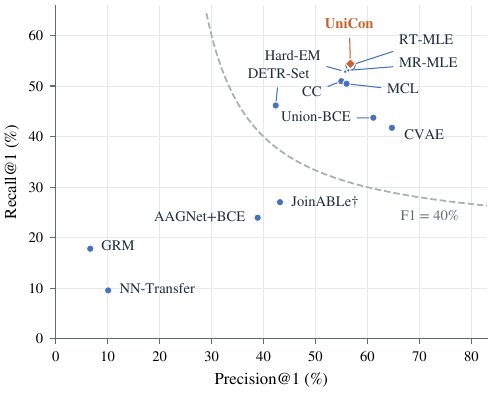}
    \caption{Atom-level precision and recall of the top-1 prediction, matched to its nearest pool member and averaged over the same test pairs as Table~\ref{tab:main}.
    The dashed curve marks a harmonic mean of 40\%.}
    \label{fig:app-atom-pr}
\end{figure}

For a prediction $\hat S_i$ and pool $\mathcal{G}_x$, let $S^*_i = \arg\max_{S\in\mathcal{G}_x} |\hat S_i \cap S|/\max(1,|\hat S_i|+|S|)$ be the best-matched pool member for prediction $\hat S_i$.
Ties are resolved by the lexicographic order of the sorted atom indices.
Atom precision is $|\hat S_1 \cap S^*_1|/\max(1,|\hat S_1|)$ and atom recall is $|\hat S_1 \cap S^*_1|/\max(1,|S^*_1|)$, averaged over the test pairs.
We report these for Top-1 to isolate the single best prediction.
A method can achieve high BestSetF1 with high precision or high recall, so the two are reported apart (Fig.~\ref{fig:app-atom-pr}).

UniCon reaches 56.73\% Precision@1 and has the highest Recall@1 at 54.42\%. RT-MLE reaches 56.75\% precision and 54.12\% recall.
CVAE has the highest precision at 64.72\%, with 41.75\% recall. Union-BCE reaches 61.13\% precision and 43.74\% recall.
By type, UniCon has precision and recall of 48.25\% and 45.79\% on Coincident, 34.54\% and 34.49\% on Concentric, and 0.26\% and 0.26\% on Tangent, each averaged over all test pairs.
Within a pair, a type's precision divides by the predicted atoms of that type and its recall by the atoms of that type in the best-matched pool member, with a zero denominator counted as zero, so pairs that lack the type still enter each average and the per-type values are not a decomposition of the overall figures.

\subsection{Further Qualitative Results}
\label{app:qual}

\begin{figure*}[!th]
    \centering
    \includegraphics[width=0.9\linewidth]{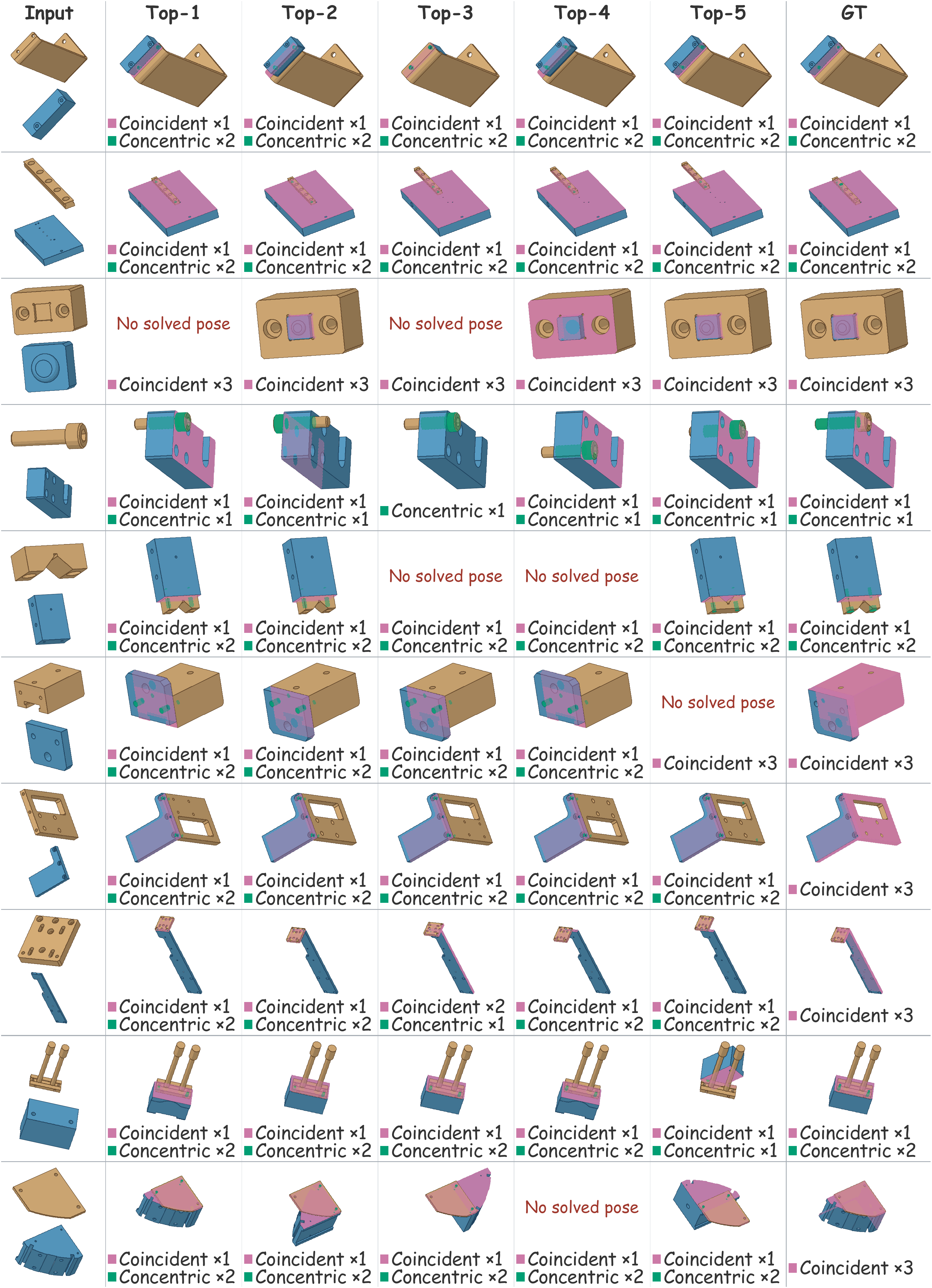}
    \caption{Ten test pairs.
Each row gives the input pair, the five returned sets, and the recorded assembly, which has zero remaining degrees of freedom.
Atoms are drawn as face pairs and labelled with their constraint type and the number of atoms of that type in the set.}
    \label{fig:app-qual}
\end{figure*}

Fig.~\ref{fig:app-qual} extends the qualitative comparison of RQ7 to ten further test pairs, using the layout of that figure.
Each row shows the input pair, the five returned sets, and the recorded assembly, and each atom is drawn as a face pair and labelled with its constraint type and multiplicity in the set.

\subsection{Top-5 Diversity}
\label{app:diversity}

Hit@5 credits any single pool hit, so five identical predictions score the same as five diverse ones.
This section asks how diverse the returned list is.

\begin{table}[t]
    \centering
    \small
    \caption{Mean pairwise Jaccard dissimilarity among up to five returned sets, in percent, on the test pairs of Table~\ref{tab:main}. We average over set pairs within each test pair, then average over eligible test pairs. NN-Transfer's value covers the 571 pairs for which it returns at least two distinct sets.}
    \label{tab:app-jaccard}
    \begin{tabular}{lr@{\hskip 2em}lr}
        \toprule
        Method      & Dissim. & Method     & Dissim. \\
        \midrule
        UniCon      & 77.97 & MCL        & 78.79 \\
        GRM         & 50.46 & DETR-Set   & 66.31 \\
        NN-Transfer & 69.68 & CVAE       & 73.07 \\
        JoinABLe    & 90.84 & AAGNet+BCE & 90.55 \\
        CC          & 77.75 & Union-BCE  & 69.53 \\
        RT-MLE      & 76.88 & MR-MLE     & 76.89 \\
        Hard-EM     & 77.38 &            & \\
        \bottomrule
    \end{tabular}
\end{table}

JoinABLe, AAGNet+BCE, and MCL have the highest dissimilarities, and UniCon has the highest Hit@5 (Tables~\ref{tab:app-jaccard} and~\ref{tab:main}). UniCon reaches 77.97\% dissimilarity, while CC, Hard-EM, MR-MLE, and RT-MLE range from 76.88\% to 77.75\%.

\subsection{Statistical Significance of Main Results}
\label{app:significance}

We test Hit@5 differences between methods in Table~\ref{tab:main} using 2,000 paired bootstrap resamples of the 186 source assemblies. In each replicate, the two methods are evaluated on the same resampled test pairs.

\begin{table}[t]
    \centering
    \small
    \caption{Paired bootstrap $p$-values for Hit@5 on the same test pairs as Table~\ref{tab:main}.
    The two-sided test centers the bootstrap differences under the null $\mu_A=\mu_B$.
    Holm correction is applied across the five comparisons in the table, and the $p$ column reports the adjusted values.}
    \label{tab:app-significance}
    \begin{tabular}{lrr}
        \toprule
        Comparison          & $\Delta$ Hit@5 & $p$ \\
        \midrule
        UniCon vs.\ Hard-EM & $+2.38$  & $0.0025$ \\
        UniCon vs.\ MR-MLE  & $+4.76$  & $0.0025$ \\
        UniCon vs.\ RT-MLE  & $+3.66$  & $0.0025$ \\
        UniCon vs.\ CC      & $+7.14$  & $0.0025$ \\
        UniCon vs.\ GRM     & $+69.05$ & $0.0025$ \\
        \bottomrule
    \end{tabular}
\end{table}

The $\Delta$ values are computed in percentage points from the unrounded rates in Table~\ref{tab:main}. The raw $p$-value is $2/2001$ for Hard-EM and $1/2001$ for each of the other four comparisons. The Holm-adjusted $p$-value is $5/2001$ for all five comparisons. The smallest gap is 2.38 points over Hard-EM, with a 95\% paired bootstrap interval of $[1.12,3.55]$ points.

\subsection{Data Corpus and Split Leakage Check}
\label{app:data-corpus}

The 32,955 part pairs are re-processed from one collection of B-Rep assembly models.
The split unit is the \emph{pair group} rather than the individual pair.
The nodes are the source assemblies, the CAD documents the pairs are processed from, which are distinct from the recorded assemblies of \S\ref{sec:setup}.
Two source assemblies are merged when they contribute the same part pair or contain the same unordered pair of STEP parts, and sharing a single part does not merge them; a pair group is a connected component of this relation, and the 1,289 source assemblies form 678 groups, 113 of which hold more than one assembly.
Each group is assigned as a whole to one partition, so no part pair and no source assembly lies in two partitions.
Partition sizes are a constraint on the split rather than a by-product of how the groups are ordered.
Starting from an initial assignment, the split is refined by a randomized search over whole groups: each proposal either moves one group to another partition or exchanges two groups between partitions, and it is accepted only if all three partitions stay within one pair of their 8:1:1 targets and the feature distributions of the partitions move closer to the target.
With the master seed 42, 569 of 90,000 proposals were accepted, which places 307, 183, and 188 groups in the training, validation, and test partitions.

\begin{table}[t]
    \centering
    \small
    \caption{Partition sizes of the split, in part pairs.
    A pair group collects the part pairs of one or more source assemblies that contribute the same part pair or contain the same pair of STEP parts, and each group lies in exactly one partition.}
    \label{tab:app-corpus}
    \begin{tabular}{lrr}
        \toprule
        Partition  & Pairs  & Share \\
        \midrule
        Train      & 26,364 & 80.00\% \\
        Validation & 3,296  & 10.00\% \\
        Test       & 3,295  & 10.00\% \\
        \midrule
        Total      & 32,955 & 100\% \\
        \bottomrule
    \end{tabular}
\end{table}

Parts are nevertheless shared across assemblies, and hence across pair groups, so no grouping of pairs isolates every part: of the 24,236 distinct part geometries, 617 appear in more than one partition and 256 appear in both training and test.
Among the 617 shared geometries, some standard components such as fasteners and shafts appear across many assemblies, while most custom parts appear in only one or two.
Rows of Table~\ref{tab:main} therefore measure generalization to unseen part pairs rather than to unseen parts.
The test pairs come from held-out source assemblies, although individual parts can also occur in training, and the 256 shared geometries are a leakage channel that the split does not close.

\subsection{Transfer Task: Class-wise Results on Fusion~360 Gallery}
\label{app:fusion360-classwise}

Table~\ref{tab:fusion360-classwise} reports per-class IoU and face accuracy (Acc) for face segmentation on Fusion~360 Gallery~\cite{Lambourne2021BrepNET}.
The overall face accuracy and mIoU in \S\ref{sec:rq6} are quoted from the source's overall table, whereas the class-wise values here are quoted from its per-class table, whose note states that accuracy is calculated per class and does not average to the overall accuracy; the two are therefore not comparable cell by cell.
UniCon improves over BRT on every class, with the largest gains on RevolveEnd (+15.27), CutEnd (+13.90), and Chamfer (+10.91 IoU).

\begin{table*}[t]
  \centering
  \caption{Class-wise face segmentation on Fusion 360 Gallery (\%).
  Acc is per-class face accuracy; UniCon's values are computed as recall within the ground-truth class on the official test split, and baseline values are quoted from the source table.
  Bold indicates the best result for each metric in each row.}
  \label{tab:fusion360-classwise}
  \small
  \setlength{\tabcolsep}{4pt}
  \begin{tabular}{@{}l*{5}{rr}@{}}
    \toprule
    Class       & \multicolumn{2}{c}{AAGNet} & \multicolumn{2}{c}{UV-Net} & \multicolumn{2}{c}{BrepNet} & \multicolumn{2}{c}{BRT} & \multicolumn{2}{c}{UniCon (Ours)} \\
    \cmidrule(lr){2-3}\cmidrule(lr){4-5}\cmidrule(lr){6-7}\cmidrule(lr){8-9}\cmidrule(lr){10-11}
                & IoU   & Acc                & IoU   & Acc                & IoU   & Acc                 & IoU   & Acc             & IoU            & Acc \\
    \midrule
    ExtrudeSide & 88.69 & 94.60              & 84.92 & 93.92              & 90.03 & 96.48               & 93.43 & 97.12           & \textbf{94.38} & \textbf{97.38} \\
    ExtrudeEnd  & 89.38 & 94.21              & 85.69 & 94.02              & 87.47 & 93.93               & 91.52 & 96.54           & \textbf{92.46} & \textbf{96.55} \\
    CutSide     & 67.34 & 76.87              & 61.24 & 72.26              & 76.91 & 76.30               & 80.63 & 87.47           & \textbf{83.51} & \textbf{90.17} \\
    CutEnd      & 63.91 & 76.72              & 56.84 & 67.61              & 63.55 & 68.80               & 63.94 & 76.75           & \textbf{77.84} & \textbf{85.40} \\
    Fillet      & 88.87 & 89.81              & 79.01 & 87.99              & 82.89 & 84.53               & 89.47 & 93.69           & \textbf{98.42} & \textbf{99.30} \\
    Chamfer     & 80.54 & 89.98              & 80.40 & 89.24              & 76.71 & 72.43               & 82.97 & 90.63           & \textbf{93.88} & \textbf{97.07} \\
    RevolveSide & 78.55 & 87.86              & 69.98 & 73.92              & 67.48 & 83.21               & 84.08 & 90.16           & \textbf{87.43} & \textbf{92.51} \\
    RevolveEnd  & 46.98 & 54.05              & 13.67 & 12.31              & 6.25  & 50.00               & 47.83 & 51.56           & \textbf{63.10} & \textbf{72.60} \\
    \bottomrule
  \end{tabular}
\end{table*}

The Fusion~360 configuration was selected from variants that additionally compared dropout rates, entity-level global attention, deeper context networks, and multiple weight-averaging windows.
The reported setting was fixed on the validation split before the test partition was evaluated.
For joint-axis prediction (RQ6), the UniCon encoder was compared against variants using uniform soft labels, cross-part interaction, topology attention, Hard-EM, and combined structure-and-objective objectives before the final configuration was selected on the validation split and locked, prior to test evaluation, for the reported results in \S\ref{sec:rq6}.

\section{Extended Related Work}
\label{app:related}

\subsection{Constraint and mate prediction for CAD}
\label{sec:related:Constraint}
Learning-based mating predicts a \emph{single} composite mate or joint per part pair rather than a set of primitive constraints~\cite{Jones2021AutoMate,Willis2022Joinable,Vergez2025Multi}.
\citet{Willis2022Joinable} note that distinct entity references may denote one joint axis, an ambiguity in naming one constraint rather than in choosing a set.
\citet{Dai2026Automatic} match assembly features on multi-part assemblies against one-hot targets, so relations expressed by one isolated constraint fall outside their targets, whereas UniCon predicts atoms supervised by every verified set of the pool.

Shape assembly methods regress part poses~\cite{Huang2020Generative,Chen2022Neural,Sellan2022Breaking,Li2024Category,Bao2026PART}, infer assembly steps from images and diagrams~\cite{Chen2026CADMate,Zhang2025ManualPA}, match interlocking surfaces~\cite{Lee2025Combinative}, or place connectors between generated parts~\cite{Tuan2026SNAP3D}, yielding geometry rather than editable constraints.
Constraint-aware CAD generation grounds multi-part mates in typed ports, connectors, or sketch constraints~\cite{Dong2026AssemCAD,Shui2026ArtiCAD,Li2026Composable}, checks program constraints against an intent tree~\cite{Du2026CIT}, solves them in a CAD kernel~\cite{Zheng2026ReliCAD}, or binds commands to referenced entities~\cite{Cheng2026Design}.
Supervision with explicit relations improves editing~\cite{Yang2026Intent2CAD,Yin2026Multimodal}, scan-based reverse engineering recovers sketch constraints~\cite{Karadeniz2025MiCADangelo}, and benchmarks test interface geometry and mating inference~\cite{Dong2026MUSE,Wang2026OmniCAD}.
All of these start from text, images, or scans, whereas we start from two B-Rep parts.

Sketch methods~\cite{Seff2020Sketchgraphs,Seff2022Vitruvion,Para2021SketchGen,Ganin2021Computer} train on one annotated constraint sequence, and \citet{Casey2025Aligning} add solver feedback toward full constrainedness rather than a particular solution set.
Clarify Before You Draw~\cite{Yuan2026Clarify} asks the user for missing dimensions or conflicting constraints, much as we take assembly preference as a user input.
Classical constraint solving~\cite{Bettig2011Geometric,Michelucci2006Geometric} supplies our verifier and, in AIDL~\cite{Jones2025Solver}, realizes relations stated by a language model.
Rigidity theory~\cite{LeeStJohn2013Combinatorics} characterizes minimal rigidity locally and for generic graphs, whereas our validity is global equality of solution sets and Theorem~\ref{thm:main} needs no genericity.

\subsection{B-Rep representation and metric precision}
\label{sec:related:brep}
Face-level B-Rep encoders~\cite{Jayaraman2021UvNet,Lambourne2021BrepNET,Colligan2022Hierarchical,Wu2024AAGNet,Zou2025Bringing} target classification and segmentation.
Recent work addresses pose robustness through rotation-invariant frames~\cite{Ballegeer2026FoV} or SO(3)-equivariant message passing~\cite{Ballegeer2026SO3} and data efficiency through self-supervised pretraining~\cite{Li2026Masked,Yao2026BRepMAE,Jiang2026Masked,Sun2026Brep2Shape} and graph prompts~\cite{Hao2026PPBrep}, rather than the absolute face size that assembly constraints depend on.
Generators instead keep exact metric quantities as continuous dimensions~\cite{Qi2026PointerV2} or per-face surface parameters~\cite{Qin2026Autoregressive}.
Pointer-CAD~\cite{Qi2026Pointer} selects B-Rep entities with a pointer, as our decoder selects atoms, and BrepARG~\cite{Li2026AutoRegressive} serializes a B-Rep in one canonical order, whereas our decoder sums over all orders of a set.

\subsection{Learning from multiple valid labels}
\label{sec:related:multiplelabels}
Marginalizing a log-likelihood over admissible labels originates in partial-label learning~\cite{Jin2002Learning,Feng2020Provably,Lv2020Proden,Wang2024PiCO}, with instance-dependent variants~\cite{Qiao2023Decompositional,Wu2024Distilling} and recently characterized learnability conditions~\cite{Errandonea2026Learnability}.
It reappears in weakly supervised semantic parsing~\cite{Berant2013Semantic,Guu2017Language}, where most consistent programs are spurious and hard EM is often preferable~\cite{Min2019Discrete}, in multiple-instance learning~\cite{Dietterich1997Solving,Ilse2018Attention}, and in pose estimation under symmetry~\cite{Pitteri2019Object,Murphy2021ImplicitPDF,Mohlin2020Probabilistic}.
Its consistency requires an ambiguity condition that an exponentially large class may violate~\cite{Cour2011Learning,Wang2026Rethinking}.
Analyses of learning with multiple correct answers show that one answer per example can be far harder to learn from than the full answer set~\cite{Pour2026Learning,Hanneke2026PAC}, mirroring the gap between Single and Pool in \S\ref{sec:rq5}, and single-reference supervision suppresses valid alternatives in structured generation~\cite{Rahman2026Rethinking}.
Our pool is also positive-unlabeled data~\cite{Kiryo2017Positive} in the SAR rather than SCAR regime~\cite{Bekker2020Learning}, since enumeration favors short and inclusion-minimal sets, and Proposition~\ref{prop:pool} ties the resulting gap to the class mass on unverified members.
Unlike partial-label learning, which assumes one true candidate, and conformal sets, which express model uncertainty~\cite{Gong2025Conformal}, our class is fixed by solver semantics, all of its members are correct, its lattice structure admits canonical representatives (Corollary~\ref{cor:canonical}), and a sound verifier is available at test time.

\subsection{Verifier-guided generation}
\label{sec:related:verifier}
Sampling candidates and keeping those a verifier accepts is now standard for hard generation~\cite{Cobbe2021Training,Lightman2024Let,Snell2025Scaling}, with precedents in NeuroSAT~\cite{Selsam2019Learning} and in propose-and-verify from RANSAC~\cite{Fischler1981Random} to CONSAC~\cite{Kluger2020CONSAC}.
Verifiers for language models are learned, and recently generative~\cite{Zhang2025Generative}, so their failures mix wrong and misjudged candidates, whereas our solver is symbolic and sound.
A conditional GFlowNet~\cite{Bengio2021Flow,Bengio2023GFlowNet,Malkin2022Trajectory} with the validity indicator as reward samples from the class itself and is the closest alternative to our objective, as is rejection-sampling fine-tuning~\cite{Zelikman2022STaR}.
Generative marginalization models, which learn any-order marginals, are GFlowNets with faster training~\cite{Silva2026Particle}, and insertion models learn that sum over orders variationally~\cite{Zhang2026Variational}, whereas our subset-lattice DP evaluates it exactly for our set sizes.
In CAD, GIFT~\cite{Giannone2026GIFT} keeps diverse high-fidelity programs beyond exact matches as training data, as we do, while IoU-guided search~\cite{Nehme2026StepCAD}, discrepancy-driven editing~\cite{Kabisov2026CADReasoner}, and executable tests~\cite{Mallis2026CADTests} use geometric feedback to guide generation.
These verifiers score closeness to a target shape or to stated requirements, whereas our solver checks that a set reproduces a recorded assembly.
Any such verifier certifies feasibility, not intent, so when a pair admits several assemblies, no method recovers it beyond the Bayes rate, whatever its sampling budget (Proposition~\ref{prop:intent-ceiling}).

\end{document}